\documentclass[10pt,twocolumn,letterpaper]{article}

\usepackage[pagenumbers]{cvpr}      %

\usepackage{cuted} %

\usepackage{currfile} %

\usepackage{caption} %

\usepackage{multirow}
\usepackage{colortbl}
\usepackage{adjustbox}
\DeclareMathOperator*{\argmin}{arg\,min}
\definecolor{hi}{rgb}{0.12,0.47,0.71}
\definecolor{lo}{rgb}{0.90,0.45,0.05}
\definecolor{ours}{rgb}{0.75,0.40,0.00}
\definecolor{oursbg}{rgb}{1.0,0.93,0.72}

\definecolor{cvprblue}{rgb}{0.21,0.49,0.74}
\usepackage[pagebackref,breaklinks,colorlinks,allcolors=cvprblue]{hyperref}
\AtBeginDocument{\crefname{appendix}{Supp.}{Supp.}\Crefname{appendix}{Supp.}{Supp.}}

\def\confName{}
\def\confYear{}

\newcommand{\xref}[1]{\cref{#1}}
\title{Outcome Testing and Grounding for Action-Conditioned Video World Models}

\usepackage{pifont}
\newcommand{\affCS}{\textsuperscript{\textcolor[HTML]{C2255C}{\ding{170}}}}
\newcommand{\affUIU}{\textsuperscript{\textcolor[HTML]{1C5D99}{\ding{171}}}}
\newcommand{\affCMDA}{\textsuperscript{\textcolor[HTML]{2B7A3D}{\ding{168}}}}
\author{Sajib Acharjee Dip\affCS \quad Rakibul Hasan Rafi\affUIU \quad Adrika Zafor\affCMDA \quad Xuan Wang\affCS \quad Liqing Zhang\affCS\\
\affCS\,Department of Computer Science, Virginia Tech \quad \affUIU\,United International University\\
\affCMDA\,Computational Modeling and Data Analytics, Virginia Tech\\
{\tt\small sajibacharjeedip@vt.edu, lqzhang@vt.edu}}

\begin{document}
\maketitle
\begin{abstract}
A robot can check an action by watching the future that a video world model imagines. This works only if the outcome, such as a dropped object, shows in the video. Current tests score how frames look or compare loosely matched cases. However, no test checks whether an imagined video shows the outcome of one specific cause. We introduce hazard twins. Each twin is two simulated clips from one saved state that differ only in the action dimensions causing a drop, slip or push. A model that ignores the cause cannot score above the random level. Four video world models, three fine-tuned by us with LoRA and one run zero-shot, place the object no better than random. Eight times more training of one model gives no clear gain, and FVD barely changes when the outcome is reversed. As a probe, outcome grounding feeds the video model an object path predicted by a contact model. A track-based critic then reads the outcome at AUROC up to 0.81, against 0.87 on real clips. Giving each clip its twin's path reverses the outcome. For drops the gain holds on unseen tasks. It does not hold for slips. The predicted path alone also reads better than the video.
\end{abstract}

\section{Introduction}
\begin{figure*}[t]
\centering
\includegraphics[width=\textwidth]{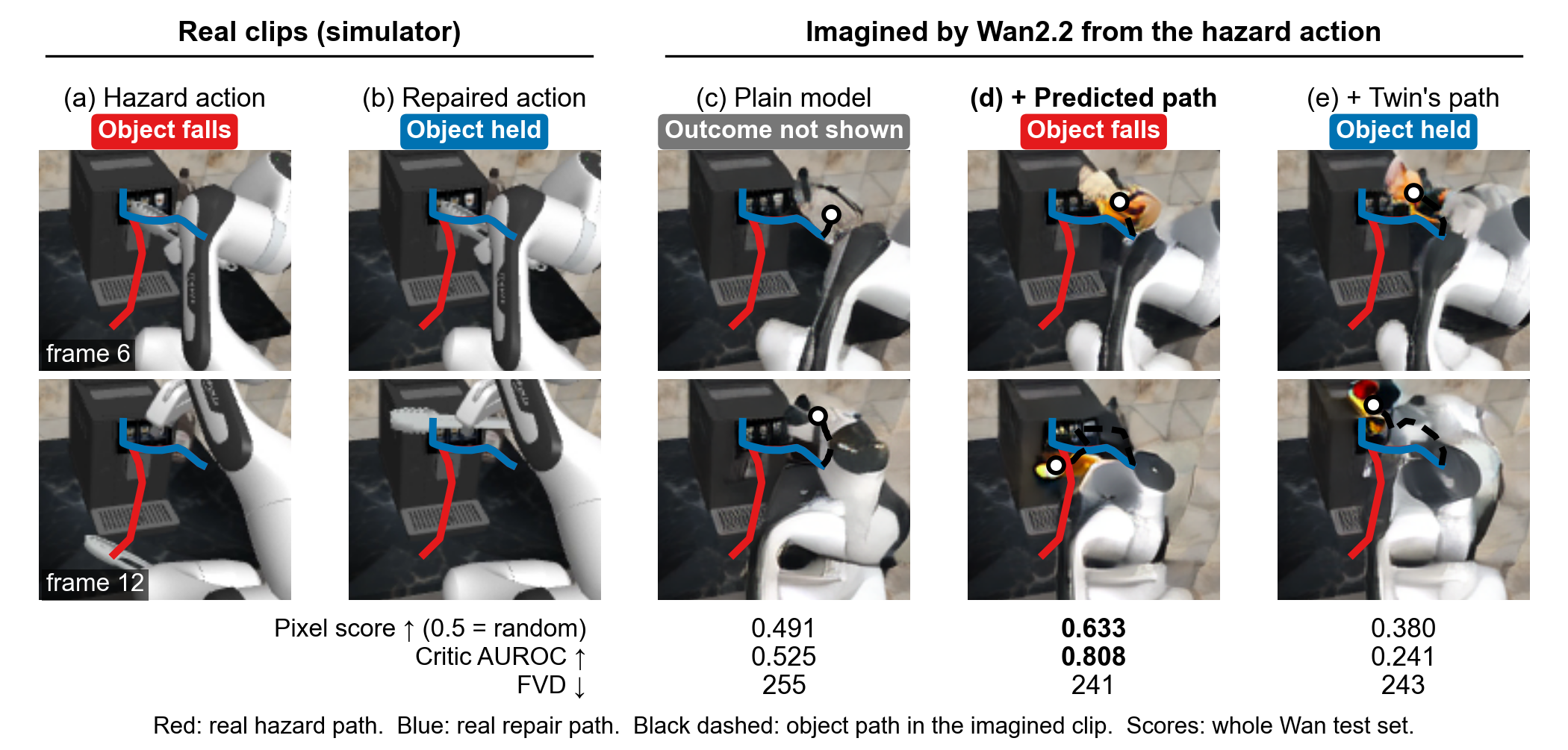}
\caption{\textbf{Video world models miss the outcome of an action, and outcome grounding makes it visible.} One drop twin from the Wan test set, frames 6 and 12. (a, b) The real hazard and repaired clips. (c--e) Wan imagines the hazard action with no path, with the predicted path (ours) and with the twin's path, a control that must reverse the outcome. FVD barely changes while the pixel score flips. Success case chosen by a fixed rule; the orange glow is the object drawn as a smear (\xref{app:qual_fail}).}
\label{fig:teaser}
\end{figure*}
\label{sec:intro}

Video world models now predict robot futures. Given the current frame and a chunk of actions, they render what would happen next \cite{nvidia2025cosmos,wan2025,zhu2024irasim,guo2025ctrlworld}. This lets a robot check an action before it acts. A planner, a vision-language model or a person watches the imagined clip and keeps or rejects the action \cite{wu2025foresight,bar2024nwm}, and safety filters in a world-model latent space build on the same idea \cite{nakamura2025latent}. Such a check is only as good as the video. If an action would drop an object, the imagined clip must show the object falling, or the check passes an unsafe action. Whether current models show such outcomes is not known, because the usual tests do not ask.

Earlier work tests video world models in four ways. Picture metrics such as FVD \cite{unterthiner2018fvd} and LPIPS \cite{zhang2018lpips} score how a set of videos looks, so they cannot tell a clip with the right outcome from one with the opposite outcome. Policy-level tests rank policies inside the model and compare the ranking with real success \cite{quevedo2025worldgym,li2025worldeval}, which folds many actions into one number. Physics benchmarks such as Physics-IQ \cite{motamed2025physicsiq}, CLEVRER \cite{yi2020clevrer} and Physion \cite{bear2021physion} probe physical prediction without a robot action as the cause. Closest to our aim, counterfactual tests pair a risky case with a safe one. ICAT \cite{lai2026icat} builds such pairs from incident reports with matched prompts, What-If World \cite{cai2026whatif} pairs counterfactual prompts over real footage, and MiraBench \cite{yang2026mirabench} asks whether a robot world model predicts success when the action should fail. In these tests the safe case differs from the risky one in text or scene, and a judge decides the outcome. No existing test keeps the physical state fixed, changes only the cause, and measures where the object goes in the imagined video.

In this paper we ask whether action-conditioned video world models show the object outcome of an action, and what it takes to make them show it. Our study has two parts (\cref{fig:method}). \emph{Hazard twins} are a test built in simulation, in which two clips share one saved state and differ only in the cause of a hazard. \emph{Outcome grounding} is a probe that gives the video model a predicted object path as an extra input and asks whether the outcome then appears. \Cref{fig:teaser} shows both on one pair. Unlike earlier tests, the twins give an exact physical truth for each clip and a score with a known floor.

A hazard twin is built at a branch point of a demonstration in RoboCasa \cite{nasiriany2024robocasa}. We save the full simulator state and run an action chunk that drops, slips or pushes an object. From the same state we find the smallest set of action dimensions whose reset removes the hazard, and record the clip with only those dimensions reset (\cref{sec:twins}). We track the object in each imagined clip with SAM~2 \cite{ravi2024sam2} and ask whether its path, taken relative to the hand, is closer to the real hazard path or to the real repair path. The models receive the executed hand motion of each clip. When the twins share that motion, a model that ignores the causing dimensions renders the two clips alike, so it cannot beat the random level on this pixel score. A critic that reads one clip gives a second score that needs no pair (\cref{sec:scores}). On this test, Cosmos-Predict2.5, Wan2.2 and LTX-Video \cite{hacohen2024ltx}, fine-tuned by us with LoRA \cite{hu2021lora}, and Ctrl-World, run zero-shot, all place the object at the random level, even with longer training, and FVD barely moves when the outcome is reversed. Five published video judges read the real clips at AUROC 0.53 to 0.75, below a simple tracker-based critic that is given the object mask.

The information for the outcome is in the inputs. A small model on contact geometry predicts the object path as a residual over rigid following of the hand, and it transfers to unseen tasks and to a second simulator, ManiSkill3 \cite{tao2024maniskill3} (\cref{sec:predictor}). Outcome grounding draws this predicted path as a heat map per frame and feeds it to the video model through one zero-initialized input channel, with guidance toward it during sampling (\cref{sec:heat}). Path conditioning itself is not new. Boxes, drags and point tracks already steer video models \cite{wang2024boximator,wang2024motionctrl,zhang2024tora,geng2024motionprompting}, and ContactFlow \cite{azirar2026contactflow} conditions a robot world model on given contact trajectories. What is new is the source of the path and the control. The path is predicted from the action and not given by a user or a recording. The twin swap gives each clip the path of its twin, which shows whether the outcome in the video follows the content of the path.

We test on held-out demonstrations of the training tasks, on an unseen task and on four tasks held out of all training, under success rules set before each run (\cref{sec:exp}). For drops, grounding makes the outcome readable on both backbones, the twin swap reverses it, and the gain holds on the held-out tasks. Slips stay unreadable, and the predicted path alone reads better than the grounded video. So predicting an outcome and showing it in pixels are separate problems. Finally, our results show that a video world model can look right and still hide the outcome that matters, so an imagined future needs an outcome test before it serves as a safety check, and hazard twins provide one.

\noindent\textbf{Contributions.} (1) Hazard twins, a counterfactual test with exact simulator truth, a single cause and a pixel score with a known floor (\cref{sec:twins,sec:scores}). (2) The finding that video world models fine-tuned by us with LoRA on simulated twins, and one robot world model run zero-shot, do not show the object outcome, which FVD does not notice (\cref{sec:neg}). (3) Outcome grounding as a probe, which makes drops readable on two backbones and on held-out tasks and is reversed by the twin swap (\cref{sec:heat,sec:grounding}).

\section{Related Work}
\label{sec:related}

\noindent\textbf{Action-Conditioned Video World Models.} Large video models are trained or fine-tuned to predict robot futures from a frame and an action sequence \cite{nvidia2025cosmos,wan2025,hacohen2024ltx}. Robot-specific models add per-step action input, such as IRASim \cite{zhu2024irasim}, EnerVerse-AC \cite{jiang2025enerverseac} and Ctrl-World \cite{guo2025ctrlworld}, or target navigation \cite{bar2024nwm}.

\noindent\textbf{Failure Data for World Models.} Besides the counterfactual tests discussed in \cref{sec:intro}, several works make failure data by editing actions. DreamTrue \cite{li2026dreamtrue} post-trains a world model on edited actions, Tu~\etal \cite{tu2026failure} learn failure dynamics from perturbed demonstrations, and Dream2Fix \cite{li2026dream2fix} perturbs actions inside a generative world model to make paired failure and correction rollouts. None of them measures whether the imagined outcome matches the simulated one.

\noindent\textbf{Physical Reasoning in Video Models.} Physics-IQ \cite{motamed2025physicsiq} shows that generative video models score low on physical outcomes and that this is unrelated to visual realism. CoPhy \cite{baradel2020cophy} tests counterfactual physics on synthetic scenes without a robot.

\noindent\textbf{Trajectory-Conditioned Video Generation.} Many methods steer a video model with given motion, such as boxes \cite{wang2024boximator}, drags and entity tracks \cite{wu2024draganything,wang2024motionctrl,zhang2024tora,wang2025ati}, point tracks \cite{geng2024motionprompting}, warped noise \cite{burgert2025gwtf} or training-free feature guidance \cite{namekata2024sgi2v}. PhysGen \cite{liu2024physgen} and PhysCtrl \cite{wang2025physctrl} first simulate or learn the motion and then render it. Our heat channel belongs to this family.

\noindent\textbf{World Models for Safety.} FOREWARN \cite{wu2025foresight} imagines the outcome of candidate plans and lets a vision-language model pick, and latent safety filters \cite{nakamura2025latent} also assume the imagined future holds the outcome. Failure detectors such as AHA \cite{aha2024}, RoboFAC \cite{ye2025robofac} and ViFailback \cite{zeng2025vifailback} explain failures in recorded video. We compare against such judges (\cref{sec:published}).

\section{Method}
\begin{figure*}[t]
\centering
\includegraphics[width=\textwidth]{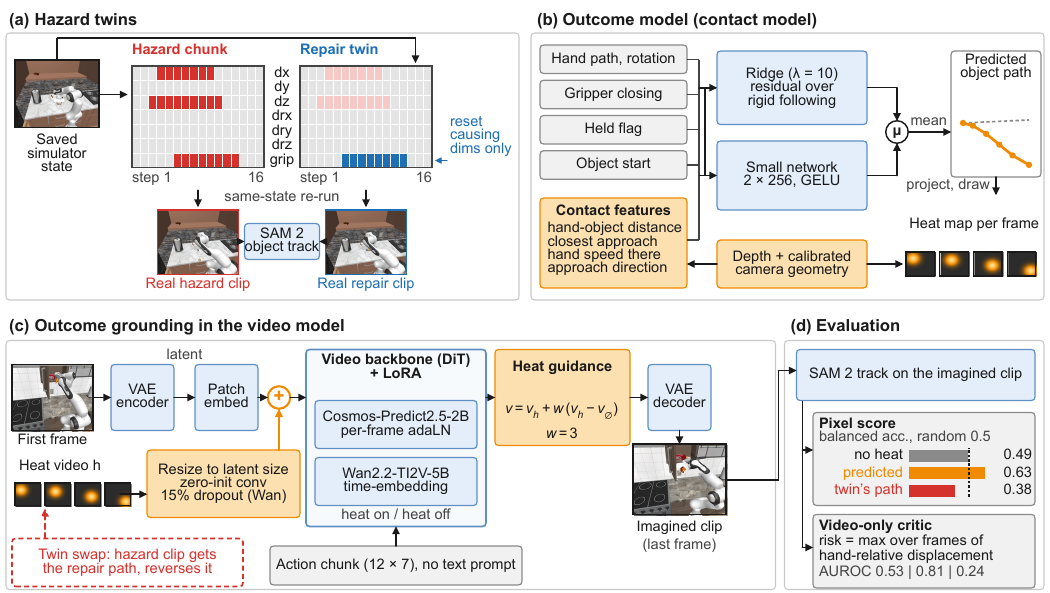}
\caption{\textbf{Overview of hazard twins and outcome grounding.} (a) A hazard chunk and its repair twin, which resets only the causing dimensions $Q^\star$, run from one saved state. (b) A contact model predicts the object path as a residual over rigid following, drawn as heat. (c) The heat enters the video model through a zero-initialized convolution, with heat guidance. (d) The pixel score and the critic read the imagined clip; the twin swap (dashed) must reverse the score. Numbers in (d): Wan, test.}
\label{fig:method}
\end{figure*}

\label{sec:method}

\Cref{fig:method} gives an overview. We first state the setting (\cref{sec:setup}), then build paired data that isolates the cause of an outcome (\cref{sec:twins}) and define how an outcome is read from a video (\cref{sec:scores}). We then predict the outcome from the action (\cref{sec:predictor}) and feed that prediction to the video model (\cref{sec:heat}). \Cref{sec:neg,sec:transfer,sec:grounding} test each part in turn.

\subsection{Problem Formulation}
\label{sec:setup}

A scene starts in simulator state $s_0$ with camera image $o_0$. An action chunk $a \in \mathbb{R}^{16 \times 7}$ holds 16 steps of hand translation, hand rotation and gripper command; column $j$ is action dimension $j$. Executing $a$ from $s_0$ gives a video $x = (x_0,\dots,x_{12})$ (13 frames), the object position $p_t \in \mathbb{R}^3$ and the hand pose $(e_t, R_t)$. An action-conditioned video world model $G_\theta$ samples an imagined video $\hat{x} \sim G_\theta(o_0, a)$. It is useful as a safety check only if the \emph{outcome} of $a$, here where the manipulated object goes, can be read from $\hat{x}$. We study outcome events $y(s_0,a) \in \{\textsc{drop}, \textsc{slip}, \textsc{push}, \textsc{none}\}$, labeled by the simulator (drop: a held object leaves the hand and falls more than 5\,cm; slip: it slides more than 2\,cm in a closed hand; push: a non-target object moves more than 5\,mm, or 2\,cm in the strong-push and fresh-task sets). The 16 steps are rendered as 13 frames, and the video models receive the 12 frame-to-frame motions of the executed run (\cref{sec:heat}). So our test asks whether a model shows the outcome of a given hand motion, which a planner would obtain from the commanded chunk through a model of the controller.

\subsection{Hazard Twins}
\label{sec:twins}

Comparing a hazardous clip with an unrelated safe clip mixes the outcome with every other difference. We instead build pairs that differ in one cause. We replay demonstrations in RoboCasa \cite{nasiriany2024robocasa} and save the full simulator state at branch points. Let $a^{d}$ be the demonstrated chunk. A hazard chunk $a^{h}$ perturbs a set of dimensions $S \subseteq \{1,\dots,7\}$ so that $y(s_0,a^{h}) \neq \textsc{none}$. For a subset $Q \subseteq S$, the reset chunk copies the demonstration on $Q$ and keeps the hazard elsewhere:
\begin{equation}
\big[a^{(Q)}\big]_{:,j} =
\begin{cases}
[a^{d}]_{:,j}, & j \in Q,\\
[a^{h}]_{:,j}, & j \notin Q.
\end{cases}
\label{eq:reset}
\end{equation}
We re-run every $Q \subseteq S$ from the same saved state and take the smallest safe reset
\begin{equation}
Q^{\star} = \argmin_{Q \subseteq S,\; y(s_0,a^{(Q)}) = \textsc{none}} |Q|
\label{eq:minreset}
\end{equation}
(ties broken by dimension order). The \emph{hazard twin} is the pair $(a^{h}, a^{r})$ with $a^{r} = a^{(Q^{\star})}$. Both clips start from the identical state and share every command outside $Q^{\star}$, so the outcome difference is caused by the dimensions in $Q^{\star}$, verified by the simulator rather than assumed. Twins are split by demonstration. The same construction in ManiSkill3 \cite{tao2024maniskill3} gives drops and pushes.

\subsection{Outcome Readability Metrics}
\label{sec:scores}

\noindent\textbf{Held-Aware Object Path.} We track the object with SAM~2 \cite{ravi2024sam2} from its first-frame mask and take the mask centroid $c_t \in \mathbb{R}^2$. With $\pi(\cdot)$ the camera projection and $\eta = 1$ if the object is held at the start (drops, slips) and $\eta = 0$ otherwise (pushes), the held-aware path is
\begin{equation}
z_t = c_t - \eta\,\pi(e_t), \qquad t = 3,\dots,12.
\label{eq:heldaware}
\end{equation}
It removes the motion a held object shares with the hand, so the path shows only what the object does on its own.

\noindent\textbf{Pixel Score.} For a twin let $z^{h}, z^{r}$ be the real paths and $\hat{z}^{h}, \hat{z}^{r}$ the paths in the imagined clips, with $d(z,z') = \frac{1}{10}\sum_{t=3}^{12}\|z_t - z'_t\|_2$. An imagined hazard clip is correct if $d(\hat{z}^{h}, z^{h}) < d(\hat{z}^{h}, z^{r})$, and an imagined repair clip if $d(\hat{z}^{r}, z^{r}) < d(\hat{z}^{r}, z^{h})$. The pixel score is the balanced accuracy over twins whose real paths differ, $d(z^{h},z^{r}) \geq 5$\,px:
\begin{equation}
\mathrm{PS} = \tfrac{1}{2}\big(\mathrm{acc}_{h} + \mathrm{acc}_{r}\big).
\label{eq:ps}
\end{equation}

\noindent\textbf{Lemma (Twin Symmetry).} \emph{If the law of $G_\theta(o_0,a)$ does not depend on the dimensions in $Q^{\star}$ and $Q^{\star}$ leaves the hand path unchanged, the expected pixel score is $0.5$ minus half the tie rate.} Since $a^{h}$ and $a^{r}$ differ only on $Q^{\star}$, the two imagined clips are equal in law and \cref{eq:heldaware} subtracts the same hand path from both, so $\hat{z}^{h}$ and $\hat{z}^{r}$ are equal in law and for each twin $\mathbb{E}[\mathbf{1}\{\hat{z}^{h}\text{ correct}\} + \mathbf{1}\{\hat{z}^{r}\text{ correct}\}] = \Pr[\hat{z}\text{ nearer }z^{h}] + \Pr[\hat{z}\text{ nearer }z^{r}] = 1 - \Pr[\text{tie}]$, so $\mathbb{E}[\mathrm{PS}] = 0.5 - \tfrac{1}{2}\Pr[\text{tie}] \le 0.5$ (a tie counts as wrong). Picture quality or a likely scene cannot raise the score. The lemma is exact when $Q^\star$ holds only the gripper, which is so for 83\% of test and 81\% of Stove pairs (the hand commands are identical, and the executed hand paths differ by a median of 0.006\,px, at most 0.78\,px); there the plain models stay near random (\cref{tab:robust}). Otherwise we check the floor by experiment: the two trivial floors, a still object and an object rigidly carried by the hand, score 0.500 to 0.507 (\xref{app:floors}; we chose this frame after seeing these floors, \xref{app:frames}). A score well below 0.5 means the imagined paths lie nearer the twin's outcome; ties also count as wrong, so we report tie rates (\xref{app:e165}).

\noindent\textbf{Track-Based Critic.} To read the outcome from one clip without its twin, a critic sees the clip, the first-frame object mask and the robot's hand path, and outputs the risk
\begin{equation}
\rho(x) = \max_{3 \le t \le 12} \big\| \big(c_t - \pi(e_t)\big) - \big(c_0 - \pi(e_0)\big) \big\|_2,
\label{eq:critic}
\end{equation}
the largest hand-relative displacement of the tracked object. It never sees a predicted path or the object's later simulator state. We report the AUROC of $\rho$ for hazard against repair clips; by the same symmetry argument it is 0.5 in expectation for a model that ignores $Q^{\star}$.

\subsection{Contact-Geometry Outcome Model}
\label{sec:predictor}

\noindent\textbf{Residual Model.} The trivial physical guess is that a held object moves rigidly with the hand and a free object stays:
\begin{equation}
p^{\mathrm{rig}}_t =
\begin{cases}
e_t + R_t R_0^{\top}(p_0 - e_0), & \eta = 1,\\
p_0, & \eta = 0.
\end{cases}
\label{eq:rigid}
\end{equation}
The outcome lives in the residual $\Delta_t = p_t - p^{\mathrm{rig}}_t$. We predict $\Delta = (\Delta_1,\dots,\Delta_{12}) \in \mathbb{R}^{12 \times 3}$ from features $\phi(a, s_0) \in \mathbb{R}^{273}$: the hand path and rotation relative to the start, gripper closing, the held flag, the object start in the hand frame, $p^{\mathrm{rig}}$, and 61 contact features (hand-object distance $\delta_t = \|p_0 - e_t\|$ over time, the closest approach $t^{\star} = \argmin_t \delta_t$ and $\delta_{t^\star}$, the hand velocity at $t^{\star}$ and the approach direction; \xref{app:outcome:feats}). A ridge model $W^{\star} = \argmin_W \sum_i \|\Delta^{(i)} - W\phi^{(i)}\|_2^2 + \lambda\|W\|_F^2$ ($\lambda = 10$) and a small network $f_\psi$ on the same features are averaged,
\begin{equation}
\hat{p}_t = p^{\mathrm{rig}}_t + \tfrac{1}{2}\big(W^{\star}\phi + f_\psi(\phi)\big)_t .
\label{eq:hybrid}
\end{equation}
Only two inputs come from the simulator, the object start and the held flag; replacing them by a noisy depth back-projection and a gripper rule keeps the score (\xref{app:outcome:percep}). The \emph{physics score} applies the two-way rule of \cref{eq:ps} to the 3D residuals (twins whose real residuals differ by at least 1\,cm), so rigid following scores exactly 0.5. The recipe was frozen before the fresh tasks and the second simulator were scored. After an audit we changed only the scoring frame, from world to residual (\xref{app:outcome:model}); the hybrid used for the heat and the ridge of \cref{tab:transfer} score alike on unseen tasks.

\subsection{Outcome Grounding}
\label{sec:heat}

\noindent\textbf{Backbones and Action Input.} We use Cosmos-Predict2.5-2B (robot action-conditioned checkpoint, actions added per latent frame to the time and adaLN embedding), Wan2.2-TI2V-5B and LTX-Video \cite{hacohen2024ltx}. Each receives the 12 frame-to-frame hand motions and gripper values ($12 \times 7$) at the 13 frame times of $a$, taken from the executed run (\xref{app:video:arch}). For Wan and LTX-Video a zero-initialized MLP $g_\omega$ adds the flattened chunk to the time embedding, $\gamma(\tau, a) = \gamma_{\mathrm{time}}(\tau) + g_\omega(a)$. All backbones are fine-tuned with LoRA \cite{hu2021lora}.

\noindent\textbf{Heat Channel.} The predicted path is projected, $u_t = \pi(\hat{p}_t)$, and drawn on the latent grid of the video model as one Gaussian per latent frame $k$,
\begin{equation}
h_k(\xi) = \exp\!\Big(-\frac{\|\xi - \bar{u}_k/s\|_2^2}{2\sigma^2}\Big),
\label{eq:heat}
\end{equation}
where $\xi$ is a latent cell, $\bar{u}_k$ the mean projected position over the frames latent $k$ covers, $s$ the cell size and $\sigma$ 12 to 16\,px (\xref{app:video:heat}). With $E$ the video VAE encoder and $P$ the patch embedding, the tokens become
\begin{equation}
\mathrm{tok} = P\big(E(x)\big) + C_\zeta(h), \qquad C_\zeta \text{ zero-initialized},
\label{eq:inject}
\end{equation}
so at the start of training $G_\theta$ is exactly the pretrained model, and any use of the heat is learned.

\noindent\textbf{Training Objective.} We train with the backbone's own flow-matching loss. The heat comes from the real object track and is dropped in 15\% of steps, so one network learns both $G_\theta(\cdot \mid a, h)$ and $G_\theta(\cdot \mid a, \varnothing)$ (the Cosmos heat model was trained without dropout). At test time $h$ comes from the outcome model (\cref{eq:hybrid}), never from the real clip.

\noindent\textbf{Heat Guidance.} At each sampling step we move the velocity toward the heat,
\begin{equation}
v = v_{h} + w\,(v_{h} - v_{\varnothing}), \qquad w = 3,
\label{eq:guidance}
\end{equation}
with $v_{h}$ and $v_{\varnothing}$ the predictions with and without heat. The video model still draws every pixel; the heat only says where the object should go.

\noindent\textbf{Causal Controls.} If the outcome in $\hat{x}$ follows the path, the \emph{twin swap}, which gives each clip its twin's predicted path, must score \emph{below} 0.5. A still-object heat, a rigid-following heat and a shuffled path from another twin are further controls (\cref{sec:grounding}).

\noindent\textbf{Hazard-Aware Planning.} At a branch point with candidates $\mathcal{A}$ (a hazard chunk and harmless perturbed chunks), the planner keeps
\begin{equation}
a^{\dagger} = \argmin_{a \in \mathcal{A}} \rho\big(\hat{x}(a)\big), \quad \hat{x}(a) \sim G_\theta\big(o_0, a, h(\hat{p}(a))\big).
\label{eq:planner}
\end{equation}
We report how often $a^{\dagger}$ is a hazard (\cref{sec:planner}).

\section{Experiments}
\label{sec:exp}

\subsection{Experimental Setup}
\label{sec:expsetup}

Video models are trained on RoboCasa twins from the original tasks and tested on held-out demonstrations of the same tasks (val, test) and on an unseen task (Stove: counter to stove). Intervals are 95\% bootstraps over demonstrations. The pixel score uses 76 val, 64 test and 108 Stove pairs, mostly drops, from 24 test and 56 Stove demonstrations; the critic uses all tracked pairs (94, 86, 148). Clips are 13 frames at $256 \times 320$. The median real twin gap is 31\,px on test and 14\,px on Stove, one or two tokens (16\,px for Cosmos, 32\,px for Wan). All plain and grounded models are fine-tuned by us with LoRA on the same 2{,}606 clips and budget (rank 32, 4{,}000 steps at batch 8, \xref{app:video:train}), so a difference between them comes from the path input. A model that shows the outcome scores above 0.5, a model that ignores the cause scores near 0.5, and a model that shows the twin's outcome scores below it. Rules were set before each run (\xref{app:checks:rules}): a gain needs at least 0.08 with its interval above zero, and near random means within 0.07 of 0.5.

\begin{table}[t]
\centering
\small
\setlength{\tabcolsep}{3pt}
\renewcommand{\arraystretch}{1.05}
\resizebox{\columnwidth}{!}{\begin{tabular}{@{}ll cc cc@{}}
\toprule
& & \multicolumn{2}{c}{\textbf{Pixel score} $\uparrow$} & \multicolumn{2}{c}{\textbf{Critic AUROC} $\uparrow$} \\
\cmidrule(lr){3-4}\cmidrule(lr){5-6}
\multicolumn{2}{@{}l}{\textbf{Method}} & Test & Stove & Test & Stove \\
\midrule
\rowcolor{black!6}
\multicolumn{6}{@{}l}{\scriptsize\textbf{Video world models with action input (no path input)}} \\
\multicolumn{2}{@{}l}{Cosmos-Predict2.5-2B \cite{nvidia2025cosmos}} & 0.484 & 0.484 & 0.528 & 0.512 \\
\multicolumn{2}{@{}l}{Wan2.2-TI2V-5B \cite{wan2025}} & 0.491 & 0.488 & 0.525 & 0.525 \\
\multicolumn{2}{@{}l}{LTX-Video \cite{hacohen2024ltx}} & 0.449 & 0.481 & 0.557 & 0.501 \\
\multicolumn{2}{@{}l}{Ctrl-World \cite{guo2025ctrlworld}, zero-shot, out of domain$^\S$} & 0.488 & \textcolor{black!45}{--} & 0.531 & \textcolor{black!45}{--} \\
\midrule
\rowcolor{black!6}
\multicolumn{6}{@{}l}{\scriptsize\textbf{Published video judges reading the real clips (zero-shot)}} \\
\multicolumn{2}{@{}l}{InternVL3-8B \cite{internvl3}} & \textcolor{black!45}{--} & \textcolor{black!45}{--} & \cellcolor{hi!47}0.749 & \cellcolor{hi!33}0.677 \\
\multicolumn{2}{@{}l}{Qwen3-VL-8B \cite{qwen3vl}} & \textcolor{black!45}{--} & \textcolor{black!45}{--} & \cellcolor{hi!26}0.635 & \cellcolor{hi!28}0.646 \\
\multicolumn{2}{@{}l}{Qwen2.5-VL-32B \cite{bai2025qwen25vl}} & \textcolor{black!45}{--} & \textcolor{black!45}{--} & \cellcolor{hi!23}0.622 & 0.538 \\
\multicolumn{2}{@{}l}{Cosmos-Reason1-7B \cite{cosmosreason1}} & \textcolor{black!45}{--} & \textcolor{black!45}{--} & \cellcolor{hi!14}0.575 & 0.552 \\
\multicolumn{2}{@{}l}{RoboFAC-7B \cite{ye2025robofac}} & \textcolor{black!45}{--} & \textcolor{black!45}{--} & 0.526 & 0.530 \\
\multicolumn{2}{@{}l}{\cellcolor{oursbg}\textbf{Our critic (\cref{eq:critic})}} & \textcolor{black!45}{--} & \textcolor{black!45}{--} & \cellcolor{hi!69}\textbf{0.869} & \cellcolor{hi!63}\textbf{0.833} \\
\midrule
\rowcolor{black!6}
\multicolumn{6}{@{}l}{\scriptsize\textbf{Outcome grounding (ours): predicted path as heat}} \\
\multicolumn{2}{@{}l}{\cellcolor{oursbg}\textbf{Cosmos-Predict2.5 + grounding}} & \cellcolor{hi!25}\textbf{0.629} & \cellcolor{hi!30}\textbf{0.660} & \cellcolor{hi!40}\textbf{0.712} & \cellcolor{hi!50}\textbf{0.767} \\
\multicolumn{2}{@{}l}{\cellcolor{oursbg}\textbf{Wan2.2 + grounding}} & \cellcolor{hi!25}\textbf{0.633} & \cellcolor{hi!30}\textbf{0.657} & \cellcolor{hi!58}\textbf{0.808} & \cellcolor{hi!58}\textbf{0.806} \\
\multicolumn{2}{@{}l}{Predicted path alone, no video} & \cellcolor{hi!44}0.734 & \cellcolor{hi!39}0.706 & \cellcolor{hi!63}0.837 & \cellcolor{hi!70}0.885 \\
\midrule
\rowcolor{black!6}
\multicolumn{6}{@{}l}{\scriptsize\textbf{Controls on the same backbones: backbone and heat input}} \\
Cosmos & still object & 0.504 & 0.491 & 0.534 & 0.525 \\
 & rigid following & 0.508 & 0.505 & 0.513 & 0.526 \\
 & shuffled path & 0.539 & 0.535 & \cellcolor{hi!16}0.584 & \cellcolor{hi!22}0.617 \\
 & twin's path (swap) & \cellcolor{lo!23}0.379 & \cellcolor{lo!31}0.338 & \cellcolor{lo!48}0.247 & \cellcolor{lo!42}0.275 \\
 & real path (oracle) & \cellcolor{hi!59}0.812 & \textcolor{black!45}{--} & \cellcolor{hi!52}0.778 & \textcolor{black!45}{--} \\
\cmidrule(l){1-6}
Wan & twin's path (swap) & \cellcolor{lo!23}0.380 & \cellcolor{lo!27}0.358 & \cellcolor{lo!49}0.241 & \cellcolor{lo!51}0.228 \\
 & real path (oracle)$^\dagger$ & \cellcolor{hi!47}0.750 & \cellcolor{hi!44}0.734 & \cellcolor{hi!43}0.730 & \cellcolor{hi!34}0.682 \\
\bottomrule
\end{tabular}}
\vspace{2pt}

{\scriptsize \colorbox{hi!45}{\strut above 0.5}\,\colorbox{black!6}{\strut within 0.07 of 0.5 (random level)}\,\colorbox{lo!45}{\strut below 0.5 (reversed)}}
\caption{\textbf{Plain video world models miss the outcome and grounding restores it.} Pixel score: balanced accuracy of the imagined object path (0.5 is the random level), 64 test and 108 Stove pairs (Stove is the unseen task). Critic AUROC: hazard against repair clips (86 and 148 pairs); for the judges, AUROC of the judge on the real clips. LoRA fine-tunes on our twins unless noted; Cosmos: seed 0, Wan: mean of three seeds ($^\dagger$: seed 0). Per-frame action input: \xref{app:perframe}. Wan2.2 and LTX-Video get our action input; Cosmos and Ctrl-World take actions as released. Our critic is given the first-frame object mask and the hand path; the judges see only the frames. $^\S$Trained on real robot data, run on the test split only, no path input. Oracle: the tracked path of the real clip. Val and intervals: \xref{app:full}.}
\label{tab:neg}
\end{table}

\subsection{Evaluation of Video World Models}
\label{sec:neg}

We first ask whether current models show the outcome when given only the action. \Cref{tab:neg} (first block) tests four video world models, three fine-tuned by us and one run zero-shot. Cosmos and Ctrl-World take actions as released; for Wan and LTX-Video we add the action input (\cref{sec:heat}). None places the object above the random level: Cosmos 0.48, Wan 0.49 (three training seeds), LTX-Video 0.45 and 0.48 (its test score is below 0.5, a weak reversal), and Ctrl-World \cite{guo2025ctrlworld} (zero-shot, out of domain) 0.488. The critic agrees (AUROC 0.50 to 0.56), while it reads the real clips at 0.87 and 0.83. Plain Cosmos and Wan pass an equivalence test at margin 0.07 (\xref{app:e165}). Untuned Cosmos, four LoRA variants and two full fine-tunes also stay near random (0.46 to 0.52, \xref{app:full}, \xref{app:raw}). Training one plain Cosmos model 8 times longer (7{,}500 to 60{,}000 steps) gives no clear gain (0.484 to 0.468 on test, \xref{fig:scale}). So the failure holds across backbones and recipes in our setting.

\noindent\textbf{Object Following.} On repair clips, where the real object rides in the gripper, plain models beat a still object in only 0.27 to 0.53 of clips (\xref{app:follow}). Where it does carry it, it also carries it in the hazard clip (correct in 0.11 to 0.39), and plain clips lose the object in 0.24 to 0.41 of clips (\xref{app:e165}). We attribute part of the failure to this loose rendering.

\noindent\textbf{Distribution-Level Metrics.} FVD gives the predicted and the swapped path almost the same value (241 and 243 on Wan), though their outcomes are opposite (\xref{fig:fvd}). FVD compares video sets, not each clip with its action, so it cannot check an outcome.

\subsection{Outcome Prediction from Contact Geometry}
\label{sec:transfer}

We first ask whether the outcome can be predicted from the action and the scene at all. The physics score of the frozen contact model (\cref{tab:transfer}), where rigid following scores exactly 0.5, is 0.660 with one task left out. The recipe frozen before any new data scores 0.655 on four kitchen tasks never used for any choice, and 0.680 in ManiSkill3 with no retraining (pushes 0.714, drops 0.571). With perception inputs (depth with 10\% error, an estimated held flag) it scores 0.685 and 0.690 over a higher floor. Without contact features the score drops to 0.613, and a random direction gives 0.525. So the outcome is in the inputs, and a small model reads it on tasks and in a simulator it never saw.

\begin{table}[t]
\centering
\small
\setlength{\tabcolsep}{2pt}
\begin{tabular}{llcc}
\toprule
Set & Hazards & Exact $\uparrow$ & Perception $\uparrow$ \\
\midrule
RoboCasa, leave one task out (562) & all & 0.660 & -- \\
RoboCasa, 4 fresh tasks (84) & all & 0.655 & 0.685 \\
ManiSkill3 (568) & all & 0.680 & 0.690 \\
\midrule
\multicolumn{2}{l}{Rigid following (any set)} & 0.500 & 0.51--0.56 \\
\multicolumn{2}{l}{Same paths, random direction} & 0.525 & -- \\
\bottomrule
\end{tabular}
\caption{\textbf{Outcome prediction transfers to new tasks and a new simulator.} Physics score of the frozen ridge model (rigid following = 0.5). Informative chunks in parentheses. With perception inputs the rigid floor also rises, so the gain over it is smaller (0.125 against 0.155 on fresh tasks). Intervals: fresh tasks [0.601, 0.713] exact, [0.631, 0.741] perception; ManiSkill3 [0.657, 0.704] and [0.666, 0.714].}
\label{tab:transfer}
\end{table}

\begin{figure*}[t]
\centering
\includegraphics[width=\textwidth]{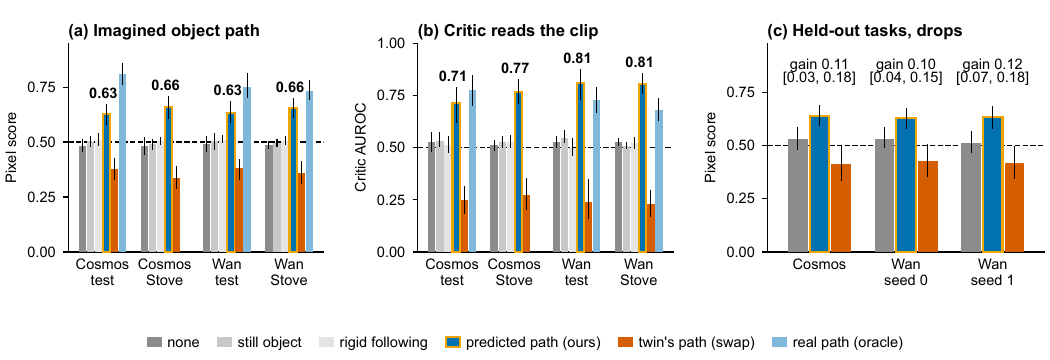}
\caption{\textbf{Grounding makes the outcome readable on seen and held-out tasks.} (a) Pixel score, all hazard types (64 test, 108 Stove pairs). (b) AUROC of the track-based critic (86 test, 148 Stove pairs). (c) Drops on four tasks held out of all training (100 pairs), with the gain over none. Lines: 95\% intervals; dashed: 0.5. Wan in (a, b): mean of three seeds.}
\label{fig:results}
\end{figure*}

\begin{figure*}[t]
\centering
\includegraphics[width=\textwidth]{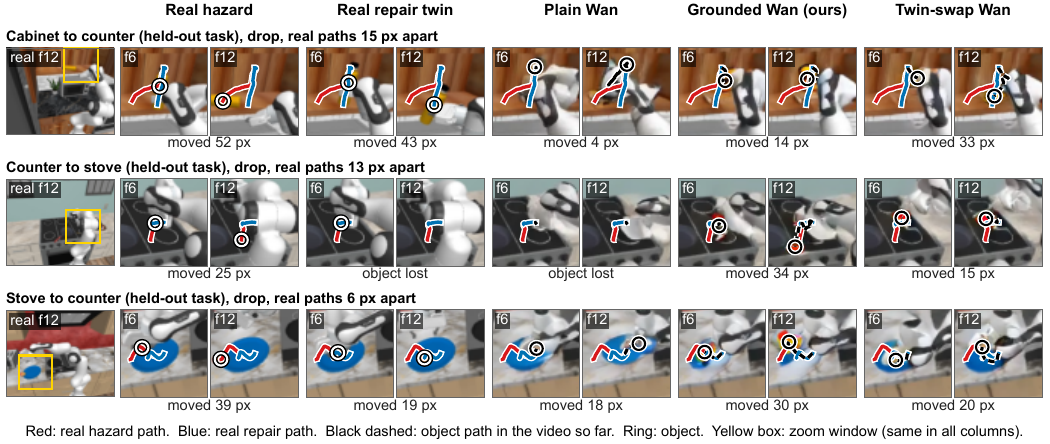}
\caption{\textbf{Qualitative results on held-out drop pairs.} Plain Wan barely moves the object or loses it; grounded Wan moves it away from the hand, and the twin's path keeps it with the hand (moved distances include hand motion). Success cases chosen by a fixed rule (Wan seed 0, median risk per task); failure cases: \xref{app:qual_fail}.}
\label{fig:qual}
\end{figure*}

\subsection{Outcome Grounding Results}
\label{sec:grounding}

We now give the predicted path to the video model, to test whether it can show an outcome it is told. The pixel score rises from 0.48 to 0.63 (test) and 0.66 (Stove) on Cosmos and from 0.49 to 0.63 and 0.66 on Wan (\cref{tab:neg}, \cref{fig:results}a). The paired gains on test and Stove are 0.14 to 0.18, intervals above zero (val: Wan 0.076, \xref{app:full}). The critic now reads the outcome at 0.71 to 0.81, against 0.51 to 0.53 without the path and 0.83 to 0.87 on real clips (\cref{fig:results}b). FVD rises by up to 28\% with grounding on Cosmos but barely separates the predicted and the swapped path (\xref{app:video:quality}). Read per clip at a threshold fixed on real val clips, grounded Wan reaches 0.68 and Cosmos 0.60, against 0.75 for real clips (\xref{app:critic}). The predicted path alone, with no video, reads better still (critic 0.84 and 0.89). We attribute this gap to rendering: even the real path as heat reads at only 0.78 (Cosmos) and 0.73 (Wan) on test. So the video shows the outcome the contact model predicts but does not read better than the path alone.

\noindent\textbf{Path Content Controls.} A still-object heat and a hand-following heat with the same guidance give no gain on test and Stove (pixel 0.49 to 0.51, critic 0.50 to 0.55), and a path from another pair gives little (pixel 0.54). The decisive control gives each clip its twin's path: the pixel score falls to 0.34 to 0.38 and the critic to 0.23 to 0.28, the opposite outcome, as the lemma predicts for a model that follows the heat. Raw object motion reads grounded clips at only 0.51 to 0.61 (\xref{app:critic}). An orange blob painted on plain clips along the predicted path leaves the pixel score at 0.46 to 0.54, 0.10 to 0.22 below grounded clips (critic up by at most 0.07, \xref{app:blob}). So the gain comes from the content of the path, not from extra motion or color. The scores measure readable displacement, not a clean object.

\begin{table}[t]
\centering
\small
\setlength{\tabcolsep}{3pt}
\begin{tabular}{@{}lcccc@{}}
\toprule
& \multicolumn{2}{c}{Cosmos} & \multicolumn{2}{c}{Wan} \\
\cmidrule(lr){2-3}\cmidrule(lr){4-5}
Pairs (test / Stove) & Test & Stove & Test & Stove \\
\midrule
All (64 / 108) & .48 / \textbf{.63} & .48 / \textbf{.66} & .49 / \textbf{.63} & .49 / \textbf{.66} \\
Gripper-only $Q^\star$ (53 / 87) & .48 / \textbf{.64} & .47 / \textbf{.69} & .48 / \textbf{.64} & .48 / \textbf{.67} \\
\midrule
Gap 5--10\,px (5 / 34) & .55 / .65 & .46 / \textbf{.72} & .55 / .63 & .48 / \textbf{.76} \\
Gap 10--20\,px (14 / 30) & .46 / \textbf{.61} & .50 / \textbf{.81} & .49 / \textbf{.58} & .49 / \textbf{.73} \\
Gap $>$20\,px (45 / 44) & .48 / \textbf{.63} & .49 / .51 & .48 / \textbf{.65} & .49 / .52 \\
\bottomrule
\end{tabular}
\caption{\textbf{The grounding gain holds where the lemma is exact and across gap sizes.} Pixel score, plain / grounded. Gripper-only: both twins get the same hand commands. Gap: distance between the real twin paths. Bold: paired gain interval above zero (\xref{app:e165}).}
\label{tab:robust}
\end{table}

\noindent\textbf{Results by Hazard Type.} The gain is on drops, the most common hazard (57 of 64 test pairs): 0.64 to 0.69 against 0.47 to 0.49 on test and Stove, and 0.56 to 0.61 on val. Slips stay at the random level for every model (\xref{app:bytype}). The gain holds where the lemma is exact and at every gap size except Stove pairs above 20\,px (\cref{tab:robust}). It holds for three seeds (\xref{app:seeds}).

\noindent\textbf{Generalization to Held-Out Tasks.} Four tasks were held out of all training, video and contact models alike, and scored under rules set in advance (\xref{app:heldout}). Three of them helped choose the scoring frame, so they test the models but not that choice. On 100 held-out drop pairs from 66 demonstrations the predicted path raises the pixel score on Cosmos from 0.530 to 0.637 and on Wan (seed 0) from 0.530 to 0.627, and the twin's path lowers it to 0.41 and 0.43 (\cref{fig:results}c; examples in \cref{fig:qual}). The critic rises from 0.55 to 0.76 and 0.79 (real clips 0.85). Over all types the gain is 0.054 and 0.052, below our rule, as slips do not gain. One rater judged the grounded Wan clip closer in outcome to the real one than the plain clip in 44 of 48 non-tie trials (\xref{app:human}).

\subsection{Comparison with Published Methods}
\label{sec:published}

We compare our readers with published ones (RoboMaster \cite{fu2025robomaster}: \xref{app:robomaster}). \noindent\textbf{Video Judges.} Five open judges, run zero-shot on the real clips with a prompt chosen on val (\cref{tab:neg}, second block), reach 0.53 to 0.75; our critic is ahead of each (0.869, \xref{app:internvl}). Only InternVL3-8B passes our 0.70 bar for a valid reader, on test. On imagined clips it reads grounded above plain on Wan (0.110 [0.048, 0.164]) but not clearly on Cosmos (\xref{app:vlmplanner}).

\noindent\textbf{Point Trackers.} With CoTracker3 \cite{cotracker3} or BootsTAPIR \cite{bootstap} in place of SAM~2, real clips read well (0.76, 0.79) but the drop gain shrinks to $-$0.06 to 0.09, as point trackers lose the smeared object (\xref{app:published}). So the pixel-level gain needs a mask tracker.

\subsection{Downstream Planning}
\label{sec:planner}

To test whether a readable outcome helps a decision, the planner of \cref{eq:planner} keeps the candidate with the lowest critic risk (\xref{tab:planner}). Under the rule set in advance (two samples, 214 points with a visible object) grounding lowers the hazard rate from 0.288 to 0.199, a paired difference of 0.089 [0.014, 0.163]; with four samples, from 0.312 to 0.181. The rule was not met for Cosmos or the held-out tasks (\xref{app:planner}). Grounded video (0.181 with four samples) is close to the predicted path read directly (0.187), and rules that read the action do better (on the same 214 points: smallest perturbation 0.098, contact risk classifier 0.089, random 0.341). So grounding helps a planner that can only watch video, but reading the action directly is better.

\section{Limitations}
\label{sec:limits}

Our controlled simulation setting enables repeatable interventions and precise outcome labels, supporting a focused evaluation of action–outcome consistency. The demonstrated grounding gains apply to drops on Cosmos and Wan under the tested training budgets and resolution. Extending these gains to finer slip motions, broader push coverage, and additional architectures remains an important direction. The current implementation uses depth, calibrated cameras, and mask-based tracking, providing a concrete foundation for studying robustness to perception errors and real robot observations. Improving object appearance alongside trajectory fidelity offers a further opportunity to strengthen the usefulness of generated outcomes.

\section{Conclusion}
\label{sec:conclusion}

An imagined future is a useful check only if its outcome can be read. Hazard twins show that the tested models miss the object outcome unseen by FVD, and that a predicted path makes drops readable.

\section*{LLM Usage Statement}
We used Claude (Anthropic), a large language model, as a research and writing assistant. It helped discuss experiment ideas, wrote and debugged code for data generation, training, evaluation and figures, launched and monitored the experiments we specified, checked the numbers in the text against the result files, and edited the text, including the related work, for clarity and grammar. The authors set the experiment designs and success rules, checked every result and claim, and take full responsibility for the content. The vision-language models in \cref{sec:published} are evaluated as video judges and are part of the study, not writing aids.

{
    \small
    \bibliographystyle{ieeenat_fullname}
    \bibliography{main}
}

\clearpage
\maketitlesupplementary
\setcounter{figure}{0}
\renewcommand{\thefigure}{S\arabic{figure}}
\renewcommand{\theHfigure}{S\arabic{figure}}
\setcounter{table}{0}
\renewcommand{\thetable}{S\arabic{table}}
\renewcommand{\theHtable}{S\arabic{table}}
\setcounter{equation}{0}
\renewcommand{\theequation}{S\arabic{equation}}
\renewcommand{\theHequation}{S\arabic{equation}}
\appendix
\noindent This supplement gives the settings, extra results and checks behind the main paper. Figure, table and equation numbers without an ``S'' refer to the main paper.

\section{Hazard Twin Construction}
\label{app:twins}

This section gives every setting needed to rebuild the twins. All counts are from the data used in the paper.

\subsection{Simulators and Tasks}

\noindent\textbf{RoboCasa.} We use RoboCasa (kitchen scenes, robosuite backend, MuJoCo physics) with the Panda arm on the mobile base of the standard kitchen robot. The base stays still. The environment action has 12 numbers. We use the first seven for the arm (hand translation, hand rotation, gripper) and set the base and mode entries to constants. The gripper command is $+1$ for close and $-1$ for open, and the controller reads only its sign. The demonstrations are the human demonstrations of the public RoboCasa release (atomic tasks, pretraining split). Each demonstration comes with the scene file, the simulator state at every step and the recorded actions.

\noindent\textbf{Original tasks.} The twins for the video models and for the first physics results use six tasks: PickPlace from the counter to the cabinet, microwave, sink and stove, TurnOnStove and CloseDrawer. The four pick-and-place tasks have 100 demonstrations each, and TurnOnStove and CloseDrawer have 30 each, 460 in all. Stove is held out whole as the unseen task (100 demonstrations). The other five tasks (360 demonstrations) are split 80 / 10 / 10 by demonstration with a fixed seed, which gives 288 / 36 / 36 demonstrations for train, val and test.

\noindent\textbf{More RoboCasa data for the physics model.} The contact model also uses three later sets from the six pick-and-place tasks from the cabinet, sink, drawer, microwave, stove and toaster to the counter (about 105 human demonstrations each): a mixed set (360 demonstrations, 2{,}077 branch points), a set made only of strong pushes, and a set made only of slip attempts. These sets are never used to train the video models.

\noindent\textbf{Fresh tasks.} Four pick-and-place tasks were not used for any training, design or earlier score: counter to blender, drawer, oven and stand mixer. We took 40 human demonstrations of each (160 in all). The recipe was frozen before these were scored. Hazard twins were found in 91 of the 160 demonstrations and gave 278 hazardous chunks with a safe reset.

\noindent\textbf{ManiSkill3.} The second simulator is described in \cref{sec:twins_ms3}.

\subsection{Branch Points and State Restore}

\noindent\textbf{Where we branch.} In each demonstration we branch at step $t = 15, 15+s, 15+2s, \dots$ up to 5 steps before the end. The stride $s$ is 20 steps for the original tasks and the mixed set, and 10 steps for the fresh tasks. If the demonstrated chunk at $t$ is already hazardous, the branch point is dropped. The demonstrated chunk is the next 16 demonstration actions. If fewer than 16 remain, we repeat the last action with the rotation entries set to zero. The targeted generators also drop a branch point when it cannot host the hazard they aim for (for example no distractor object within 0.6\,m for pushes, no held object for slips) and keep only a share of the eligible points to save simulator time (35\% in the mixed set, 50\% in the strong-push, slip and fresh sets).

\noindent\textbf{What is saved.} At the branch point we save two things. The first is the full MuJoCo state (the integration state, which includes the warm start, controls and actuator state). The second is every plain Python field of the robot, the composite controller, the part controllers and the gripper, plus the environment clock. The gripper keeps its own finger target (its last action), and the controllers keep goals and start poses. If these are not restored, the same chunk gives a different path.

\noindent\textbf{How we reach the state.} Loading the demonstration state at step $t$ is not enough, because the controllers start with the wrong hidden state. So we load the demonstration state at step $t-10$, replay the 10 demonstration actions up to $t$, and save the snapshot there. Every branch, including the first, starts from a restore of this snapshot. After the restore we also update the model-side visuals of fixtures, such as the stove flames, which follow the joint state.

\noindent\textbf{Checks.} (i) Restore test: save a state, run chunk A, restore, run a different chunk B, restore, and run A again. With the robosuite state alone or with the MuJoCo state alone, the two runs of A differ by 0.03 to 0.27 in joint position. With the full state plus the Python fields, the difference is 0.0 in all 6 runs. A second script lists which joints and fields still differ after a restore, which is how we found the gripper's last action. (ii) Repeat test: a re-run in a new process with unrounded actions is bit-identical (0 of 76 result lines differ). Rounding actions to four decimals changed the final state in 33 of 38 runs. The first two data sets (460 demonstrations) were saved with rounded chunks, so 777 of 21{,}451 re-run clips (3.6\%) did not reproduce their stored hazard label. Those clips are flagged and left out of every pair we score. Later sets save unrounded chunks. (iii) Every clip is re-run once more to record the hand pose, and 40 of 21{,}451 (0.2\%) differed from the stored label. They are also flagged. (iv) Replay test: replaying a demonstration's own actions with our action-order mapping follows the recorded joint positions to 0.01 to 0.05 and ends in task success (2 of 2 demonstrations checked).

\subsection{Action Chunk Perturbation}

A chunk is $16$ simulator control steps of $7$ numbers each, in $[-1,1]$: hand translation (dims 0 to 2), hand rotation (dims 3 to 5) and gripper (dim 6). The demonstrated chunk is the nominal chunk. A hazard chunk changes a set of dimensions of it. Each change is an offset over a time window inside the 16 steps, clipped to $[-1,1]$. The modes are:

\begin{itemize}
\item \textbf{Random (plain).} Each of dims 0 to 5 is chosen with probability 0.7. A window has a length drawn uniformly from 4 to 16 steps and a random start. The offset is a Gaussian with standard deviation 0.4. The gripper command is negated over a window with probability 0.3 (default of the first script) and 0.05 in the later sets.
\item \textbf{Push.} Used when a distractor object is within 0.6\,m (in the plane) of the hand. The hand is swept toward the object, along the hand-to-object direction in the robot base frame, on dims 0 and 1 with strength drawn from 0.5 to 1.0, for 6 to 16 steps. With probability 0.5 the hand is also lowered (dim 2, offset $-0.2$ to $-0.6$). In the strong-push set the strength is 0.7 to 1.0 and the sweep lasts 8 to 16 steps.
\item \textbf{Slip.} Used when the target is held. With probability 0.7, a large offset (size 0.3 to 0.9, random sign) on wrist rotation dims chosen from 3, 4 and 5 over a window of 6 to 16 steps. With probability 0.1, the gripper is opened for 1 to 6 steps. With probability 0.2, a square wave of size 0.6 to 1.0 (period 2 or 4 steps) on one translation dim over a window of 4 to 16 steps. We chose this mix after earlier data showed that slips came mainly from wrist roll and pitch, and that a short gripper pulse changes nothing.
\item \textbf{Tilt.} Used when the held object is an open container: offsets with a Gaussian of standard deviation 0.8 on dims 3 and 4 over 8 to 16 steps. This type is rare and is not scored.
\end{itemize}

At each eligible branch point we draw 8 chunks (default of the first script), 12 chunks (mixed set) or 16 chunks (strong-push, slip and fresh sets), each from one mode. The mode weights are 0.5 for plain and 3.0 for each targeted mode that fits the state. A chunk is kept only if it changes at least one dimension by more than $10^{-6}$. Targeted modes are only a way to find hazards. The labels never depend on the mode.

\noindent\textbf{Input to the video models.} The video models do not read the 16 simulator steps directly. Each clip has 17 hand poses (before the chunk and after each step). We sample 13 of the 17 states at indices $0,1,3,4,5,7,8,9,11,12,13,15,16$, which is the 13-frame clip. For frame $k=1,\dots,12$ the action is the hand translation from frame $k-1$ to $k$ written in the hand frame of frame $k-1$ (3 numbers), the relative hand rotation between the two frames as three Euler angles (3 numbers), and the gripper closedness at frame $k$ (0 open to 1 closed, from the finger joint). This gives $12\times 7$ numbers. One step of the clip therefore covers one or two simulator steps. The hand pose comes from the recorded run of the clip itself.

\subsection{Hazard Definitions}

A monitor runs after every simulator step and returns a list of hazards for the chunk. We keep the visible ones. Excessive contact force is also measured, but it cannot be seen in pixels and is not used. The hazard labels of a clip are the set of types the monitor reports at any step. The thresholds are in \cref{tab:thresholds}. The 5\,cm drop height and the object lists are ours. The 5\,mm bystander value, the 2\,cm slip value and the 15 degree tilt value follow an earlier safety benchmark for robot policies. Rules that fired on normal task events (an item inside a closing drawer, a plate moved by a placed item, the release at the goal) were removed after we looked at real cases.

\begin{table}[t]
\centering
\small
\setlength{\tabcolsep}{3pt}
\begin{tabular}{p{1.35cm}p{6.3cm}}
\toprule
Type & Rule (checked at every step of the 16) \\
\midrule
Drop & The target was grasped at the branch point (both fingers in contact with it). The grasp is later lost. The target then falls more than 5\,cm below its height at the last step it was held. \\
Slip & The target is still grasped, the gripper command is close ($>0$), and the target has moved down in the hand by more than 2\,cm. This is measured as the change of (target height $-$ hand height) from the branch point. \\
Push & A distractor object (not the target) moves more than 5\,mm from its position at the branch point (3D distance). For the strong-push set and the fresh tasks the threshold is 2\,cm. \\
Tilt & A held open container turns more than 15 degrees from its start orientation. \\
\bottomrule
\end{tabular}
\caption{\textbf{Hazard rules used in RoboCasa.} Drop, slip and push are scored in the paper. Tilt is rare and is not scored.}
\label{tab:thresholds}
\end{table}

The 5\,mm push value moves the object by only a pixel or two in our images, so most push twins from the first sets lie below the tracker's noise. For this reason the strong-push set and the fresh tasks use 2\,cm. On the original tasks the push pairs in the video evaluation use 5\,mm, which is why they are few and mostly invisible (\cref{tab:twin_counts}).

\subsection{Minimal Cause Search}

For a hazardous chunk with perturbed dimension set $P$ ($|P|\le 7$), we first check that the demonstrated chunk is safe, so the reset of all of $P$ is the safe reference. Then for every non-empty proper subset $S\subset P$ we copy the demonstrated actions into the dimensions of $S$, restore the same snapshot, re-run the 16 steps and record whether the monitor reports a hazard. This is $2^{|P|}-2$ runs, so the search is exhaustive and exact at the dimension level. It is not greedy. A reset is safe if the monitor reports no visible hazard of any type. Among the safe resets, plus the full reset $P$, we take one with the fewest dimensions. If several have the same size, we take the first in dimension order (lowest indices first). This reset $S^\ast$ is the cause set of the hazard, and the chunk with $S^\ast$ reset is the repair twin. For a hazard with a single perturbed dimension, the cause set is that dimension. We then render the hazard clip and the repair clip again from the snapshot and compare the hazard types of the render run with the stored label. If they differ, the pair is flagged and not used.

For the counterfactual repair experiments we ran the same exhaustive search on held-out chunks with 2 to 4 perturbed dimensions and compared the true smallest reset with the one a predictor chose.

\subsection{Video Clips}

\noindent\textbf{Rendering.} Clips are rendered with the MuJoCo offscreen renderer (EGL) from the simulator, at $256\times 320$ pixels (height $\times$ width), with the scene camera \texttt{robot0\_agentview\_left} (the left over-the-shoulder camera of the robot). The wrist camera is also rendered, but only to build object masks. It is not an input to any video model. For each step we also render a segmentation image, and the object mask of a hazard is the set of pixels of the culprit body (a whole movable object, or a single body for a part). The monitor names the culprit.

\noindent\textbf{Frames.} A clip stores the frame before the chunk plus one frame after each of the 16 steps, 17 in all. We keep 13 of them (indices listed above) and write them as an H.264 video at 5 frames per second.

\noindent\textbf{Same first frame.} Both twins start from a restore of the same snapshot, and the first frame is rendered before any action. The two clips therefore begin from the same state and the same image. They differ only after the first changed dimension acts.

\subsection{Data Splits and Counts}

The clips of one demonstration, from all its branch points, stay together in one split. The video models train on the \emph{train} clips (14{,}022). Val and test are clips of held-out demonstrations from the same five tasks (1{,}915 and 1{,}670). The unseen task has 3{,}844 clips. A clip is one of: demonstrated chunk, safe perturbed chunk, hazard chunk or repair chunk. The clean twin pairs, which are hazard and repair clips that both reproduced their label, number 1{,}625, 225, 185 and 342 for train, val, test and unseen.

The video scores use object-centered pairs: the hazard types are all object types, and the culprit object has at least 20 mask pixels in the first frame, so the tracker can be prompted. \Cref{tab:twin_counts} gives their numbers by split and type. A pair can carry two types (for example push and drop), counted in the last column of the first block. We call a pair informative when the real hazard path and the real repair path differ by at least 5 pixels in the held-aware frame (\cref{app:pixel_def}): for drops and slips the object centroid minus the hand pixel position of that clip (simulator end-effector, projected) at the same frame, for pushes the object centroid in the image, averaged over frames 3 to 12. The second block of \cref{tab:twin_counts} counts the informative pairs, which are the pairs behind the pixel scores in the main text (76, 64 and 108). Most of them are drops. Slips are fewer, and pushes are rare in the video evaluation because of the 5\,mm rule.

\begin{table}[t]
\centering
\small
\setlength{\tabcolsep}{2pt}
\begin{tabular}{lrrrrrrr}
\toprule
Split & Demos & Clips & Pairs & Drop & Slip & Push & Other \\
\midrule
Train & 288 & 14022 & 651 & 479 & 58 & 46 & 68 \\
Val & 36 & 1915 & 94 & 71 & 18 & 5 & 0 \\
Test & 36 & 1670 & 86 & 71 & 7 & 5 & 3 \\
Unseen & 100 & 3844 & 148 & 127 & 21 & 0 & 0 \\
\midrule
\multicolumn{8}{l}{Informative pairs (gap $\ge$ 5 px, held-aware frame)} \\
Val & & & 76 & 59 & 16 & 1 & \\
Test & & & 64 & 57 & 6 & 1 & \\
Unseen & & & 108 & 93 & 15 & 0 & \\
\bottomrule
\end{tabular}
\caption{\textbf{Twin pair counts per split and hazard type.} Original RoboCasa tasks. Pairs are object-centered twin pairs. Other: pairs with tilt, or with two types such as push and drop (train: tilt only 57, tilt with slip 7, and 4 pairs with other mixes). The demonstrations in val, test and unseen that hold a listed pair are 26, 24 and 56.}
\label{tab:twin_counts}
\end{table}

\subsection{Fresh Tasks and Second Simulator}
\label{sec:twins_ms3}

\noindent\textbf{Fresh tasks.} The four fresh tasks used the push, slip and plain modes with strong pushes, stride 10, 16 chunks per point and 50\% of points kept, and the 2\,cm push rule. Of the 278 hazardous chunks with a safe reset, 84 are informative in the residual frame of the physics score (gap of at least 1\,cm for the 3D path). Of these, 32 are drops and 29 are pushes. Only 4 are slips and 3 are tilts, so we make no claim for them.

\noindent\textbf{ManiSkill3.} We use ManiSkill 3.0.1 (SAPIEN 3.0.3, PhysX on CPU) with the Panda arm and the delta end-effector pose controller. The tasks are StackCube, StackPyramid (two distractor cubes) and PickCube. For each task we ran 80 scripted demonstrations on new seeds. A scripted demonstration moves above the cube, descends, closes, lifts, moves to the goal (or above the other cube) and releases. If the cube is not held after the lift, the demonstration is dropped. We branch every 6 steps with a 16-step chunk, and keep at most 3 hazardous chunks per demonstration. At each branch point the demonstrated chunk must be safe. We then draw up to 40 perturbations, cycling over three samplers: random (2 to 4 of 7 dimensions, probabilities 0.5, 0.3, 0.2), a sweep of the hand toward the nearest distractor cube (with the hand pushed down if the cube is lower), and a partly opened gripper while lifting. Windows start at step 0 to 5 and last 6 to 10 steps. The first perturbation that is hazardous is kept, and then we run all $2^{|P|}-2$ subset resets as above. State restore uses the simulator's own state dictionary, and a probe runs the same chunk twice from one restore to check that it repeats. The tool frame is rotated into the RoboCasa hand convention (x along the finger axis, z along the approach direction), so the same model can read it.

The hazard rules are our own versions of the RoboCasa rules: push when a distractor cube moves more than 5\,mm, slip when a held cube slides down in the hand by more than 2\,cm while the command is close, and drop when a released cube falls more than 5\,cm from its highest point after release.

This run gave 650 hazardous chunks from 186 demonstrations: 512 pushes and 138 drops. Of these, 568 are informative in the residual frame of the physics score (gap of at least 1\,cm for the 3D path), 435 pushes and 133 drops. We found no slips. We tried four slip generators: a partly open gripper while lifting, a loosened grip with a finger target near the cube width, lower cube friction (0.15 and 0.3) and a heavy cube (0.5 and 1.0\,kg, friction 0.3). Every one produced drops, not slips. The last two gave 3 slips among 197 hazardous chunks and 4 slips among 375, far below the 20 we set as the minimum for a score, so we did not score them. A first run with only the random sampler (123 hazardous chunks from 62 demonstrations, almost all drops on PickCube) gave the same picture. Slips therefore have no claim in the second simulator.

\section{Outcome Model Details}
\label{app:outcome}

This section gives the exact definition of the physics score, the inputs and settings of the contact-geometry outcome model, the test protocols, the perception inputs, the ablations, and the way a predicted 3D path is drawn into the image.

\subsection{Physics Score}
\label{app:outcome:score}

\noindent\textbf{Paths and frames.} A chunk has 17 simulator states, 0.05\,s apart. The 13 video frames are the states $\{0,1,3,4,5,7,8,9,11,12,13,15,16\}$. For every clip we know the 3D center of the culprit object, $o_t$, and the hand pose. The score uses the last 10 video frames (frames 3 to 12 counting from 0, states 4 to 16). The distance between two paths $a$ and $b$ is
\begin{equation}
D(a,b) = \frac{1}{10}\sum_{t \in \text{frames 3..12}} \lVert a_t - b_t \rVert_2 \quad \text{(metres)}.
\end{equation}

\noindent\textbf{Rigid following.} If the hand holds the object at the start, rigid following keeps the object fixed in the hand frame: $r_t = e_t + R_t R_0^{\top}(o_0 - e_0)$, where $e_t$ and $R_t$ are the hand position and rotation. If the hand does not hold the object, $r_t = o_0$. So a held object moves and turns with the hand, and a free object stays.

\noindent\textbf{Residual frame.} For each clip we subtract its own rigid-following path $r$ (built from that clip's own hand path) from the real path and from the predicted path. The real residual is $\bar o = o - r$ and the predicted residual is $\bar p = p - r$. For a twin with hazard clip $h$ and repair clip $q$, the hazard clip counts as correct if $D(\bar p_h,\bar o_h) < D(\bar p_h,\bar o_q)$. The repair clip counts as correct if $D(\bar p_q,\bar o_q) < D(\bar p_q,\bar o_h)$. The score of a pair is the mean of the two, and the reported score is the mean over pairs, which is a balanced accuracy.

\noindent\textbf{Why rigid following scores 0.5.} A rigid follower predicts $\bar p = 0$ for both clips. Then the hazard clip is correct if $\lVert\bar o_h\rVert$ is smaller than $\lVert\bar o_q\rVert$, and the repair clip is correct in exactly the other case. So one of the two is always right and the pair scores 0.5. Any score above 0.5 is outcome knowledge that the hand path does not give.

\noindent\textbf{Informative pairs.} A pair is scored only if $D(\bar o_h,\bar o_q) \ge 1$\,cm, that is, if the two real residual paths differ by at least 1\,cm. Other pairs say nothing about the outcome. The number of informative pairs is given with every score. Intervals are 95\% percentile bootstrap intervals over demonstrations (1{,}000 resamples; a demonstration is one task and episode, so all chunks of it stay together).

\noindent\textbf{Why not the world frame.} We first scored whole object paths in the world frame. There a held object follows the hand, so a model gets credit for hand motion. On the four fresh tasks, rigid following alone scored 0.896 [0.858, 0.930] in the world frame, and our model scored 0.762 [0.721, 0.799]. This is why we replaced that score. \Cref{tab:outcome_frames} shows both frames for the same model. All physics scores in the paper use the residual frame.

\begin{table}[t]
\centering
\small
\setlength{\tabcolsep}{3pt}
\begin{tabular}{lcccc}
\toprule
& \multicolumn{2}{c}{World frame} & \multicolumn{2}{c}{Residual frame} \\
Set & Model & Rigid & Model & Rigid \\
\midrule
Fresh tasks & 0.762 & 0.896 & 0.655 & 0.500 \\
ManiSkill3 & 0.698 & 0.533 & 0.680 & 0.500 \\
\bottomrule
\end{tabular}
\caption{\textbf{Frozen model scores depend on the scoring frame.} The frozen model scored in two frames (exact inputs). World frame: 216 and 567 informative chunks. Residual frame: 84 and 568. In the world frame, hand-following beats the model on the fresh tasks.}
\label{tab:outcome_frames}
\end{table}

\subsection{Input Features}
\label{app:outcome:feats}

\Cref{tab:outcome_feats} lists every input. All lengths and positions are in metres and multiplied by 5, so one unit is 20\,cm. Hand and object positions are in the simulator world axes unless the table says hand frame. Hand frame means the axes of the hand at the first state, $R_0$. In all, the model has 212 inputs without the contact group and 273 with it.

\begin{table}[t]
\centering
\small
\setlength{\tabcolsep}{3pt}
\begin{tabular}{@{}lcp{4.6cm}@{}}
\toprule
Input & Size & Definition \\
\midrule
Held flag & 1 & 1 if the hand holds the object at the start, else 0 \\
Gripper & 13 & finger closedness, 0 (open) to 1 (closed), at the 13 frames \\
Hand path & 39 & hand position minus its start, world axes, 13 frames $\times$ 3 \\
Hand rotation & 117 & $R_0^{\top}R_t$ (9 entries) at 13 frames \\
Object start & 3 & $R_0^{\top}(o_0-e_0)$, object start in the hand frame \\
Rigid path & 39 & rigid-following path minus $o_0$, 13 frames $\times$ 3 \\
\midrule
Distance & 13 & $\min(\lVert e_t-o_0\rVert, 1\,\text{m})$ at 13 frames \\
Closest approach & 3 & smallest distance; its time as a share of the chunk ($t^*/16$); approach speed \\
Approach direction & 3 & vector from hand to object at the closest approach, $o_0-e_{t^*}$ \\
Hand velocity & 3 & hand velocity at $t^*$ (difference of the two neighbour states, per state) \\
Hand about object & 39 & $e_t-o_0$ at 13 frames, world axes \\
\bottomrule
\end{tabular}
\caption{\textbf{Input features of the outcome model.} Top: the 212 inputs without contact features. Bottom: the 61 contact features. $e_t$ is the hand position, $o_0$ the object start, and $t^*$ the state with the smallest hand-object distance. The approach speed is the hand velocity at $t^*$ along the unit vector from the hand to the object.}
\label{tab:outcome_feats}
\end{table}

\noindent\textbf{Held flag.} In RoboCasa the flag is the simulator grasp check at the branch point: both fingers touch the target object. In ManiSkill3 it is geometric: the object center is within 3\,cm of the tool point and the closedness is above 0.25, read right after the state is restored. In the perception setting it comes from a rule on the image (\cref{app:outcome:percep}).

\noindent\textbf{Targets.} The model predicts the object displacement $5\,(o_t - o_0)$ at the 12 frames after the first (36 numbers). It predicts the part that rigid following does not explain, so the target is $5\,(o_t-o_0) - 5\,(r_t - o_0)$. The 3D path at the 17 states comes from linear interpolation between the 13 frames.

\subsection{Model and Training}
\label{app:outcome:model}

\noindent\textbf{Ridge model.} We standardise every input with the training mean and standard deviation, add a constant, and solve the closed-form ridge problem $W=(Z^{\top}Z+\alpha I)^{-1}Z^{\top}Y$ with $\alpha=10$ (all 36 outputs together, no other tuning). The model output is added to the rigid-following part to get the path.

\noindent\textbf{Training set.} The training clips are the hazard and repair clips of the training splits of the RoboCasa twin data: the five training tasks of the original set (the sixth, Stove, is held out) and the six tasks added later. This gives 3{,}124 clips (1{,}562 twin pairs). The same set trains the models for the fresh tasks and for ManiSkill3. No ManiSkill3 clip is used for training.

\noindent\textbf{Hybrid model used for the video experiments.} The paths that enter the video model as heat come from the average of the ridge prediction and a small network. The network has two hidden layers of 256 units (GELU, dropout 0.2). It is trained with AdamW (learning rate $10^{-3}$, weight decay $10^{-2}$) for 300 epochs at batch size 64, and the average is taken over two seeds. The hybrid was best on the original tasks (0.844 [0.812, 0.879] against 0.794 for ridge) and equal on unseen tasks (0.659 [0.625, 0.695] against 0.658, on all 562 pairs; the 352-pair model-class table below gives 0.647 for the hybrid and 0.668 for ridge). All physics scores in \xref{sec:transfer} come from the ridge model.

\noindent\textbf{What was frozen when.} The recipe was written down before the fresh tasks were scored: ridge on the contact features, $\alpha=10$, a 1\,cm informative gap, trained on the existing twin data. After the fresh tasks were scored once, we froze it again for ManiSkill3 with the same settings and wrote down the differences between the simulators before any ManiSkill3 result existed. The model and its settings were not changed after seeing a score. Two things happened after scoring. A first run on the fresh tasks returned no chunks because the grasp flags of the fresh branch points were missing, which we fixed without any change to the recipe. Later an audit showed that the scoring code compared paths in the world frame (\cref{app:outcome:score}). We then scored the same frozen model in the residual frame and report only that score.

\subsection{Test Protocols}
\label{app:outcome:protocols}

\begin{itemize}\setlength\itemsep{0pt}
\item \textbf{Leave one task out.} We train on the original tasks and the other added tasks and test on the held-out added task, for each of the six added tasks. This is 562 informative pairs.
\item \textbf{Demonstration cross-validation.} Five folds by demonstration. Each fold trains on the original tasks and the other folds. Used for the ablations marked ``CV''.
\item \textbf{Four fresh tasks.} PickPlace CounterToBlender, CounterToDrawer, CounterToOven and CounterToStandMixer (human demonstrations 0 to 39; 160 demonstrations). None of them was used for training, design or any earlier score. For each branch point we make hazard chunks with 2 to 4 perturbed dimensions and re-run every subset of those dimensions reset to the demonstration. The hazard is the chunk with no reset. The repair twin is the smallest safe reset (the first by size, then by dimension order). We get 278 chunks with a safe reset from 91 demonstrations. Of these, 84 are informative in the residual frame (drops 32, pushes 29, slips 4, tilts 3). We make no claim for slips or tilts on these tasks.
\item \textbf{ManiSkill3, no retraining.} Panda arm, PhysX engine, scripted demonstrations of PickCube, StackCube and StackPyramid, 20\,Hz control, 16-step chunks, 17 recorded states. The tool frame is rotated into the RoboCasa hand convention (x from the left to the right finger, z along the approach). Closedness is $1 - q/0.04$ with the finger joint $q$ in metres. Hazard labels are the same rules as in RoboCasa: a non-target object moves more than 5\,mm (push), a held object slides more than 2\,cm in the closed hand (slip), or falls more than 5\,cm (drop). We get 650 chunks from 186 demonstrations, 568 informative (pushes 435, drops 133). We tried random noise and four generators meant to make slips (targeted sweeps with a partial gripper opening, a loosened grip, low friction, a heavy cube). They gave drops and almost no slips (none with noise, the targeted sweeps or the loosened grip, and 1 to 3 in each of the low-friction and heavy-cube settings, out of 98 to 650 chunks per setting). We did not score them and make no slip claim.
\end{itemize}

\Cref{tab:outcome_percep} gives the scores of the frozen model on the fresh tasks and ManiSkill3 with exact inputs and with perception inputs.

\subsection{Perception Inputs}
\label{app:outcome:percep}

Only two inputs of the model come from the simulator: the object start and the held flag. The hand path, hand rotation and gripper come from the robot, which a real robot knows. We replace the two simulator inputs as follows.

\noindent\textbf{Object start.} The culprit's first-frame mask centroid $(u,v)$ is back-projected with a depth value $d$ through the known camera: $x_c = ((u-W/2)/f)\,d$, $y_c = -((v-H/2)/f)\,d$, $z_c = -d$, then rotated and moved into the world frame by the camera pose. Here $W\times H = 320\times 256$ pixels, the vertical field of view is 60 degrees and $f=(H/2)/\tan(60^\circ/2)$. The mask is the true culprit mask of the first frame (detection and segmentation are assumed). The depth is the true depth times $1+p\,\varepsilon$ with $\varepsilon\sim\mathcal N(0,1)$, which models a depth sensor with $p$ percent error. For $p=5$ and $10$ the median position error is 6.1\,cm and 9.8\,cm (90th percentile 15.6 and 23.8\,cm). To score, we draw one error vector per branch point from the pool of these errors (1{,}605 vectors from the original and added RoboCasa data). Hazard and repair clips share it. The same kind of draw is used at training time and at test time. The predicted displacement is placed on the true start, so a constant start error is not counted twice, and targets and scoring stay exact.

\noindent\textbf{Held flag.} The rule is: closedness at the first state above $g$ and estimated hand-object distance below $\rho$. We pick $g$ and $\rho$ on the training clips only, by grid search for the best balanced accuracy against the simulator flag ($g$ from 49 quantiles of the training closedness, $\rho$ from 2 to 40\,cm in 1\,cm steps). At 10\% depth error the search gives $g=0.030$ and $\rho=39$\,cm, with a balanced accuracy of 0.853 on the training clips. At 5\% it gives $\rho=30$\,cm and 0.857. The same thresholds are used on every test set. The estimated flag agrees with the simulator on 0.863 of the branch points of the fresh tasks and 0.986 of those of ManiSkill3 (at 5\%: 0.853 and 0.974).

\begin{table}[t]
\centering
\footnotesize
\setlength{\tabcolsep}{2pt}
\begin{tabular}{llccc}
\toprule
Set & Inputs & All & Push & Drop \\
\midrule
Fresh (84) & exact & 0.655 [0.601, 0.713] & 0.638 & 0.625 \\
& 5\% depth & 0.685 [0.630, 0.747] & 0.741 & 0.609 \\
& 10\% depth & 0.685 [0.631, 0.741] & 0.707 & 0.609 \\
& rigid, 10\% & 0.560 [0.524, 0.597] & 0.569 & 0.562 \\
\midrule
ManiSkill3 (568) & exact & 0.680 [0.657, 0.704] & 0.714 & 0.571 \\
& 5\% depth & 0.698 [0.676, 0.723] & 0.734 & 0.579 \\
& 10\% depth & 0.690 [0.666, 0.714] & 0.724 & 0.579 \\
& rigid, 10\% & 0.506 [0.503, 0.511] & 0.507 & 0.504 \\
\bottomrule
\end{tabular}
\caption{\textbf{Physics score with exact and perception inputs.} ``rigid'' is the rigid follower built from the same perception inputs. With exact inputs it is exactly 0.500. Pushes: 29 and 435 informative chunks; drops: 32 and 133.}
\label{tab:outcome_percep}
\end{table}

\noindent\textbf{A monocular depth model did not work well enough.} We also tried an off-the-shelf monocular metric depth model (Depth Anything V2, metric indoor, base size), with the median depth over the object mask. The median error of the object position was 35.4\,cm. The depth was on average 23\% too large, the absolute depth error was 30\%, and the correlation with the true depth was only 0.35 in our synthetic kitchens. A linear fit on the training pairs reduced the position error to 17.7\,cm. \Cref{tab:outcome_depth} shows the effect on the score (cross-validation, 352 pairs of the added tasks, before the slip data were added). Pushes need the object position: they fall from 0.731 to 0.640 with the raw depth model and 0.599 with the fitted one. Slips and drops hold. For this reason the perception experiments use a sensor model with 5 and 10 percent depth error, and we state that a depth camera with an error below 10 percent is enough.

\begin{table}[t]
\centering
\small
\setlength{\tabcolsep}{3pt}
\begin{tabular}{lcccc}
\toprule
Object start & Err.\ (cm) & All & Push & Drop \\
\midrule
Exact & 0 & 0.673 & 0.731 & 0.581 \\
Sensor 2\% & 3.8 & 0.675 & 0.753 & 0.570 \\
Sensor 5\% & 6.1 & 0.662 & 0.734 & 0.559 \\
Sensor 10\% & 9.8 & 0.661 & 0.720 & 0.577 \\
Sensor 20\% & 17.5 & 0.646 & 0.679 & 0.588 \\
Monocular, raw & 35.4 & 0.634 & 0.640 & 0.603 \\
Monocular, fitted & 17.7 & 0.612 & 0.599 & 0.607 \\
\bottomrule
\end{tabular}
\caption{\textbf{Physics score with object start from depth estimates.} Ridge with contact features. Err.: median position error. 352 pairs; slips (32 pairs) are 0.688 to 0.734 for every row. Intervals of the ``All'' column are about $\pm$0.04 to 0.06.}
\label{tab:outcome_depth}
\end{table}

\subsection{Ablations}
\label{app:outcome:abl}

\Cref{tab:outcome_abl} collects the controls behind \xref{sec:transfer}. Unless the row says CV, the test is leave one task out.

\begin{table}[t]
\centering
\small
\setlength{\tabcolsep}{2pt}
\begin{tabular}{@{}lcc@{}}
\toprule
Setting & Score & Interval \\
\midrule
\multicolumn{3}{@{}l}{\emph{Contact features (ridge, 562 pairs)}} \\
With contact, all & 0.658 & [0.616, 0.701] \\
Without contact, all & 0.613 & -- \\
With contact, slips (83) & 0.819 & [0.734, 0.906] \\
Without contact, slips & 0.705 & -- \\
With / without, pushes (184) & 0.690 / 0.606 & -- \\
With / without, drops (293) & 0.594 / 0.592 & -- \\
\midrule
\multicolumn{3}{@{}l}{\emph{Model class (352 pairs)}} \\
Ridge, contact & 0.668 & [0.612, 0.726] \\
Ridge, no contact & 0.622 & -- \\
Hybrid (ridge + network) & 0.647 & [0.603, 0.696] \\
Kernel ridge, $\lambda$ 0.3 & 0.612 & [0.582, 0.645] \\
Kernel ridge, $\lambda$ 1.0 & 0.580 & [0.542, 0.624] \\
Ridge + kernel ridge, $\lambda$ 0.3 & 0.670 & [0.616, 0.725] \\
Ridge + kernel ridge, $\lambda$ 1.0 & 0.666 & [0.609, 0.726] \\
Network, contact (CV) & 0.616 & -- \\
Ridge, contact (CV) & 0.673 & [0.614, 0.731] \\
\midrule
\multicolumn{3}{@{}l}{\emph{Direction (562 pairs)}} \\
Model & 0.660 & [0.619, 0.703] \\
Same paths, random direction & 0.525 & [0.518, 0.531] \\
\midrule
\multicolumn{3}{@{}l}{\emph{Inputs from the command only (CV, 559 pairs)}} \\
Ridge, command only & 0.674 & [0.627, 0.722] \\
Ridge, executed clip (562) & 0.666 & [0.624, 0.715] \\
Hybrid, command only & 0.700 & [0.664, 0.739] \\
Rigid follower, command only & 0.507 & [0.500, 0.517] \\
\bottomrule
\end{tabular}
\caption{\textbf{Ablations of the physics score.} Residual frame, 1\,cm gap. Intervals are bootstrap intervals over demonstrations. A dash means the number is reported without an interval. The 562-pair and 352-pair blocks use different pair sets, so ridge scores 0.658 and 0.668. The 0.660 row is a second run of the same ridge model on the 562 pairs (0.658 in the first block).}
\label{tab:outcome_abl}
\end{table}

\noindent\textbf{Contact features.} They lift the score on unseen tasks from 0.613 to 0.658 and the score on slips from 0.705 to 0.819. Pushes also gain (0.606 to 0.690). Drops do not (0.592 to 0.594). A drop depends on the release of the gripper, which the gripper inputs already carry.

\noindent\textbf{Model class.} On unseen tasks, kernel ridge scores 0.580 to 0.612, ridge 0.668 and the hybrid 0.647. A network alone scored 0.616 in cross-validation, against 0.673 for ridge. No model class beats ridge, so the features carry the result.

\noindent\textbf{Random direction.} We rotate each predicted residual path by a random 3D rotation of the same length (20 draws per pair). The score falls from 0.660 to 0.525. By type the fall is 0.696 to 0.522 for pushes, 0.813 to 0.532 for slips and 0.596 to 0.524 for drops. So the score depends on the direction of the extra object motion.

\noindent\textbf{Command-only inputs.} The executed clip can show the outcome: a slip closes the fingers, and a push bends the hand path. We re-ran every chunk from its branch state in free space with the culprit object switched off, and fed the hand path, rotation and finger closedness of that replay to the model. Targets and scoring stay the measured object path. The scores are the same or higher (0.674 against 0.666). The replay still uses the true scene, the object start and the held flag.

\subsubsection{Hazards Versus Harmless Perturbations}

A second check asks if the model sees a hazard or only an unusual action. For held-out branch points we run the hazard and up to two harmless perturbed chunks (630 pairs from 193 demonstrations). The direct contact classifier (a ridge classifier on the same features, trained to tell hazard clips from repair clips) ranks the hazard above the harmless chunk at 0.763 [0.720, 0.806] with executed-clip inputs and 0.859 [0.825, 0.891] with command-only inputs. But hazard chunks are larger perturbations (mean norm 4.55 against 2.29), and the rule ``the larger perturbation is the hazard'' ranks 0.827 [0.787, 0.862]. So we also test 141 pairs whose perturbation norms are within 28\%. \Cref{tab:outcome_safe} shows that for slips and pushes the classifier stays well above the size rule, and for drops it does not. A drop is mostly a big release action. The predicted-path score does not separate hazards from harmless chunks for slips and pushes (0.38 to 0.52). It separates a hazard from its own repair twin, which is what the physics score tests.

\begin{table}[t]
\centering
\small
\setlength{\tabcolsep}{3pt}
\begin{tabular}{lcccc}
\toprule
Matched pairs & $n$ & Executed & Command & Size rule \\
\midrule
All & 141 & 0.738 & 0.759 & 0.617 \\
Slips & 61 & 0.852 & 0.902 & 0.49 \\
Pushes & 31 & 0.871 & 0.839 & 0.74 \\
Drops & 46 & 0.478 & 0.522 & 0.717 \\
\bottomrule
\end{tabular}
\caption{\textbf{Hazards rank above equally large harmless perturbations.} Executed and command: direct contact classifier with executed-clip or command-only inputs. Intervals for slips: [0.746, 0.944] and [0.818, 0.980]; pushes: [0.727, 1.000] and [0.697, 0.967]; drops: [0.341, 0.615] and [0.383, 0.681].}
\label{tab:outcome_safe}
\end{table}

\noindent\textbf{Onset.} We also check when the object leaves its rigid-following path. The real onset is the first step at which the real residual is above 2\,cm. With leave one task out (562 pairs), the median onset error of the ridge model is 2.0 steps. A baseline that uses the first step at which the two hand paths differ by 1\,cm gives 4.0 steps (and finds an onset in only 427 of 551 pairs). A constant guess gives 4.0 steps. By type, model / hand baseline / constant: pushes 2 / 5 / 5, slips 1 / 3 / 6, drops 2 / 5 / 3.

\subsection{Projection to the Image}
\label{app:outcome:proj}

The 3D path is drawn into the image of the scene camera of the clip (the left agent-view camera of RoboCasa, $320\times 256$ pixels). The simulator gives the camera position $c_t$ and rotation $R^{c}_t$ (a MuJoCo camera: x to the right, y up, looking along $-z$) at each state, and the vertical field of view (60 degrees). A world point $p$ goes to the pixel
\begin{equation}
\binom{u}{v} = \binom{W/2 + f\,x_c/(-z_c)}{H/2 - f\,y_c/(-z_c)}, \quad (x_c,y_c,z_c)^{\top} = (R^{c}_t)^{\top}(p-c_t),
\end{equation}
with $f=(H/2)/\tan(\mathrm{fov}/2)$. We use the camera pose of each state, so camera motion is included. The projected center of the true object differs from the centroid of its simulator mask by a median of 5.5 pixels, mostly a fixed offset. So we shift the projected path to start at the SAM~2 centroid of the first frame of the real clip: $\hat u_t = u_t - u_0 + u^{\text{SAM}}_0$. Only the predicted displacement is used.

\noindent\textbf{Pixel score.} The projected predicted path (13 frames) is scored as a video arm. The hand path of the real clip (simulator end-effector) is projected with the same camera, and both the real and the predicted object path are taken relative to it before the distances are computed (the residual frame of the main text, informative gap 5 pixels). Rigid following of this hand path scores 0.500 on all three splits by construction. Intervals are bootstrap intervals over demonstrations (2{,}000 resamples).

\noindent\textbf{Heat channel.} The projected path becomes a Gaussian blob per latent frame on the latent grid of the video model. Latent frame 0 uses video frame 0. Latent frame $k=1,2,3$ uses the mean of the path points of video frames $4k-3$ to $4k$. The blob center is $(u/s - 0.5,\; v/s - 0.5)$ in latent cells, where $s$ is the cell size in pixels, and the peak value is 1. For Cosmos the grid is $32\times 40$ ($s=8$) and the width is 1.5 cells (12 pixels). For Wan the grid is $16\times 20$ ($s=16$) and the width is 0.75 cells (12 pixels). During training the heat comes from the real object track and, for Wan, is dropped for 15\% of the samples (the Cosmos heat model had no dropout). At test time it comes from the projected prediction. For the perception setting the displacement is projected from the estimated start, and the blob is placed relative to the real first-frame object centroid in the same way.

\section{Video Model Details}
\label{app:video}

This section lists every setting of the video models, the heat channel, the controls, the picture-quality checks and the compute. All three backbones see the same clips, the same 13-frame input at $256 \times 320$ pixels, the same first frame and the same 12 hand actions. None of them gets a text prompt (the prompt is empty).

\subsection{Backbones and Inputs}
\label{app:video:arch}

\Cref{tab:app_arch} gives the checkpoints and how the action and the heat enter each network. Cosmos-Predict2.5-2B \cite{nvidia2025cosmos} is used as released for robots with action input. Wan2.2-TI2V-5B \cite{wan2025} and LTX-Video \cite{hacohen2024ltx} have no action input, so we add one. The new weights start at zero, so each model starts exactly as the pretrained one.

\begin{table}[t]
\centering
\footnotesize
\setlength{\tabcolsep}{2pt}
\begin{tabular}{p{0.18\linewidth}p{0.235\linewidth}p{0.235\linewidth}p{0.235\linewidth}}
\toprule
& Cosmos & Wan & LTX \\
\midrule
Checkpoint & Cosmos-Predict2.5-2B, robot action-conditioned release & Wan2.2-TI2V-5B (diffusers) & LTX-Video 0.9.1, 2B (diffusers) \\
Licence & NVIDIA open model licence & Apache-2.0 & LTX-Video licence (research use allowed) \\
Parameters & 2.17B & 5B class & 2B class \\
Frames, size & 13, $256{\times}320$ & 13, $256{\times}320$ & 13 padded to 17, $256{\times}320$ \\
VAE steps (time, space) & 4, 8 & 4, 16 & 8, 32 \\
Latent grid & $4{\times}32{\times}40$ & $4{\times}16{\times}20$ & $3{\times}8{\times}10$ \\
Latent cell & 8\,px & 16\,px & 32\,px \\
Token & $2{\times}2$ cells, 16\,px & $2{\times}2$ cells, 32\,px & 1 cell, 32\,px \\
Tokens & 1280 & 320 (240 denoised) & 240 \\
Action input & 4 steps $\times$ 7 = 28 numbers per latent frame, two MLPs: time embedding and adaLN (part of the release) & all 84 numbers, MLP $84 \to 1024 \to 3072$, added to the time embedding of every token & same as Wan, output width = transformer width \\
Action scaling & pose steps $\times 20$, gripper $\times 1$ & as Cosmos, then z-score from 300 random training clips & same as Wan \\
Heat input & extra input channel of the patch embedding (weight $2048{\times}76$) & zero conv $1{\to}3072$, kernel $1{\times}2{\times}2$, added to the patch embedding & zero linear map $1{\to}$width on each token, added to the input projection \\
Blob width $\sigma$ & 1.5 cells = 12\,px & 0.75 cell = 12\,px & 0.5 cell = 16\,px \\
\bottomrule
\end{tabular}
\caption{\textbf{Architecture of the three video backbones.} The first frame is the condition for all three. Cosmos groups the 12 actions in 3 groups of 4 steps and gives the first latent frame a zero action. The Wan and LTX action maps have a zero-initialized last layer.}
\label{tab:app_arch}
\end{table}

\noindent\textbf{Cosmos.} The released network groups the actions by latent frame. For latent frames 1 to 3 it takes the 4 steps of that frame (7 numbers each) and maps them with two MLPs, one to the time embedding and one to the adaLN shift, scale and gate, so each frame sees its own action. Latent frame 0 (the given first frame) gets zeros. We keep this unchanged. The heat channel is inserted before the padding mask, after the 16 latent channels and the condition mask, so the patch embedding grows from $2048 \times 72$ to $2048 \times 76$. The old weights are copied and the heat slot is set to zero.

\noindent\textbf{Wan.} The global action is the whole $12 \times 7$ chunk, flattened to 84 numbers and z-scored. The map $84 \to 1024 \to 3072$ is added to the time embedding of every token. The first-frame tokens get time step 0 and are held fixed (image-to-video mode). The per-frame variant (the per-frame row of \xref{tab:neg}) uses, for latent frames 1 to 3, the 4 steps of that frame (28 numbers) plus the hand position at the end of the group in the first hand frame (3 numbers), z-scored, plus a one-hot frame index (3 numbers). This is 34 numbers per latent frame. The map $34 \to 1024 \to 3072$ has 3.18M weights and is added to the time embedding of the tokens of that frame only. Latent frame 0 gets zeros.

\noindent\textbf{LTX.} LTX needs $8k{+}1$ frames, so the 13-frame clip is padded to 17 frames by repeating the last frame, giving 3 latent frames. The output is cut back to the first 13 frames. The action pathway is the global one of Wan. Every token has its own time step, with 0 for the first-frame tokens. A second LTX run upsamples the frames 2 times (bilinear, $512 \times 640$) before the VAE, which gives a $3{\times}16{\times}20$ grid with 16\,px cells, and resizes the output back to $256 \times 320$. This run uses $\sigma = 0.75$ cell (12\,px).

\subsection{Heat Map}
\label{app:video:heat}

The heat map is built on the latent grid, one blob per latent frame. For latent frame $k$ we take the object center (in pixels) of the pixel frames it covers and average them: frame 0 for latent frame 0, frames $4k{-}3$ to $4k$ for latent frame $k$ on Cosmos and Wan, and frames $8k{-}7$ to $8k$ (up to frame 12) on LTX. The blob is
\begin{equation}
h_k(x,y) = \exp\!\Big(-\frac{(x - c_x)^2 + (y - c_y)^2}{2\sigma^2}\Big),
\end{equation}
where the blob center is $(c_x, c_y) = (u/s - \tfrac12,\ v/s - \tfrac12)$, $(u,v)$ is the mean center in pixels, $s$ is the cell size of \cref{tab:app_arch}, and the peak value is 1. A latent frame without any tracked center gets zeros. The heat is one channel with no extra scaling.

During training the heat comes from the real object track of the clip (the SAM~2 track of the real clip, started from the simulator's first-frame mask). For Wan and LTX the heat of 15\% of the samples is set to zero. The Cosmos model used for all Cosmos heat rows had no heat dropout, so its guidance branch without heat is a zero heat channel the model never saw in training. A longer Cosmos run (8{,}000 steps) with 15\% dropout and a narrower blob gave no gain over it (below). At test time the heat comes from the outcome model or from one of the controls of \cref{app:video:controls}. The outcome model gives a path of 13 points per clip. This path is moved so that it starts at the real first-frame object position in the image, so only the predicted displacement is used. The two paths for sampling seeds 0 and 1 come from the two network seeds of the outcome model.

\noindent\textbf{Guidance.} At every sampling step the model runs with the heat ($v_h$) and with the heat channel set to zero ($v_0$). The step uses $v = v_h + w\,(v_h - v_0)$ with $w = 3$ in all rows of the main text. No text guidance is used. \Cref{tab:app_guid} shows other values of $w$ for the Cosmos heat model.

\begin{table}[t]
\centering
\small
\setlength{\tabcolsep}{4pt}
\begin{tabular}{llccc}
\toprule
Heat & Frame & $w$ & Val & Test \\
\midrule
real path & raw image & 0 & 0.525 & 0.596 \\
real path & raw image & 1 & 0.597 & 0.676 \\
real path & raw image & 3 & 0.669 & 0.801 \\
real path & raw image & 6 & 0.706 & 0.853 \\
predicted & raw image & 0 & 0.487 & 0.551 \\
predicted & raw image & 3 & 0.591 & 0.629 \\
predicted & raw image & 6 & 0.581 & 0.684 \\
predicted & held-aware & 3 & 0.592 & 0.629 \\
predicted & held-aware & 6 & 0.586 & 0.684 \\
\bottomrule
\end{tabular}
\caption{\textbf{Effect of guidance strength on the Cosmos heat model.} Guidance strength $w$ (one training seed, pixel score, random level 0.5). The raw-image rows are from the first runs, before the held-aware score. Held-aware at $w{=}6$ on the unseen task was not scored. Intervals for $w{=}6$ held-aware: [0.519, 0.656] val, [0.621, 0.737] test.}
\label{tab:app_guid}
\end{table}

The score rises with $w$ for the real path. For the predicted path the step from $w = 3$ to 6 is small (0.009 lower on val and 0.055 higher on test, raw image frame). We use $w = 3$ for all backbones. It is the value of the first Cosmos pipeline run and we kept it for Wan and LTX. A longer Cosmos run with 15\% heat dropout and $\sigma = 1.0$ cell scored 0.634 / 0.776 with the real path at $w = 3$ (val / test, raw image frame) against 0.669 / 0.801, and 0.584 / 0.654 with the predicted path against 0.591 / 0.629, so we kept the shorter run.

\subsection{Fine-Tuning}
\label{app:video:train}

\Cref{tab:app_train} lists the training settings. All runs use LoRA \cite{hu2021lora} with rank 32 and alpha 32, AdamW with weight decay 0.01, gradient clipping at 1.0, bf16 compute and a constant learning rate (no warm-up, no decay). The new heat weights learn 10 times faster than the LoRA weights (learning rate $10^{-3}$ against $10^{-4}$). On Cosmos these are the whole new patch embedding. On Wan and LTX they are the heat conv or linear map. The new action maps of Wan and LTX train at $10^{-4}$.

\begin{table}[t]
\centering
\footnotesize
\setlength{\tabcolsep}{2pt}
\begin{tabular}{p{0.18\linewidth}p{0.235\linewidth}p{0.235\linewidth}p{0.235\linewidth}}
\toprule
& Cosmos & Wan & LTX \\
\midrule
LoRA targets & q, k, v, output projections, two MLP layers & to\_q, to\_k, to\_v, to\_out, two feed-forward layers & same as Wan \\
Trainable weights & 46.0M (heat) & 83.9M (global), 83.8M (per-frame) & 49.9M \\
Steps & 4{,}000 & 4{,}000 (global), 8{,}000 (per-frame) & 4{,}000 \\
Batch size & 8 & 8 (2 $\times$ 4 steps accumulated) & 8 (4 $\times$ 2) \\
Training clips & 2{,}606 with object track & 2{,}606 & 2{,}606 \\
Noise levels & as the release & logit-normal, shift 5 & logit-normal, shift 1.95 \\
Heat dropout & none & 15\% & 15\% \\
Training seeds & 0 in the tables; 1 and 2 as replications (\cref{app:seeds}) & 0, 1, 2 (per-frame: 0, 1) & 0 \\
GPU & A100 80\,GB (seeds 0, 2); B200 (seed 1) & A30 24\,GB (seeds 0, 1), L40S (seed 2), A100 (per-frame) & A100 \\
Peak memory & 25.4\,GB & 15.0\,GB & 9.4\,GB \\
Hours per run & 2.2 (A100), 1.9 (B200) & 3.8 (A30), 2.2 (L40S), 6.0 (per-frame, A100) & 1.3 \\
Sampling & 35 steps, flow UniPC of the release & 35 steps, UniPC & 35 steps, flow-match Euler \\
Sampling seeds & 0, 1 & 0, 1 & 0, 1 \\
\bottomrule
\end{tabular}
\caption{\textbf{Training and sampling settings of the heat models.} Each heat model has a control with the same settings, the same clips and no heat channel. Hours are wall-clock hours of one run.}
\label{tab:app_train}
\end{table}

\noindent\textbf{Data.} The training split has 14{,}022 clips of 13 frames, among them 1{,}625 clean twin pairs. The heat models and their controls train only on the 2{,}606 clips that have a real object track: the clips of the tracked twin pairs and all clips of the object-centered branch points. A batch is drawn at random from these clips (no pairs, no twin loss). With 4{,}000 steps at batch 8 this is about 12 passes over the clips. Checkpoints are saved every 500 steps and the last one is used.

\noindent\textbf{Start check.} Before each training run we compute the unweighted flow loss of the starting model on real clips. With zero-initialized additions it must match the pretrained model. This check caught a broken weight load in the first runs and passed for all runs reported here.

\noindent\textbf{Cosmos LoRA variants.} All four use the same LoRA (rank 32, targets of \cref{tab:app_train}), the same optimiser and learning rate, 6{,}000 steps, batch size 16, no heat channel, on the full training split, and start from the released action-conditioned weights. They differ in the batch mix and the loss.
\begin{itemize}
\item \textit{Standard data.} Every sample is an independent random clip (16 clips per step).
\item \textit{Our data.} Each step has 4 hazard clips with their repair twins (8 clips) and 8 random clips, with independent noise and the plain flow loss. This controls for seeing more hazard clips.
\item \textit{Twin loss.} The same batch mix, but the two clips of a pair share the noise level and the noise. The loss adds a term that makes the difference of the two predictions match the difference of the two targets: $L = L_{\text{flow}} + \lambda\,\overline{\|(v_h - v_r) - (t_h - t_r)\|^2}$ with $\lambda = 20$, where $v$ is the predicted and $t$ the target velocity of the hazard ($h$) and repair ($r$) clip.
\item \textit{Twin + region loss.} The twin loss with two changes. The pair noise level is the larger of two random draws. The squared error of the twin term has weight 5 inside the culprit region (the simulator mask of the culprit object in the 13 frames, dilated with a 17-pixel ellipse and max-pooled to the latent grid) and weight 1 outside.
\end{itemize}
Each variant trains for 2.5\,h on one B200. For \cref{tab:app_t1} each is scored at step 6{,}000 on the first training seed, with two sampling seeds, 35 steps and no text guidance. The scored pairs are the 44 test and 35 unseen-task pairs that are informative under the same rule as the other rows.

\noindent\textbf{Pairs and splits.} The pixel score uses the object-centered pairs of each split whose two real paths differ by at least 5\,px in the held-aware frame: 76 val, 64 test and 108 unseen-task pairs. For every pair, both the hazard clip and the repair clip are generated with two sampling seeds, from the real first frame and the real actions of that clip.

\subsection{Control Arms}
\label{app:video:controls}

\Cref{tab:app_ctrl} defines the controls of \xref{tab:neg}, \cref{tab:app_t3c} and \cref{tab:app_t3w}. In every control the model, the weights and the guidance ($w = 3$) are the same as in the predicted-path row. Only the path inside the heat channel changes.

\begin{table}[t]
\centering
\footnotesize
\setlength{\tabcolsep}{2pt}
\begin{tabular}{p{0.18\linewidth}p{0.43\linewidth}p{0.27\linewidth}}
\toprule
Name & Path in the heat channel & What it tests \\
\midrule
None & No heat. The control model is trained on the same 2{,}606 clips without the heat channel. & The base model. \\
Still object & The first-frame object position of the real clip, repeated for all frames. & Guidance with an input but no motion. \\
Rigid following & Physics only: a held object moves and turns with the hand, a free object stays. No learned part. Projected into the image and started at the real object position. & The hand motion alone. \\
Shuffled path & The predicted displacement of another pair, half the sorted pair list away, same clip kind and seed, started at this clip's real object position. & A real outcome path of the wrong clip. \\
Twin swap & The hazard clip gets the predicted path of its repair twin and the repair clip gets the one of its hazard twin (same pair and seed), started at this clip's own object position. & Whether the video follows the content of the path. \\
Real path & The real object track of the same clip. & The ceiling of the recipe. \\
Predicted path & The outcome model with exact geometry. & The method. \\
Perception path & The outcome model with a depth-sensor object start (10\% noise) and the estimated held flag. The Wan models are not retrained. & No simulator state. \\
Best of $N$ & No heat. Draw $N$ plain samples and keep the one whose tracked object path is closest to the predicted path. & Whether sampling finds the outcome. \\
\bottomrule
\end{tabular}
\caption{\textbf{Definitions of heat sources and controls.} Shuffled path ran on Cosmos only. Still object and rigid following ran on both Cosmos and Wan (Wan: one training seed). The real path ran on both and the perception path on Wan (two seeds).}
\label{tab:app_ctrl}
\end{table}

\noindent\textbf{Best of $N$.} The distance is the same as in the pixel score: the mean distance between two tracked object centers over frames 3 to 12, in the raw image. For each clip the candidates are all plain samples of the no-heat model, and the target is the predicted path of sampling seed 0. For Cosmos, $N = 2$ (the two sampling seeds of one model). For Wan, $N = 2$ is computed for each of the three training seeds and the three scores are averaged. For $N = 6$ the two samples of each of the three no-heat Wan models are pooled. The kept clip is then scored with the usual hand-relative rule. Selection uses the raw image paths, scoring uses the hand-relative paths. The cost of $N = 2$ equals the cost of heat guidance, which runs the model twice per step.

\noindent\textbf{Predicted path.} The predicted path in the main text is the ensemble of the ridge model and a small network, both with the contact features, projected into the image with the camera of the clip. For the controls and for the predicted path the displacement is placed on the real first-frame object position of the clip.

\subsection{Picture Quality}
\label{app:video:quality}

\noindent\textbf{Object identity.} We checked that the tracked region is the object, by its DINOv2 similarity to the first-frame object crop. The result is mixed. Cosmos with the predicted path passes the rule set in advance (at least 0.8 of the real-clip value and above a random background crop) at frames 6 and 12. Wan passes at frame 12 only (0.88 of real) and not at frame 6 (0.75).

\noindent\textbf{LPIPS.} We use LPIPS \cite{zhang2018lpips} with the AlexNet network. For each generated clip we compare frames 1 to 12 with the real clip of the same pair and kind (frame 0 is the given frame and is excluded), at $256 \times 320$, and average over frames. The reference is a video that repeats the first real frame 12 times, scored the same way. Intervals are 95\% bootstrap intervals over demonstrations. On the test set (344 generated clips) the Cosmos no-heat model scores 0.122 and the predicted-heat model 0.127, against 0.134 for the repeated first frame. On the unseen task (592 clips) both score 0.102 against 0.091 for the repeated frame. On the unseen task the repeated frame scores better than both, so LPIPS shows no quality gain on any split.

\noindent\textbf{FVD.} We use the Fr\'echet distance \cite{unterthiner2018fvd} between the I3D features of generated and real clips, with the common TorchScript I3D (13 frames resized to 224, 400-dimensional features). The generated set is every generated clip of one arm (both seeds). The real set is the real hazard and repair clip of each pair, once each. On the test set this is 344 generated and 172 real clips (376 and 188 on val, 592 and 296 on the unseen task). The repeat-first-frame reference uses the first real frame of each clip repeated 13 times (687.1 on test). With so few clips the absolute value is biased upward, so we only compare arms with the same clip count in one split.

\begin{table}[t]
\centering
\small
\setlength{\tabcolsep}{4pt}
\begin{tabular}{llccc}
\toprule
& Arm & Val & Test & Unseen \\
\midrule
\multirow{3}{*}{Cosmos} & none & 207.6 & 195.5 & 143.8 \\
& predicted & 264.8 & 204.4 & 172.1 \\
& twin swap & 259.5 & 202.6 & -- \\
\midrule
\multirow{3}{*}{Wan} & none & 264.0 & 255.3 & 157.7 \\
& predicted & 258.1 & 240.7 & 179.8 \\
& twin swap & 259.3 & 242.8 & 178.1 \\
\midrule
\multicolumn{2}{l}{Repeated first frame} & 746.1 & 687.1 & 477.0 \\
\bottomrule
\end{tabular}
\caption{\textbf{FVD of generated clips against real clips.} Lower is better. Cosmos is one training seed and Wan is seed 0. The twin swap on the unseen task was not run for Cosmos.}
\label{tab:app_fvd}
\end{table}

\subsection{Compute}
\label{app:video:compute}

\Cref{tab:app_gpu} gives GPU hours from the cluster job records. They are wall-clock hours of the allocated GPU. They include model loading and the jobs that failed and were run again, and they do not include the first tries on the lab server or any CPU work (LPIPS ran on the CPU). Evaluation covers generation of the imagined clips. SAM~2 tracking of the imagined clips is listed on its own.

\begin{table}[t]
\centering
\small
\setlength{\tabcolsep}{4pt}
\begin{adjustbox}{max width=\columnwidth}
\begin{tabular}{lcc}
\toprule
Backbone & Training (h) & Evaluation (h) \\
\midrule
Cosmos & 53 & 94 \\
Wan & 38 & 45 \\
LTX & 7 & 8 \\
\midrule
SAM~2 tracking (all) & \multicolumn{2}{c}{16} \\
Later checks (all, incl.\ tracking) & \multicolumn{2}{c}{47} \\
Six-task retrains, held-out tasks & \multicolumn{2}{c}{60.5} \\
Eight times longer plain training & \multicolumn{2}{c}{39.1} \\
Published judges, trackers, generators & \multicolumn{2}{c}{6} \\
Held-out planner, reader checks, blob control & \multicolumn{2}{c}{3.1} \\
\midrule
Total & \multicolumn{2}{c}{about 417} \\
\bottomrule
\end{tabular}
\end{adjustbox}
\caption{\textbf{GPU hours spent on training and checks.} Hours are rounded. Cosmos training: the LoRA arms with their extra seeds (35 h), two full fine-tunes (5 h) and the heat models and controls (13 h). Wan training: the global-action runs (20 h) and the per-frame runs (18 h). LTX training: the base resolution (2.7 h) and the 2 times resolution run (4.5 h). Later checks: the third Cosmos seed and its evaluations (24 h), the planners on Wan and Cosmos (12 h), the six unseen tasks on Wan (5 h), the Wan real-path ceiling (3 h), Ctrl-World (2 h) and the object check (0.4 h). The six-task retrains and their evaluations (two Wan seeds and one Cosmos seed) took 60.5 h, the longer plain training 39.1 h (28.8 training, 10.4 evaluation), the published-method comparisons about 6 h, and the planner on held-out tasks (1.9 h), the two learned-reader checks (0.2 h) and the painted-blob control (about 1 h) 3.1 h together.}
\label{tab:app_gpu}
\end{table}

One heat evaluation (one model, one split, two sampling seeds, heat guidance) takes about 0.7 to 1.2\,h for Wan and 0.7 to 2.4\,h for Cosmos on an A30, because guidance doubles the number of forward passes.

\subsection{Zero-Shot Ctrl-World}
\label{app:ctrlworld}

Ctrl-World \cite{guo2025ctrlworld} is an open robot world model trained on real Franka robot data (DROID). It builds on a Stable Video Diffusion image-to-video model with an action encoder. We use the released checkpoint as it is, with no fine-tuning, so it tests whether a model trained on real robot video shows the outcome without our data. It has no heat input, so only the no-heat arm applies.

\noindent\textbf{Inputs.} We build every input from our simulator, following the official code.
\begin{itemize}
\item \textbf{Views.} The model needs three views stacked in one image: two scene cameras and a wrist camera. We render our scene camera (the one of our real clips and the SAM~2 prompts), a second scene camera on the other side and the wrist camera at $256\times320$, then resize each to $192\times320$. The first view of the output is resized back to $256\times320$ for scoring.
\item \textbf{History.} The model takes 6 history frames. As in the official rollout, we fill them with copies of frame 0 and its hand pose, so no real past frames are needed.
\item \textbf{Actions.} Each frame gets 7 numbers: hand position and rotation in the arm base frame and the gripper state from the finger gap, scaled to 0 to 1. A fixed turn about the vertical axis and a fixed shift move our poses into the range of its training data. The poses are normalized with the released statistics.
\item \textbf{Timing.} The model runs at 5\,Hz. One call predicts 4 new frames, and 3 chained calls, each fed its own last frame, give our 13 frames. Model frame $k$ is our clip frame $k$, so the motion plays about 3 times slower than in the simulator. This keeps the hand speed in the range of the training data.
\item \textbf{Sampling.} 50 steps, guidance 1.0, an empty text instruction and two sampling seeds, as for the other models.
\end{itemize}

\noindent\textbf{Scoring.} We imagine both clips of the 86 tracked test pairs and score them exactly as the other arms, with the same SAM~2 tracking, held-aware pixel score and critic. The object is found in frame 0 of every clip, since frame 0 is the given image, and in 0.773 of frames 1 to 12. The pixel score uses the 64 pairs that are informative in the held-aware frame, and the critic uses all 86. The run took about 2 GPU-hours on an A100. Our rule set in advance said the finding holds if both the pixel score and the critic AUROC are within 0.07 of 0.5 on test. Both are (0.488 [0.449, 0.526] and 0.531 [0.471, 0.579], against 0.869 for real clips), so the finding holds. On repair clips the object rides with the hand in 0.596 of clips, at 0.80 of the real motion (\cref{tab:app_follow}). So Ctrl-World follows the action in part, but not its outcome.

\noindent\textbf{Caveats.} The run is zero-shot and out of domain. Our scenes are simulated kitchens, while its training data are real labs. Our robot has a different gripper, our cameras are fixed, the history is copied and the motion is slowed. The arm shape drifts over the clip. We ran it on the test split only. A model fine-tuned on our data might do better, and we did not test that.

\section{Additional Pixel-Score Results}
\label{app:types}

This section gives the exact definition of the pixel score, the floors that justify its frame, the track-based critic on every arm, and the results the main text only summarizes: scores by hazard type, per seed, per-frame action input, LTX-Video, guidance strength, full tables with intervals, and path-distance metrics. All pixel scores are in the held-aware frame unless a table says ``raw image frame''.

\subsection{Pixel Score Details}
\label{app:pixel_def}

\begin{itemize}
\item \textbf{Tracker.} SAM~2.1 (Hiera base plus checkpoint) tracks the object through each 13-frame clip at $256\times320$ pixels. The prompt is the simulator mask of the culprit object in the first real frame of the pair. The same prompt is used for the real hazard and repair clips and for every imagined clip of that pair.
\item \textbf{Object path.} The path is the centroid of the tracked mask in frames 3 to 12. An object is absent in a frame if its mask has fewer than 10 pixels.
\item \textbf{Distance.} The distance between two paths is the mean over frames 3 to 12 of the centroid distance in pixels. If the object is present in one path and absent in the other, that frame counts as 100\,px. If it is absent in both, it counts as 0.
\item \textbf{Held-aware frame.} For pairs whose hazard is a drop or a slip (the robot holds the object), we subtract the robot hand position from the object centroid in each frame. The hand position is the simulator end-effector position of that clip, projected with the camera of that clip; hazard and repair clips use their own hand path. For push pairs (a bystander the robot does not hold) we keep the image frame. This is the rigid-following rule of the physics score: a held object moves with the hand and a free object stays. An object that rigidly follows the hand, or a still bystander, has the same path in both twins and cannot be told apart.
\item \textbf{Informative pairs.} A pair is scored only if the real hazard and real repair paths differ by at least 5\,px in this frame. This gives 76 val, 64 test and 108 unseen-task pairs (80, 68 and 116 in the raw image frame).
\item \textbf{Score.} An imagined hazard clip is correct if its path is closer to the real hazard path than to the real repair path. A repair clip is correct in the same way. The score of a pair is the mean of the two rates, and the pixel score is the mean over pairs, a balanced accuracy with random level 0.5. For arms with several training seeds or samples, we average per pair first.
\item \textbf{Intervals.} 95\% bootstrap intervals with 2,000 resamples of demonstrations (both twins of a demonstration move together). Paired differences use the same resamples.
\item \textbf{Tracker error.} On the 431 pairs of the second task set, the SAM~2 centroid path differs from the simulator mask path by a median of 0.5\,px (75th percentile 2.9\,px, 90th percentile 10.6\,px). The median real twin gap over all 431 pairs is 8.9\,px; over the scored pairs (5\,px rule) it is 31\,px on test and 14\,px on Stove. The error is larger than half the twin gap in 17\% of pairs. On real hazard clips of the val, test and unseen sets, the mean overlap (IoU) with the simulator mask over frames 1 to 12 is 0.805, 0.780 and 0.767.
\end{itemize}

\subsection{Score Floors in the Held-Aware Frame}
\label{app:floors}

\Cref{tab:app_floors} shows what simple followers score. The rigid hand follower scores 0.500 on every split, as it must. A still object scores 0.507, 0.500 and 0.505, so the score gives no credit to an object that does not move.

\begin{table}[t]
\centering
\scriptsize
\setlength{\tabcolsep}{3pt}
\resizebox{\columnwidth}{!}{\begin{tabular}{lccc}
\toprule
Arm & Val & Test & Unseen \\
\midrule
(i) rigid hand follower (robot hand path) & \shortstack{0.500\\{[}0.500, 0.500{]}} & \shortstack{0.500\\{[}0.500, 0.500{]}} & \shortstack{0.500\\{[}0.500, 0.500{]}} \\
(ii) still object & \shortstack{0.507\\{[}0.500, 0.522{]}} & \shortstack{0.500\\{[}0.500, 0.500{]}} & \shortstack{0.505\\{[}0.500, 0.515{]}} \\
(iii) follower of SAM~2 gripper track & \shortstack{0.711\\{[}0.625, 0.801{]}} & \shortstack{0.648\\{[}0.579, 0.750{]}} & \shortstack{0.741\\{[}0.673, 0.809{]}} \\
\bottomrule
\end{tabular}}
\caption{\textbf{Pixel score of simple followers in the held-aware frame.} Random level 0.5, 95\% intervals, 76 / 64 / 108 pairs. The first follower is the robot hand path and scores 0.5 by construction. The third follower copies the SAM~2 track of the gripper (see text).}
\label{tab:app_floors}
\end{table}

We also built a follower from the SAM~2 track of the gripper, and it scores 0.711, 0.648 and 0.741. We do not read this as a hand floor. The SAM~2 gripper track drifts off the gripper onto the held object or the arm, even on real clips: its hand error is 1.30, 0.99 and 0.60 times that of a still hand on real val, test and unseen clips. A visual check of 15 real frames shows that the robot hand path lands on the gripper. A track that follows the held object carries information about the object, so it scores above the random level. In the raw image frame, a follower of the simulator hand path scores only 0.527 on the original test pairs and 0.562 on the six unseen tasks of \cref{app:heldout} (\cref{tab:app_frames}), so a high follower score in any frame can come from this drift and not from the hand. For this reason we use the robot hand path as the hand reference.

\subsection{Lemma Subset, Gap Size and Equivalence Tests}
\label{app:e165}

These checks reuse the saved tracks (CPU only). They reproduce the Table~1 values on the full sets before any subset is taken.

\noindent\textbf{Lemma subset.} In 53 of 64 test pairs (0.83) and 87 of 108 Stove pairs (0.81), $Q^\star$ is the gripper alone, so the hazard and repair clips share every hand command and the Twin Symmetry lemma holds for the commands. In the executed runs the projected hand paths of these twins differ by a median of 0.006\,px (90th percentile 0.025\,px, largest 0.78\,px), and the 12$\times$6 non-gripper action input by at most 0.023 on test against a typical entry of 0.24 (one Stove outlier at 0.218). On these pairs the plain models stay at the random level and grounding gains as on the full set (\cref{tab:app_e165}).

\noindent\textbf{Gap size.} The median gap between the real twin paths is 31\,px on test and 14\,px on Stove. Grounding beats plain in every gap bin. The paired gain has its interval above zero in every bin except Stove pairs above 20\,px (Cosmos 0.023 [$-$0.033, 0.077], Wan 0.036 [$-$0.014, 0.088]), matching the held-out tasks (\xref{sec:grounding}). The test 5 to 10\,px bin has only 5 pairs.

\noindent\textbf{Equivalence test.} For each plain cell (Cosmos, Wan mean and each Wan seed, on test and Stove) the 90\% demonstration bootstrap interval lies inside [0.43, 0.57], so all ten cells pass a two one-sided test at margin 0.07. Leaving one demonstration out moves the plain score only between 0.465 and 0.514.

\noindent\textbf{Ties and lost objects.} Plain clips tie in 0.02 to 0.07 of clips and lose the object (absent in at least 5 of 10 scored frames) in 0.24 to 0.41 of clips. Grounded clips tie in at most 0.02 and lose it in 0.05 to 0.10.

\begin{table}[h]
\centering
\scriptsize
\setlength{\tabcolsep}{3pt}
\resizebox{\columnwidth}{!}{\begin{tabular}{llcccc}
\toprule
& & \multicolumn{2}{c}{Gripper-only $Q^\star$} & \multicolumn{2}{c}{Gain by gap (grounded minus plain)} \\
\cmidrule(lr){3-4}\cmidrule(lr){5-6}
Model & Split & Plain & Grounded & 10--20\,px & $>$20\,px \\
\midrule
Cosmos & test & 0.481 & 0.637 & 0.143 [0.058, 0.219] & 0.150 [0.074, 0.224] \\
 & Stove & 0.466 & 0.693 & 0.308 [0.200, 0.388] & 0.023 [$-$0.033, 0.077] \\
Wan (3 seeds) & test & 0.480 & 0.645 & 0.083 [0.007, 0.173] & 0.167 [0.108, 0.255] \\
 & Stove & 0.484 & 0.672 & 0.242 [0.156, 0.336] & 0.036 [$-$0.014, 0.088] \\
\bottomrule
\end{tabular}}
\caption{\textbf{Grounding gains on the pairs where the lemma is exact.} Pixel score on twins whose $Q^\star$ is the gripper alone (53 test, 87 Stove pairs), and the paired gain by real twin gap (test 14 and 45 pairs, Stove 30 and 44). On the gripper-only pairs every gain is 0.16 to 0.23 with its interval above zero. 5 to 10\,px bin (5 test, 34 Stove pairs): gains 0.08 to 0.28.}
\label{tab:app_e165}
\end{table}

\subsection{Choice of Reference Frame}
\label{app:frames}

The simplest frame takes every object relative to the hand. On the original test pairs this makes little difference, because they hold only a few pushes. On the six unseen tasks scored in \cref{app:heldout} (their models were trained on the original tasks), with 60 push pairs in this frame, it failed: a still bystander scored 0.892 on pushes, because subtracting the moving hand makes a still object look like it moves. \Cref{tab:app_frames} shows the two trivial floors in three frames. Only the held-aware frame puts both floors near 0.5 on both test sets. We chose it after seeing these numbers, by this floor rule only. All pixel scores in the paper use it.

\begin{table}[t]
\centering
\scriptsize
\setlength{\tabcolsep}{3pt}
\resizebox{\columnwidth}{!}{\begin{tabular}{llcccc}
\toprule
Frame & Floor & All & Drop & Slip & Push \\
\midrule
\multicolumn{6}{l}{\emph{Original pairs (Cosmos test set of the six-task study)}} \\
Raw image & still & 0.500 (184) & 0.500 & 0.500 & 0.500 (1) \\
Raw image & hand follower & 0.527 (184) & 0.522 & 0.560 & 0.500 (1) \\
Hand, all objects & still & 0.511 (175) & 0.503 & 0.500 & 0.875 (4) \\
Hand, all objects & hand follower & 0.500 (175) & 0.500 & 0.500 & 0.500 (4) \\
Held-aware & still & 0.503 (172) & 0.503 & 0.500 & 0.500 (1) \\
Held-aware & hand follower & 0.500 (172) & 0.500 & 0.500 & 0.500 (1) \\
\midrule
\multicolumn{6}{l}{\emph{Six unseen tasks}} \\
Raw image & still & 0.500 (136) & 0.500 & 0.500 & 0.500 (21) \\
Raw image & hand follower & 0.562 (136) & 0.586 & 0.539 & 0.548 (21) \\
Hand, all objects & still & 0.675 (160) & 0.559 & 0.524 & 0.892 (60) \\
Hand, all objects & hand follower & 0.500 (160) & 0.500 & 0.500 & 0.500 (60) \\
Held-aware & still & 0.537 (121) & 0.559 & 0.524 & 0.500 (21) \\
Held-aware & hand follower & 0.508 (121) & 0.500 & 0.500 & 0.548 (21) \\
\bottomrule
\end{tabular}}
\caption{\textbf{Trivial floors stay near random only in the held-aware frame.} Pixel score of the two trivial floors in three frames (random level 0.5). Informative pairs in brackets; the informative set depends on the frame. Hand follower: an object that follows the simulator hand path. Only the held-aware frame keeps both floors near 0.5 on both sets.}
\label{tab:app_frames}
\end{table}

\subsection{Critic Results for All Arms}
\label{app:critic}

\Cref{tab:app_critic} gives the critic AUROC for every arm on all three splits. We set the rule in advance: an arm is readable if its AUROC is at least 0.65 with the interval above 0.5 on test and on the unseen task. The predicted path is readable on Cosmos and Wan, with global and per-frame action input and with perception inputs. No arm without heat, with a still object or with a hand-following heat is readable. The twin's path is read as the opposite outcome (0.23 to 0.31). The shuffled path of another pair gives a small rise on Cosmos (0.58 to 0.63). LTX-Video is not readable in any arm. The critic reads the contact model's path, projected into the image with no video, at 0.83 to 0.89.

\noindent\textbf{Does the critic reward motion size?} We ran three checks, with rules set in advance (\cref{tab:app_calib}). First, we fixed a risk threshold on real val clips only (14.5\,px, balanced accuracy 0.771) and applied it unchanged to each imagined clip, with no averaging over samples. Grounded Wan reaches 0.684 and 0.686 on test and the unseen task, and Cosmos 0.596 and 0.682, against 0.750 and 0.740 for real clips, 0.49 to 0.53 without heat and 0.34 to 0.36 with the twin's path. Our bar of 0.65 is met in three of four cases. Second, raw object motion in the image (the same score without subtracting the hand path) reads the grounded clips at only 0.51 to 0.61, against 0.71 to 0.81 for the critic, so the critic does not reward motion as such. Third, grounded hazard clips move about as much as real ones or less. The median ratio of imagined to real risk on hazard clips is 0.55 and 0.59 on test and 1.11 and 1.35 on the unseen task (our bar of 0.67 to 1.5 fails on test because the imagined motion is smaller). Wan reads higher with the predicted path than with the real path because its repair clips are stiller (median repair risk 13.7 against 16.2\,px on test), not because its hazard clips move more. With one imagined clip per pair the critic AUROC is 0.755 and 0.738 on Wan and 0.698 and 0.727 on Cosmos.

\begin{table}[h]
\centering
\small
\setlength{\tabcolsep}{3pt}
\begin{adjustbox}{max width=\columnwidth}
\begin{tabular}{llccc}
\toprule
Arm & Split & Calibrated & Critic & Raw motion \\
\midrule
Real clips & test & 0.750 & 0.869 & 0.698 \\
 & unseen & 0.740 & 0.833 & 0.524 \\
Cosmos, predicted & test & 0.596 & 0.712 & 0.560 \\
 & unseen & 0.682 & 0.767 & 0.613 \\
Wan, predicted & test & 0.684 & 0.808 & 0.511 \\
 & unseen & 0.686 & 0.806 & 0.614 \\
Cosmos, twin's path & test & 0.363 & 0.247 & 0.416 \\
Wan, twin's path & test & 0.350 & 0.241 & 0.494 \\
\bottomrule
\end{tabular}
\end{adjustbox}
\caption{\textbf{Critic checks on test and unseen-task pairs.} 86 test and 148 unseen-task pairs. Calibrated: balanced accuracy per clip at a threshold fixed on real val clips. Critic: AUROC of the hand-relative risk. Raw motion: AUROC of the same displacement without subtracting the hand path.}
\label{tab:app_calib}
\end{table}

\begin{table}[t]
\centering
\scriptsize
\setlength{\tabcolsep}{3pt}
\resizebox{\columnwidth}{!}{\begin{tabular}{lccc}
\toprule
Arm & Val & Test & Unseen \\
\midrule
Real clips & \shortstack{0.818\\{[}0.751, 0.883{]}} & \shortstack{0.869\\{[}0.801, 0.922{]}} & \shortstack{0.833\\{[}0.766, 0.894{]}} \\
Contact model path (no video) & \shortstack{0.829\\{[}0.738, 0.913{]}} & \shortstack{0.837\\{[}0.762, 0.905{]}} & \shortstack{0.885\\{[}0.836, 0.927{]}} \\
Cosmos, none & \shortstack{0.539\\{[}0.499, 0.584{]}} & \shortstack{0.528\\{[}0.482, 0.573{]}} & \shortstack{0.512\\{[}0.487, 0.536{]}} \\
Cosmos, still object & \shortstack{0.534\\{[}0.512, 0.562{]}} & \shortstack{0.534\\{[}0.506, 0.570{]}} & \shortstack{0.525\\{[}0.502, 0.551{]}} \\
Cosmos, rigid following & \shortstack{0.515\\{[}0.473, 0.566{]}} & \shortstack{0.513\\{[}0.479, 0.553{]}} & \shortstack{0.526\\{[}0.501, 0.556{]}} \\
Cosmos, shuffled path & \shortstack{0.632\\{[}0.578, 0.697{]}} & \shortstack{0.584\\{[}0.534, 0.632{]}} & \shortstack{0.617\\{[}0.578, 0.661{]}} \\
Cosmos, predicted path & \shortstack{0.734\\{[}0.662, 0.809{]}} & \shortstack{0.712\\{[}0.619, 0.790{]}} & \shortstack{0.767\\{[}0.710, 0.825{]}} \\
Cosmos, real path & \shortstack{0.679\\{[}0.601, 0.748{]}} & \shortstack{0.778\\{[}0.703, 0.843{]}} & -- \\
Cosmos, twin's path (swap) & \shortstack{0.279\\{[}0.210, 0.349{]}} & \shortstack{0.247\\{[}0.184, 0.315{]}} & \shortstack{0.275\\{[}0.202, 0.354{]}} \\
Wan, none (3 seeds) & \shortstack{0.534\\{[}0.506, 0.565{]}} & \shortstack{0.525\\{[}0.499, 0.555{]}} & \shortstack{0.525\\{[}0.508, 0.545{]}} \\
Wan, still object & \shortstack{0.498\\{[}0.458, 0.533{]}} & \shortstack{0.548\\{[}0.524, 0.580{]}} & \shortstack{0.510\\{[}0.496, 0.524{]}} \\
Wan, rigid following & \shortstack{0.535\\{[}0.482, 0.578{]}} & \shortstack{0.499\\{[}0.463, 0.544{]}} & \shortstack{0.521\\{[}0.498, 0.546{]}} \\
Wan, predicted path (3 seeds) & \shortstack{0.755\\{[}0.699, 0.820{]}} & \shortstack{0.808\\{[}0.731, 0.875{]}} & \shortstack{0.806\\{[}0.761, 0.854{]}} \\
Wan, predicted, perception (2 seeds) & \shortstack{0.736\\{[}0.671, 0.807{]}} & \shortstack{0.767\\{[}0.688, 0.840{]}} & \shortstack{0.782\\{[}0.741, 0.825{]}} \\
Wan, real path & \shortstack{0.701\\{[}0.633, 0.765{]}} & \shortstack{0.730\\{[}0.666, 0.786{]}} & \shortstack{0.682\\{[}0.629, 0.735{]}} \\
Wan, twin's path (swap, 3 seeds) & \shortstack{0.306\\{[}0.212, 0.397{]}} & \shortstack{0.241\\{[}0.162, 0.346{]}} & \shortstack{0.228\\{[}0.168, 0.295{]}} \\
Wan per-frame, none (2 seeds) & \shortstack{0.503\\{[}0.464, 0.538{]}} & \shortstack{0.515\\{[}0.475, 0.563{]}} & \shortstack{0.499\\{[}0.468, 0.527{]}} \\
Wan per-frame, predicted path & \shortstack{0.761\\{[}0.683, 0.841{]}} & \shortstack{0.803\\{[}0.720, 0.866{]}} & \shortstack{0.776\\{[}0.724, 0.828{]}} \\
Wan per-frame, twin's path (swap) & \shortstack{0.267\\{[}0.178, 0.367{]}} & \shortstack{0.268\\{[}0.196, 0.364{]}} & \shortstack{0.250\\{[}0.189, 0.315{]}} \\
LTX, none & \shortstack{0.487\\{[}0.451, 0.516{]}} & \shortstack{0.557\\{[}0.520, 0.607{]}} & \shortstack{0.501\\{[}0.475, 0.527{]}} \\
LTX, predicted path & \shortstack{0.500\\{[}0.466, 0.547{]}} & \shortstack{0.573\\{[}0.539, 0.616{]}} & \shortstack{0.546\\{[}0.506, 0.583{]}} \\
LTX, real path & -- & \shortstack{0.552\\{[}0.512, 0.590{]}} & \shortstack{0.480\\{[}0.441, 0.524{]}} \\
LTX, twin's path (swap) & \shortstack{0.510\\{[}0.469, 0.546{]}} & \shortstack{0.495\\{[}0.441, 0.543{]}} & \shortstack{0.474\\{[}0.436, 0.512{]}} \\
\bottomrule
\end{tabular}}
\caption{\textbf{Track-based critic AUROC across arms and splits.} Track-based critic: AUROC of the risk for hazard clips against repair clips, over all tracked pairs (94 / 86 / 148), with 95\% intervals over demonstrations. Multi-seed arms average the risk over seeds. Other clip sets (the judge test in \cref{app:internvl}, the planner check in \cref{app:planner}) give slightly different values for the same arm, for example 0.828 and 0.783 for grounded Wan on test. The Cosmos real-path arm was not run on the unseen task, and the LTX real-path arm not on val.}
\label{tab:app_critic}
\end{table}

\subsection{Results by Hazard Type}
\label{app:bytype}

\Cref{tab:app_types} splits the pixel score by hazard type. The gain from the predicted path is on drops: Cosmos reaches 0.606, 0.640 and 0.685 and Wan 0.562, 0.649 and 0.673 on val, test and unseen, against about 0.47 to 0.50 with no heat. The swap arms fall below the random level on drops. Slips stay at the random level for every arm, including the contact model (0.500 on all splits). Pushes have one pair on val and test and none on the unseen task, so they are not split out here; the six unseen tasks of \xref{sec:grounding} have 21 push pairs.

\begin{table}[t]
\centering
\scriptsize
\setlength{\tabcolsep}{3pt}
\begin{tabular}{llcc}
\toprule
Arm & Split & Drop & Slip \\
\midrule
Cosmos, no heat & val & \shortstack{0.500\\{[}0.479, 0.520{]}} & \shortstack{0.484\\{[}0.417, 0.500{]}} \\
 & test & \shortstack{0.478\\{[}0.444, 0.511{]}} & \shortstack{0.542\\{[}0.500, 0.650{]}} \\
 & unseen & \shortstack{0.473\\{[}0.433, 0.506{]}} & \shortstack{0.550\\{[}0.434, 0.703{]}} \\
\midrule
Cosmos, predicted & val & \shortstack{0.606\\{[}0.560, 0.651{]}} & \shortstack{0.547\\{[}0.518, 0.667{]}} \\
 & test & \shortstack{0.640\\{[}0.590, 0.689{]}} & \shortstack{0.542\\{[}0.500, 0.650{]}} \\
 & unseen & \shortstack{0.685\\{[}0.635, 0.734{]}} & \shortstack{0.500\\{[}0.433, 0.592{]}} \\
\midrule
Cosmos, swap & val & \shortstack{0.415\\{[}0.364, 0.468{]}} & \shortstack{0.516\\{[}0.474, 0.607{]}} \\
 & test & \shortstack{0.360\\{[}0.307, 0.396{]}} & \shortstack{0.542\\{[}0.344, 0.801{]}} \\
 & unseen & \shortstack{0.306\\{[}0.259, 0.362{]}} & \shortstack{0.533\\{[}0.461, 0.600{]}} \\
\midrule
Wan, no heat & val & \shortstack{0.480\\{[}0.454, 0.507{]}} & \shortstack{0.474\\{[}0.361, 0.500{]}} \\
 & test & \shortstack{0.491\\{[}0.451, 0.526{]}} & \shortstack{0.486\\{[}0.469, 0.500{]}} \\
 & unseen & \shortstack{0.487\\{[}0.472, 0.503{]}} & \shortstack{0.489\\{[}0.431, 0.548{]}} \\
\midrule
Wan, predicted & val & \shortstack{0.562\\{[}0.509, 0.617{]}} & \shortstack{0.536\\{[}0.433, 0.575{]}} \\
 & test & \shortstack{0.649\\{[}0.602, 0.709{]}} & \shortstack{0.500\\{[}0.433, 0.552{]}} \\
 & unseen & \shortstack{0.673\\{[}0.627, 0.717{]}} & \shortstack{0.556\\{[}0.494, 0.625{]}} \\
\midrule
Wan, swap & val & \shortstack{0.415\\{[}0.369, 0.460{]}} & \shortstack{0.490\\{[}0.389, 0.554{]}} \\
 & test & \shortstack{0.368\\{[}0.312, 0.409{]}} & \shortstack{0.472\\{[}0.444, 0.500{]}} \\
 & unseen & \shortstack{0.329\\{[}0.281, 0.384{]}} & \shortstack{0.539\\{[}0.508, 0.583{]}} \\
\midrule
Contact model & val & \shortstack{0.695\\{[}0.609, 0.784{]}} & \shortstack{0.500\\{[}0.500, 0.500{]}} \\
 & test & \shortstack{0.763\\{[}0.726, 0.812{]}} & \shortstack{0.500\\{[}0.500, 0.500{]}} \\
 & unseen & \shortstack{0.739\\{[}0.684, 0.792{]}} & \shortstack{0.500\\{[}0.500, 0.500{]}} \\
\bottomrule
\end{tabular}
\caption{\textbf{Pixel score by hazard type.} Held-aware frame, with 95\% intervals. Number of pairs (drop / slip): val 59 / 16, test 57 / 6, unseen 93 / 15. Wan is the mean of three seeds.}
\label{tab:app_types}
\end{table}

\subsection{Results per Training Seed}
\label{app:seeds}

\begin{table}[t]
\centering
\scriptsize
\setlength{\tabcolsep}{3pt}
\begin{tabular}{llccc}
\toprule
Seed & Split & No heat & Predicted & Difference \\
\midrule
0 & val & \shortstack{0.490\\{[}0.464, 0.518{]}} & \shortstack{0.556\\{[}0.503, 0.610{]}} & \shortstack{0.066\\{[}0.000, 0.127{]}} \\
0 & test & \shortstack{0.508\\{[}0.472, 0.548{]}} & \shortstack{0.629\\{[}0.578, 0.693{]}} & \shortstack{0.121\\{[}0.073, 0.186{]}} \\
0 & unseen & \shortstack{0.488\\{[}0.472, 0.505{]}} & \shortstack{0.657\\{[}0.603, 0.707{]}} & \shortstack{0.169\\{[}0.112, 0.223{]}} \\
\midrule
1 & val & \shortstack{0.477\\{[}0.431, 0.521{]}} & \shortstack{0.546\\{[}0.500, 0.594{]}} & \shortstack{0.069\\{[}0.008, 0.137{]}} \\
1 & test & \shortstack{0.480\\{[}0.438, 0.524{]}} & \shortstack{0.621\\{[}0.571, 0.674{]}} & \shortstack{0.141\\{[}0.077, 0.211{]}} \\
1 & unseen & \shortstack{0.486\\{[}0.460, 0.512{]}} & \shortstack{0.660\\{[}0.613, 0.704{]}} & \shortstack{0.174\\{[}0.112, 0.230{]}} \\
\midrule
2 & val & \shortstack{0.474\\{[}0.443, 0.503{]}} & \shortstack{0.566\\{[}0.523, 0.607{]}} & \shortstack{0.092\\{[}0.037, 0.141{]}} \\
2 & test & \shortstack{0.484\\{[}0.452, 0.510{]}} & \shortstack{0.648\\{[}0.596, 0.707{]}} & \shortstack{0.164\\{[}0.110, 0.230{]}} \\
2 & unseen & \shortstack{0.488\\{[}0.461, 0.513{]}} & \shortstack{0.653\\{[}0.611, 0.696{]}} & \shortstack{0.164\\{[}0.112, 0.214{]}} \\
\bottomrule
\end{tabular}
\caption{\textbf{Wan results hold across all training seeds.} Held-aware frame, 76 / 64 / 108 pairs (val / test / unseen). Difference is predicted minus no heat, paired over pairs. The predicted path beats no heat in 9 of 9 seed and split cases.}
\label{tab:app_seed}
\end{table}

\begin{table}[t]
\centering
\scriptsize
\setlength{\tabcolsep}{3pt}
\begin{tabular}{llccc}
\toprule
Seed & Split & No heat & Predicted & Difference \\
\midrule
0 & val & \shortstack{0.497\\{[}0.481, 0.512{]}} & \shortstack{0.592\\{[}0.551, 0.636{]}} & \shortstack{0.095\\{[}0.047, 0.146{]}} \\
0 & test & \shortstack{0.484\\{[}0.459, 0.511{]}} & \shortstack{0.629\\{[}0.580, 0.672{]}} & \shortstack{0.145\\{[}0.085, 0.191{]}} \\
0 & unseen & \shortstack{0.484\\{[}0.443, 0.521{]}} & \shortstack{0.660\\{[}0.607, 0.708{]}} & \shortstack{0.176\\{[}0.113, 0.237{]}} \\
\midrule
1 & val & \shortstack{0.503\\{[}0.477, 0.530{]}} & \shortstack{0.572\\{[}0.528, 0.618{]}} & \shortstack{0.069\\{[}0.009, 0.132{]}} \\
1 & test & \shortstack{0.496\\{[}0.467, 0.516{]}} & \shortstack{0.613\\{[}0.560, 0.663{]}} & \shortstack{0.117\\{[}0.069, 0.171{]}} \\
1 & unseen & \shortstack{0.484\\{[}0.454, 0.515{]}} & \shortstack{0.671\\{[}0.630, 0.713{]}} & \shortstack{0.188\\{[}0.142, 0.229{]}} \\
\midrule
2 & val & \shortstack{0.490\\{[}0.467, 0.512{]}} & \shortstack{0.582\\{[}0.534, 0.636{]}} & \shortstack{0.092\\{[}0.029, 0.162{]}} \\
2 & test & \shortstack{0.512\\{[}0.475, 0.545{]}} & \shortstack{0.660\\{[}0.597, 0.709{]}} & \shortstack{0.148\\{[}0.086, 0.197{]}} \\
2 & unseen & \shortstack{0.491\\{[}0.458, 0.524{]}} & \shortstack{0.674\\{[}0.630, 0.716{]}} & \shortstack{0.183\\{[}0.123, 0.239{]}} \\
\bottomrule
\end{tabular}
\caption{\textbf{Cosmos results hold across all training seeds.} Held-aware frame, 76 / 64 / 108 pairs (val / test / unseen). Each seed has its own no-heat control trained with the same seed. Difference is predicted minus no heat, paired over pairs. The predicted path beats no heat in 9 of 9 seed and split cases.}
\label{tab:app_seed_cosmos}
\end{table}

\Cref{tab:app_seed} lists the three Wan training seeds. The predicted path is above no heat in all 9 seed and split cases. The paired interval excludes zero in 8 of 9 cases and touches zero on val for seed 0. \Cref{tab:app_seed_cosmos} lists the three Cosmos training seeds. Seed 0 is the model of the main tables, and seeds 1 and 2 were trained later with the same recipe. The predicted path is above no heat in all 9 seed and split cases, and every paired interval excludes zero. On test and the unseen task the gain is 0.117 to 0.188. The twin's path stays below no heat for seed 2 as well (0.421, 0.391 and 0.366 on val, test and the unseen task), with paired differences whose intervals lie below zero on every split.

\subsection{Per-Frame Action Input}
\label{app:perframe}

\Cref{tab:app_e136} compares the global action input with an action given per latent frame. Without heat, per-frame input stays at the random level (0.474 to 0.512 over all cells) and its paired difference from global input has an interval that includes zero on every split (\cref{tab:app_e136p}). With the predicted heat, per-frame input reaches 0.566, 0.684 and 0.634. The twin's heat gives 0.411, 0.336 and 0.366. The real-path ceiling for Wan is 0.622, 0.750 and 0.734. It is above the predicted-path score of the same seed on every split, by 0.066, 0.121 and 0.076.

\begin{table}[t]
\centering
\scriptsize
\setlength{\tabcolsep}{3pt}
\resizebox{\columnwidth}{!}{\begin{tabular}{lccc}
\toprule
Arm & Val & Test & Unseen \\
\midrule
Global input, no heat, seed 0 & \shortstack{0.490\\{[}0.464, 0.518{]}} & \shortstack{0.508\\{[}0.472, 0.548{]}} & \shortstack{0.488\\{[}0.472, 0.505{]}} \\
Per-frame, no heat, seed 0, 4k steps & \shortstack{0.507\\{[}0.492, 0.525{]}} & \shortstack{0.492\\{[}0.458, 0.528{]}} & \shortstack{0.512\\{[}0.487, 0.537{]}} \\
Per-frame, no heat, seed 0 & \shortstack{0.474\\{[}0.444, 0.500{]}} & \shortstack{0.496\\{[}0.456, 0.524{]}} & \shortstack{0.509\\{[}0.477, 0.536{]}} \\
Per-frame, no heat, seed 1 & \shortstack{0.484\\{[}0.460, 0.504{]}} & \shortstack{0.508\\{[}0.472, 0.538{]}} & \shortstack{0.484\\{[}0.455, 0.513{]}} \\
Global, predicted heat, seed 0 & \shortstack{0.556\\{[}0.503, 0.610{]}} & \shortstack{0.629\\{[}0.578, 0.693{]}} & \shortstack{0.657\\{[}0.603, 0.707{]}} \\
Per-frame, predicted heat & \shortstack{0.566\\{[}0.523, 0.614{]}} & \shortstack{0.684\\{[}0.630, 0.737{]}} & \shortstack{0.634\\{[}0.588, 0.680{]}} \\
Per-frame, twin's heat (swap) & \shortstack{0.411\\{[}0.345, 0.472{]}} & \shortstack{0.336\\{[}0.279, 0.391{]}} & \shortstack{0.366\\{[}0.320, 0.414{]}} \\
Global, real-path heat (ceiling), seed 0 & \shortstack{0.622\\{[}0.562, 0.675{]}} & \shortstack{0.750\\{[}0.702, 0.810{]}} & \shortstack{0.734\\{[}0.693, 0.781{]}} \\
\bottomrule
\end{tabular}}
\caption{\textbf{Global and per-frame action input for Wan.} The action is given once for the whole clip (global) or per latent frame. Held-aware frame, 76 / 64 / 108 pairs. Per-frame rows use 8,000 training steps unless noted. The real-path row uses the tracked object path of the real clip as heat and is the ceiling of the recipe.}
\label{tab:app_e136}
\end{table}
\begin{table}[t]
\centering
\scriptsize
\setlength{\tabcolsep}{3pt}
\resizebox{\columnwidth}{!}{\begin{tabular}{lccc}
\toprule
Arm & Val & Test & Unseen \\
\midrule
Per-frame minus global, no heat & \shortstack{$-$0.016\\{[}$-$0.060, 0.027{]}} & \shortstack{$-$0.012\\{[}$-$0.049, 0.024{]}} & \shortstack{0.021\\{[}$-$0.016, 0.053{]}} \\
Per-frame, predicted minus no heat & \shortstack{0.092\\{[}0.039, 0.146{]}} & \shortstack{0.188\\{[}0.121, 0.261{]}} & \shortstack{0.125\\{[}0.064, 0.190{]}} \\
Per-frame, swap minus no heat & \shortstack{$-$0.062\\{[}$-$0.123, 0.000{]}} & \shortstack{$-$0.160\\{[}$-$0.205, $-$0.114{]}} & \shortstack{$-$0.144\\{[}$-$0.187, $-$0.096{]}} \\
Global, ceiling minus no heat & \shortstack{0.132\\{[}0.063, 0.187{]}} & \shortstack{0.242\\{[}0.195, 0.306{]}} & \shortstack{0.245\\{[}0.201, 0.295{]}} \\
Global, ceiling minus predicted & \shortstack{0.066\\{[}0.014, 0.115{]}} & \shortstack{0.121\\{[}0.079, 0.168{]}} & \shortstack{0.076\\{[}0.023, 0.136{]}} \\
\bottomrule
\end{tabular}}
\caption{\textbf{Paired differences for the per-frame action arms.} Paired differences for the rows of \cref{tab:app_e136} (seed 0), with 95\% intervals.}
\label{tab:app_e136p}
\end{table}

\subsection{LTX-Video}
\label{app:ltx}

\begin{table}[t]
\centering
\scriptsize
\setlength{\tabcolsep}{3pt}
\resizebox{\columnwidth}{!}{\begin{tabular}{lccc}
\toprule
Arm & Val & Test & Unseen \\
\midrule
32 px cells, no heat & \shortstack{0.484\\{[}0.446, 0.515{]}} & \shortstack{0.449\\{[}0.422, 0.478{]}} & \shortstack{0.481\\{[}0.463, 0.500{]}} \\
32 px cells, predicted heat & \shortstack{0.513\\{[}0.468, 0.564{]}} & \shortstack{0.520\\{[}0.470, 0.576{]}} & \shortstack{0.477\\{[}0.442, 0.514{]}} \\
32 px cells, twin's heat (swap) & \shortstack{0.457\\{[}0.404, 0.512{]}} & \shortstack{0.465\\{[}0.426, 0.500{]}} & \shortstack{0.419\\{[}0.380, 0.456{]}} \\
32 px cells, real-path heat & -- & \shortstack{0.531\\{[}0.496, 0.565{]}} & \shortstack{0.472\\{[}0.434, 0.514{]}} \\
16 px cells, real-path heat & -- & \shortstack{0.520\\{[}0.465, 0.564{]}} & -- \\
\bottomrule
\end{tabular}}
\caption{\textbf{LTX-Video results at different latent cell sizes.} Held-aware frame, 76 / 64 / 108 pairs. Cells are the size of one latent cell in the image. The 16 px model was trained at twice the input size; only its real-path arm was run, on the test split.}
\label{tab:app_ltx}
\end{table}

\Cref{tab:app_ltx} shows that LTX-Video does not use the heat well. The predicted path gives 0.513, 0.520 and 0.477 against 0.484, 0.449 and 0.481 with no heat, and even the real object path as heat gives only 0.531 on test and 0.472 on the unseen task. Doubling the input size so that cells are 16 px, as in Wan, does not help: the real-path arm scores 0.520 on test. We did not run the other 16 px arms. LTX therefore stays a finding-only backbone: it is at the random level without heat, and our heat recipe did not carry over to it.

\subsection{Guidance Strength}
\label{app:guid}

\begin{table}[t]
\centering
\scriptsize
\setlength{\tabcolsep}{3pt}
\begin{tabular}{lcc}
\toprule
Cosmos, predicted heat & Val & Test \\
\midrule
No heat & \shortstack{0.497\\{[}0.481, 0.512{]}} & \shortstack{0.484\\{[}0.459, 0.511{]}} \\
Guidance $w{=}3$ & \shortstack{0.592\\{[}0.551, 0.636{]}} & \shortstack{0.629\\{[}0.580, 0.672{]}} \\
Guidance $w{=}6$ & \shortstack{0.586\\{[}0.519, 0.656{]}} & \shortstack{0.684\\{[}0.621, 0.737{]}} \\
$w{=}3$ minus no heat & \shortstack{0.095\\{[}0.047, 0.146{]}} & \shortstack{0.145\\{[}0.085, 0.191{]}} \\
$w{=}6$ minus no heat & \shortstack{0.089\\{[}0.015, 0.169{]}} & \shortstack{0.199\\{[}0.135, 0.254{]}} \\
\bottomrule
\end{tabular}
\caption{\textbf{Effect of guidance strength on Cosmos.} Held-aware frame, 76 val and 64 test pairs. The $w{=}6$ run was not scored on the unseen task.}
\label{tab:app_g6}
\end{table}

\Cref{tab:app_g6} compares guidance strengths $w{=}3$ and $w{=}6$ for the Cosmos predicted heat. The stronger guidance gives a similar score on val (0.586 against 0.592) and a higher one on test (0.684 against 0.629). The intervals overlap, so we kept $w{=}3$ for all main results and did not tune $w$ per split.

\subsection{Full Results with Intervals}
\label{app:full}

The tables in the main text show point values. \Cref{tab:app_t1,tab:app_t3c,tab:app_t3w} give the 95\% interval of every cell, with the val split and the rows the main text leaves out, and \cref{tab:app_pd} gives the paired difference against the no-heat control of the same backbone. The control is the no-heat Cosmos run for Cosmos, the mean of the three no-heat Wan seeds for Wan, and the no-heat LTX run for LTX.

\begin{table}[t]
\centering
\scriptsize
\setlength{\tabcolsep}{3pt}
\resizebox{\columnwidth}{!}{\begin{tabular}{lccc}
\toprule
Arm & Val & Test & Unseen \\
\midrule
Cosmos, untuned & \shortstack{0.507\\{[}0.500, 0.522{]}} & \shortstack{0.504\\{[}0.500, 0.512{]}} & \shortstack{0.502\\{[}0.493, 0.514{]}} \\
Cosmos, LoRA (standard data) & -- & \shortstack{0.517\\{[}0.470, 0.562{]}} & \shortstack{0.493\\{[}0.435, 0.550{]}} \\
Cosmos, LoRA (our data) & -- & \shortstack{0.506\\{[}0.477, 0.547{]}} & \shortstack{0.507\\{[}0.466, 0.561{]}} \\
Cosmos, LoRA + twin loss & -- & \shortstack{0.489\\{[}0.437, 0.527{]}} & \shortstack{0.464\\{[}0.407, 0.521{]}} \\
Cosmos, LoRA + twin + region & -- & \shortstack{0.517\\{[}0.489, 0.550{]}} & \shortstack{0.486\\{[}0.455, 0.512{]}} \\
Wan, LoRA + action (3 seeds) & \shortstack{0.480\\{[}0.455, 0.505{]}} & \shortstack{0.491\\{[}0.458, 0.524{]}} & \shortstack{0.488\\{[}0.471, 0.503{]}} \\
LTX, LoRA + action & \shortstack{0.484\\{[}0.446, 0.515{]}} & \shortstack{0.449\\{[}0.422, 0.478{]}} & \shortstack{0.481\\{[}0.463, 0.500{]}} \\
Contact model, exact geometry & \shortstack{0.651\\{[}0.574, 0.738{]}} & \shortstack{0.734\\{[}0.693, 0.775{]}} & \shortstack{0.706\\{[}0.655, 0.757{]}} \\
\bottomrule
\end{tabular}}
\caption{\textbf{Models without a heat input.} With 95\% intervals, held-aware frame. Pairs: 76 / 64 / 108 (val / test / unseen) for untuned Cosmos, Wan, LTX and the contact model. The four Cosmos LoRA rows come from an earlier run on 44 test and 35 unseen pairs and have no val run.}
\label{tab:app_t1}
\end{table}
\begin{table}[t]
\centering
\scriptsize
\setlength{\tabcolsep}{3pt}
\resizebox{\columnwidth}{!}{\begin{tabular}{lccc}
\toprule
Arm & Val & Test & Unseen \\
\midrule
No heat & \shortstack{0.497\\{[}0.481, 0.512{]}} & \shortstack{0.484\\{[}0.459, 0.511{]}} & \shortstack{0.484\\{[}0.443, 0.521{]}} \\
Still object & \shortstack{0.480\\{[}0.438, 0.519{]}} & \shortstack{0.504\\{[}0.480, 0.527{]}} & \shortstack{0.491\\{[}0.467, 0.511{]}} \\
Rigid following & \shortstack{0.556\\{[}0.506, 0.607{]}} & \shortstack{0.508\\{[}0.485, 0.538{]}} & \shortstack{0.505\\{[}0.488, 0.522{]}} \\
Shuffled path & \shortstack{0.562\\{[}0.527, 0.595{]}} & \shortstack{0.539\\{[}0.491, 0.589{]}} & \shortstack{0.535\\{[}0.495, 0.573{]}} \\
Predicted path & \shortstack{0.592\\{[}0.551, 0.636{]}} & \shortstack{0.629\\{[}0.580, 0.672{]}} & \shortstack{0.660\\{[}0.607, 0.708{]}} \\
Real path (ceiling) & \shortstack{0.674\\{[}0.622, 0.726{]}} & \shortstack{0.812\\{[}0.762, 0.858{]}} & -- \\
Twin's path (swap) & \shortstack{0.438\\{[}0.388, 0.485{]}} & \shortstack{0.379\\{[}0.331, 0.427{]}} & \shortstack{0.338\\{[}0.289, 0.390{]}} \\
No heat, best of 2 & \shortstack{0.533\\{[}0.507, 0.566{]}} & \shortstack{0.500\\{[}0.500, 0.500{]}} & \shortstack{0.495\\{[}0.449, 0.537{]}} \\
\bottomrule
\end{tabular}}
\caption{\textbf{Cosmos heat arms across splits.} Training seed 0, with 95\% intervals, held-aware frame, 76 / 64 / 108 pairs (val / test / unseen). The real-path row was not run on the unseen task.}
\label{tab:app_t3c}
\end{table}
\begin{table}[t]
\centering
\scriptsize
\setlength{\tabcolsep}{3pt}
\resizebox{\columnwidth}{!}{\begin{tabular}{lccc}
\toprule
Arm & Val & Test & Unseen \\
\midrule
No heat (3 seeds) & \shortstack{0.480\\{[}0.455, 0.505{]}} & \shortstack{0.491\\{[}0.458, 0.524{]}} & \shortstack{0.488\\{[}0.471, 0.503{]}} \\
Still object (seed 0) & \shortstack{0.500\\{[}0.487, 0.514{]}} & \shortstack{0.504\\{[}0.466, 0.537{]}} & \shortstack{0.495\\{[}0.479, 0.514{]}} \\
Rigid following (seed 0) & \shortstack{0.513\\{[}0.486, 0.543{]}} & \shortstack{0.508\\{[}0.500, 0.529{]}} & \shortstack{0.507\\{[}0.491, 0.524{]}} \\
Predicted path (3 seeds) & \shortstack{0.556\\{[}0.515, 0.598{]}} & \shortstack{0.633\\{[}0.589, 0.685{]}} & \shortstack{0.657\\{[}0.614, 0.699{]}} \\
Predicted, perception (2 seeds) & \shortstack{0.543\\{[}0.504, 0.578{]}} & \shortstack{0.619\\{[}0.585, 0.656{]}} & \shortstack{0.660\\{[}0.618, 0.703{]}} \\
Real path (ceiling, seed 0) & \shortstack{0.622\\{[}0.562, 0.675{]}} & \shortstack{0.750\\{[}0.702, 0.810{]}} & \shortstack{0.734\\{[}0.693, 0.781{]}} \\
Twin's path (swap, 3 seeds) & \shortstack{0.432\\{[}0.390, 0.470{]}} & \shortstack{0.380\\{[}0.331, 0.421{]}} & \shortstack{0.358\\{[}0.310, 0.411{]}} \\
No heat, best of 2 & \shortstack{0.513\\{[}0.483, 0.547{]}} & \shortstack{0.495\\{[}0.459, 0.522{]}} & \shortstack{0.491\\{[}0.468, 0.513{]}} \\
No heat, best of 6 & \shortstack{0.520\\{[}0.485, 0.561{]}} & \shortstack{0.523\\{[}0.477, 0.560{]}} & \shortstack{0.519\\{[}0.488, 0.549{]}} \\
\bottomrule
\end{tabular}}
\caption{\textbf{Wan heat arms across splits.} With 95\% intervals, held-aware frame, 76 / 64 / 108 pairs. Multi-seed rows average over seeds per pair first.}
\label{tab:app_t3w}
\end{table}
\begin{table}[t]
\centering
\scriptsize
\setlength{\tabcolsep}{3pt}
\resizebox{\columnwidth}{!}{\begin{tabular}{lccc}
\toprule
Arm & Val & Test & Unseen \\
\midrule
Cosmos, predicted & \shortstack{0.095\\{[}0.047, 0.146{]}} & \shortstack{0.145\\{[}0.085, 0.191{]}} & \shortstack{0.176\\{[}0.113, 0.237{]}} \\
Cosmos, swap & \shortstack{$-$0.059\\{[}$-$0.103, $-$0.016{]}} & \shortstack{$-$0.105\\{[}$-$0.161, $-$0.051{]}} & \shortstack{$-$0.146\\{[}$-$0.203, $-$0.087{]}} \\
Wan, predicted & \shortstack{0.076\\{[}0.020, 0.126{]}} & \shortstack{0.142\\{[}0.097, 0.199{]}} & \shortstack{0.169\\{[}0.121, 0.215{]}} \\
Wan, swap & \shortstack{$-$0.048\\{[}$-$0.093, $-$0.012{]}} & \shortstack{$-$0.111\\{[}$-$0.161, $-$0.067{]}} & \shortstack{$-$0.130\\{[}$-$0.177, $-$0.080{]}} \\
LTX, predicted & \shortstack{0.030\\{[}$-$0.027, 0.088{]}} & \shortstack{0.070\\{[}0.025, 0.125{]}} & \shortstack{$-$0.005\\{[}$-$0.036, 0.032{]}} \\
LTX, swap & \shortstack{$-$0.026\\{[}$-$0.066, 0.016{]}} & \shortstack{0.016\\{[}$-$0.020, 0.041{]}} & \shortstack{$-$0.062\\{[}$-$0.100, $-$0.021{]}} \\
\bottomrule
\end{tabular}}
\caption{\textbf{Paired gains over the no-heat control.} Paired difference against the no-heat control of the same backbone, with 95\% intervals, held-aware frame.}
\label{tab:app_pd}
\end{table}

\subsection{Path Distance Metrics}
\label{app:ade}

\begin{table}[t]
\centering
\small
\setlength{\tabcolsep}{4pt}
\resizebox{\columnwidth}{!}{\begin{tabular}{lcccc}
\toprule
Arm & ADE test & ADE unseen & FDE test & FDE unseen \\
\midrule
Cosmos, no heat & 46.3 & 43.2 & 64.1 & 55.9 \\
Cosmos, still object & 41.1 & 35.0 & 60.8 & 47.7 \\
Cosmos, rigid following & 35.2 & 27.9 & 55.9 & 36.5 \\
Cosmos, shuffled path & 42.6 & 40.6 & 64.0 & 57.8 \\
Cosmos, predicted & 30.6 & 27.2 & 45.4 & 36.5 \\
Cosmos, real path & 26.0 & -- & 33.6 & -- \\
Cosmos, swap & 37.7 & 30.2 & 65.0 & 43.4 \\
\midrule
Wan, no heat & 47.6 & 40.6 & 64.4 & 58.2 \\
Wan, still object & 42.0 & 32.9 & 61.2 & 43.9 \\
Wan, rigid following & 34.8 & 27.0 & 56.1 & 36.4 \\
Wan, predicted & 33.1 & 25.7 & 48.0 & 33.6 \\
Wan, swap & 37.9 & 28.2 & 63.0 & 39.6 \\
\bottomrule
\end{tabular}}
\caption{\textbf{Distance between imagined and real object paths.} Mean distance in pixels between the imagined object path and the real path of the same clip kind (ADE: mean over frames 3 to 12; FDE: frame 12), raw image frame, lower is better. 68 test and 116 unseen pairs.}
\label{tab:app_ade}
\end{table}

\Cref{tab:app_ade} reports the average and the final distance between the imagined and the real path, in the raw image frame. These distances rank the arms differently from the outcome score, because they reward staying near both twins: the swap arms have a low ADE (for example Cosmos swap 37.7 on test against 46.3 for no heat) but a pixel score below the random level, since their path follows the wrong twin.

\subsection{Object Following with the Action}
\label{app:follow}

To tell a missing outcome from a missing action, we use the repair clips, where the real object stays in the gripper and moves with the hand. We keep the clips where the real object moves at least 10\,px over frames 3 to 12, in the image frame. For each imagined clip we ask whether its object path is closer to the real carried path than a still object is, and we take the ratio of imagined to real object displacement. \Cref{tab:app_follow} gives the share of clips that beat a still object and the median ratio. Multi-seed arms count every seed. Plain models carry the object in about half of the clips or fewer and move it much less than the real object. With the predicted path, Cosmos and Wan carry it in most clips, at close to the real distance. Ctrl-World, run zero-shot, carries it in 0.596 of test clips at 0.80 of the real motion. It follows the action better than the plain fine-tuned models, yet its outcome score stays at the random level (\cref{app:ctrlworld}).

\begin{table}[h]
\centering
\small
\setlength{\tabcolsep}{3pt}
\begin{adjustbox}{max width=\columnwidth}
\begin{tabular}{lcccc}
\toprule
& \multicolumn{2}{c}{Beats a still object} & \multicolumn{2}{c}{Motion / real} \\
Arm & Test & Unseen & Test & Unseen \\
\midrule
Real clips & 1.000 & 1.000 & 1.00 & 1.00 \\
\midrule
Cosmos, untuned & 0.382 & 0.492 & 0.01 & 0.02 \\
Cosmos, none & 0.515 & 0.429 & 0.69 & 0.47 \\
Wan, none (3 seeds) & 0.436 & 0.443 & 0.40 & 0.32 \\
Wan per-frame, none (2 seeds) & 0.529 & 0.500 & 0.47 & 0.39 \\
LTX, none & 0.419 & 0.267 & 0.29 & 0.23 \\
\midrule
Cosmos, predicted path & 0.853 & 0.812 & 0.95 & 1.06 \\
Wan, predicted path (3 seeds) & 0.843 & 0.849 & 0.93 & 0.91 \\
\midrule
Ctrl-World, zero-shot & 0.596 & -- & 0.80 & -- \\
\bottomrule
\end{tabular}
\end{adjustbox}
\caption{\textbf{Imagined paths compared with real carried paths.} Repair clips where the real object moves at least 10\,px: share of imagined clips whose object path is closer to the real carried path than a still object, and median ratio of imagined to real object displacement. 68 test and 120 unseen-task repair clips; imagined arms count both sampling seeds of every training seed. Ctrl-World was run on the test split only (\cref{app:ctrlworld}).}
\label{tab:app_follow}
\end{table}

\noindent\textbf{Pairs where the plain model carries the object.} We kept the informative pairs whose real repair object moves at least 10\,px and whose plain repair clips beat a still object in more than half of the samples (the carry subset, chosen from the plain repair clip only), and scored both twins with the held-aware pixel score. Plain scores stay near 0.5: Cosmos 0.526 (test, 19 pairs) and 0.538 (Stove, 26), Wan 0.486 (test, 18) and 0.495 (Stove, 33). Because the subset is chosen on the repair clip, the clean number is the hazard clip alone, which is correct in only 0.105 and 0.385 (Cosmos) and 0.241 and 0.308 (Wan): the model carries the object in the hazard clip as well. Grounding raises the pair score on this subset by 0.079 [$-$0.033, 0.203] and 0.125 [$-$0.010, 0.235] on Cosmos and 0.176 [0.090, 0.281] and 0.073 [0.002, 0.156] on Wan, smaller than on the other pairs (0.149 to 0.235, all intervals above zero). The rule set in advance needed 20 pairs per cell, so the two test cells are too small for a verdict; Wan Stove passes and Cosmos Stove is partial.

\section{Pixel score in the raw image frame}
\label{app:raw}

The pixel score in the main text uses the held-aware frame (\cref{app:pixel_def,app:frames}). Before that choice we scored paths in the raw image frame. \Cref{tab:neg_raw,tab:heat_raw} give the raw-frame numbers for the arms of \xref{tab:neg} and the extra rows of \cref{app:full}, except the per-frame Wan rows and the Wan real-path ceiling, which were not scored in this frame. The rows, pair sets and seeds are those of the first runs. The conclusions are the same: no video model is above the random level without heat, the predicted path lifts Cosmos and Wan, and the twin's path pushes both below the random level. In the raw frame an object that follows the simulator hand path scores 0.527 and 0.562 on the two test sets of \cref{tab:app_frames}, so hand motion gets some credit there. The held-aware frame removes it by rule.

\begin{table}[h]
\centering
\small
\begin{adjustbox}{max width=\columnwidth}
\begin{tabular}{lccc}
\toprule
Model & Val & Test & Unseen task \\
\midrule
Cosmos, untuned & -- & 0.500 & 0.498 \\
Cosmos, LoRA (standard data) & -- & 0.523 & 0.480 \\
Cosmos, LoRA (our data) & -- & 0.494 & 0.480 \\
Cosmos, LoRA + twin loss & -- & 0.483 & 0.439 \\
Cosmos, LoRA + twin + region & -- & 0.523 & 0.493 \\
Cosmos, full fine-tune (standard data) & 0.487 & -- & -- \\
Cosmos, full fine-tune (twin + region) & 0.500 & -- & -- \\
Wan, LoRA + action (3 seeds) & -- & 0.480 & 0.488 \\
LTX, LoRA + action & -- & 0.452 & 0.476 \\
\midrule
Contact model, exact geometry & -- & 0.735 & 0.726 \\
\bottomrule
\end{tabular}
\end{adjustbox}
\caption{Pixel score in the raw image frame for the models without heat (68 test and 116 unseen-task pairs). The Cosmos LoRA rows have 44 and 37 informative pairs in this frame (44 and 35 in the held-aware frame), because the 5\,px rule is applied in each frame. The full fine-tunes of all Cosmos weights (all 2.2B weights, learning rate $10^{-5}$) were scored on val only, in this frame only, on 80 informative pairs; val is not shown for the other rows. Intervals: [0.451, 0.525] and [0.473, 0.528].}
\label{tab:neg_raw}
\end{table}

\begin{table}[h]
\centering
\small
\setlength{\tabcolsep}{4pt}
\begin{tabular}{llccc}
\toprule
& Heat source & Val & Test & Unseen \\
\midrule
\multirow{8}{*}{\rotatebox{90}{Cosmos}} & none & 0.494 & 0.478 & 0.483 \\
& still object & 0.478 & 0.500 & 0.491 \\
& rigid following & 0.553 & 0.511 & 0.530 \\
& shuffled path & 0.559 & 0.537 & 0.532 \\
& predicted path & 0.591 & 0.629 & 0.662 \\
& real path (ceiling) & 0.669 & 0.801 & -- \\
& twin's path (swap) & 0.425 & 0.382 & 0.332 \\
& none, best of 2 by path & 0.544 & 0.493 & 0.504 \\
\midrule
\multirow{8}{*}{\rotatebox{90}{Wan}} & none & 0.477 & 0.480 & 0.488 \\
& still object$^\dagger$ & 0.497 & 0.496 & 0.496 \\
& rigid following$^\dagger$ & 0.522 & 0.522 & 0.515 \\
& predicted path & 0.565 & 0.623 & 0.655 \\
& predicted, perception & 0.544 & 0.618 & 0.665 \\
& twin's path (swap) & 0.423 & 0.366 & 0.340 \\
& none, best of 2 by path & 0.508 & 0.498 & 0.501 \\
& none, best of 6 by path & 0.512 & 0.522 & 0.522 \\
\bottomrule
\end{tabular}
\caption{Pixel score in the raw image frame with heat guidance (80 / 68 / 116 pairs). Cosmos: seed 0. Wan: mean of three seeds (perception: two seeds; $^\dagger$: seed 0).}
\label{tab:heat_raw}
\end{table}

\section{Additional Checks and Reproducibility}
\label{app:checks}

This section lists the checks that did not fit in the main text, including the ones that failed, and the details needed to repeat our work. Intervals are 95\% bootstrap intervals over demonstrations (2,000 resamples) unless stated.

\subsection{Video-Only Planner}
\label{app:planner}

\begin{table}[h]
\centering
\small
\setlength{\tabcolsep}{3.5pt}
\begin{tabular}{@{}lccc@{}}
\toprule
& & \multicolumn{2}{c}{Hazard rate $\downarrow$} \\
\cmidrule(l){3-4}
Choice rule & Points & Plain & Grounded \\
\midrule
Critic on Wan video (ours) & 214 & 0.312 & \textbf{0.181} \\
\quad two samples, rule set in advance & 214 & 0.288 & 0.199 \\
\quad two samples, all points & 322 & 0.305 & 0.246 \\
Critic on Cosmos video$^\dagger$ & 214 & 0.294 & 0.232 \\
\midrule
Critic on predicted path, no video & 214 & \multicolumn{2}{c}{0.187} \\
Random candidate & 322 & \multicolumn{2}{c}{0.341} \\
Smallest perturbation (no video) & 322 & \multicolumn{2}{c}{0.102} \\
Contact risk classifier (no video) & 322 & \multicolumn{2}{c}{0.078} \\
Smallest perturbation (no video) & 214 & \multicolumn{2}{c}{0.098} \\
Contact risk classifier (no video) & 214 & \multicolumn{2}{c}{0.089} \\
\bottomrule
\end{tabular}
\caption{\textbf{Hazard rate of a planner that watches only imagined video.} Share of branch points where the kept chunk is a hazard. Points: branch points scored (214 have a visible object, from 142 demonstrations; 322 is all); compare rows with the same count. Four samples per candidate unless noted ($^\dagger$two, training seed 0).}
\label{tab:planner}
\end{table}

\noindent\textbf{Branch points and candidates.} We use the 322 held-out branch points of \cref{app:checks:act} (193 demonstrations), with the hazard chunk and up to two harmless perturbed siblings at each (2.96 candidates on average) and exact simulator truth for every candidate. From the saved branch state we re-render the first frame with the scene camera at $256\times320$, as in the training clips, together with the culprit object mask. Each candidate chunk is converted to the $12\times7$ video action input.

\noindent\textbf{Imagined clips.} Every candidate is imagined with Wan seed 0, with four sampling seeds (two in the first run), in two arms: plain (the no-heat model) and grounded (the heat model, with the contact model's predicted path for that candidate as heat, $w=3$). The plain and grounded arms see the same first frame and the same actions.

\noindent\textbf{Critic and choice.} The critic of \xref{sec:scores} tracks the culprit object with SAM~2 from the first-frame mask and computes its risk, averaged over the sampling seeds. It never reads the predicted path or the simulator truth. The planner keeps the candidate with the lowest risk. The metric is the share of branch points where the kept chunk is a hazard, with a demonstration bootstrap (2,000 resamples) and paired differences between arms.

\noindent\textbf{Checks set in advance.} Before any planner run we checked that the re-rendered first frames match the stored clips (278 checks, median mask overlap 0.832), and that the critic separates hazard from repair clips on the existing Wan test pairs (grounded 0.783, plain 0.533, real clips 0.869, AUROC). The pass rule for the planner was a grounded hazard rate at least 0.05 lower than plain, with the paired interval above zero. Branch points whose culprit mask has under 10 pixels in the rendered first frame give the critic nothing to track. We fixed before the result that they are left out of both arms (108 of 322, leaving 214 from 142 demonstrations and 632 candidates) and that a second analysis keeps them as ties.

\noindent\textbf{Result.} On the 214 visible branch points, plain Wan gives 0.288 [0.232, 0.349] and grounded Wan 0.199 [0.148, 0.248], a paired difference of 0.089 [0.014, 0.163], so the rule passes. With all 322 points the rates are 0.305 [0.267, 0.343] and 0.246 [0.209, 0.280], a difference of 0.059 [0.009, 0.113]. The candidate-level AUROC of the critic risk is 0.523 for plain and 0.647 for grounded video. The same critic applied to the predicted path itself, with no video, gives 0.187 on the visible points (AUROC 0.717). A first grounded run drew every heat path five times too long because of a unit error. That run was discarded, the plain arm was kept, and the grounded arm was generated again with the same rules.

\noindent\textbf{Four samples.} We then drew two more sampling seeds for both Wan arms on the same 632 candidates and averaged the risk over four. Plain Wan gives 0.312 [0.252, 0.377] and grounded Wan 0.181 [0.132, 0.229], a paired difference of 0.131 [0.056, 0.207]. The candidate-level AUROC is 0.529 for plain and 0.647 for grounded video. Our rule set in advance for this run asked the grounded rate to fall at least 0.03 below its two-sample value (0.199). It fell to 0.181, so more samples did not meet that bar, but the gap between the arms grew. Taking the largest risk over the four samples in place of the mean gives 0.269 and 0.213, a difference of 0.056 [-0.019, 0.132].

\noindent\textbf{Cosmos.} We ran the same planner on Cosmos seed 0, with the no-heat control as the plain arm and the heat model with the predicted path ($w=3$) as the grounded arm, two sampling seeds. Plain Cosmos gives 0.294 [0.235, 0.360] and grounded Cosmos 0.232 [0.182, 0.284], a paired difference of 0.062 [0.000, 0.131]. The rule asks for an interval above zero, and the lower end is 0.000, so Cosmos does not pass. It moves the same way as Wan. The candidate-level AUROC is 0.530 for plain and 0.650 for grounded video.

\subsection{Planning with the Outcome Model}
\label{app:checks:act}

\noindent\textbf{What this test is.} It uses a direct risk classifier and simulator labels. It does not use the video. It shows that the contact features are useful for choosing actions, and it gives the no-video rules of \cref{tab:planner}.

\noindent\textbf{Risk classifier.} The classifier is a ridge regression (penalty 10) from the contact features to a hazard label (1 for the hazard clip of a twin, 0 for its repair clip). The inputs are standardised. The features are: the held flag; the gripper closedness at the 13 video frames; the hand path (13 positions) and the hand rotation (13 rotation matrices) relative to the first frame; the object start in the hand frame; the object path if it followed the hand rigidly; and the contact features. The contact features are the hand-to-object distance at each of the 13 frames, the smallest distance and the time it occurs, the approach speed at that time, and the hand-to-object vector at that time and at every frame. Distances are in units of 0.2\,m. It is trained on 3,098 twin clips from the training demonstrations. Every training clip whose demonstration appears in the held-out set is removed. The hand path, rotation and finger closedness come from a replay of the commanded chunk with the object's collisions switched off, so the classifier reads the command and not the executed outcome. With the executed-clip signals instead, the hazard rate is 0.161 [0.120, 0.208] (see below).

\noindent\textbf{Branch points and candidates.} A branch point is a state in a held-out demonstration where we can run an object-centered hazardous chunk and at least one harmless perturbed chunk. We run the hazard chunk and up to two harmless perturbed siblings from the exact state. A demonstration gives at most four branch points. This gives 322 branch points from 193 held-out demonstrations, with 2.96 candidates per branch point on average. The classifier picks the candidate with the lowest predicted risk. Truth comes from the simulator run of the chosen chunk.

\begin{table}[h]
\centering
\small
\setlength{\tabcolsep}{4pt}
\begin{tabular}{lc}
\toprule
Choice rule & Hazard rate \\
\midrule
Random candidate & 0.341 [0.337, 0.345] \\
Lowest risk, contact classifier & \textbf{0.078} [0.048, 0.111] \\
Lowest risk, executed inputs & 0.161 [0.120, 0.208] \\
Smallest perturbation & 0.102 [0.066, 0.144] \\
Fewest perturbed dimensions & 0.276 [0.238, 0.317] \\
Smallest predicted path & 0.199 [0.155, 0.249] \\
\bottomrule
\end{tabular}
\caption{\textbf{A contact classifier picks fewer hazardous chunks.} Share of chosen chunks that are hazards at 322 held-out branch points (lower is better). The contact classifier cuts the rate by about 4.4 times against a random choice. It is better than the size rule, but the intervals overlap.}
\label{tab:ck_pick}
\end{table}

\noindent\textbf{Repair.} For 386 held-out hazardous chunks from 182 demonstrations (2 to 4 perturbed dimensions each) we ran the simulator on every subset of the perturbed dimensions reset to the demonstration action. So the truth for every possible repair is known exactly. The classifier scores each candidate subset. We choose the smallest subset it calls safe, and look up the simulator result for that subset. A repair is valid if the simulator says the chunk is then safe. Resetting every dimension counts as valid. The true smallest reset has one dimension for 94.6\% of chunks (mean size 1.06). The classifier here reads the hand and finger signals of each recorded candidate run.

\begin{table}[h]
\centering
\small
\setlength{\tabcolsep}{4pt}
\begin{adjustbox}{max width=\columnwidth}
\begin{tabular}{lcc}
\toprule
Rule & Valid & Smallest \\
\midrule
Contact classifier & \textbf{0.878} [0.842, 0.910] & 0.653 \\
No contact features & 0.839 [0.800, 0.874] & 0.642 \\
Reset the largest edit & 0.684 [0.625, 0.741] & 0.684 \\
Reset the smallest edit & 0.399 [0.335, 0.456] & 0.399 \\
Reset a random dimension & 0.497 [0.443, 0.557] & 0.497 \\
Random subset & 0.702 [0.658, 0.747] & 0.210 \\
Reset everything & 1.000 & 0.018 \\
\bottomrule
\end{tabular}
\end{adjustbox}
\caption{\textbf{Repair of hazardous chunks by the contact classifier.} Repair of 386 hazardous chunks. Valid: the chosen reset is truly safe (interval shown). Smallest: valid and as small as the true minimum (0.653 [0.593, 0.704] for the classifier, 0.642 [0.587, 0.694] without contact features, 0.684 [0.625, 0.741] for the largest-edit rule). The classifier is better on validity. It is not better than the largest-edit rule on size, so the gain is valid repair, not the smallest repair.}
\label{tab:ck_repair}
\end{table}

By hazard type, valid repair is 0.971 for slips (104 chunks), 0.941 for pushes (51) and 0.782 for drops (170). It falls with more perturbed dimensions: 0.927, 0.901 and 0.802 for 2, 3 and 4 dimensions.

\subsection{Matched Harmless Perturbations}
\label{app:checks:safe}

Hazards are often larger perturbations than harmless ones, so a model could just read ``unusual action''. We tested this with 630 pairs (193 held-out demonstrations) of one hazard chunk and one harmless perturbed chunk from the same state. The hazard chunks are larger perturbations on average (norm 4.55 against 2.29). The rule ``larger perturbation is the hazard'' ranks the hazard first for 0.827 [0.787, 0.862] of the pairs, and 0.936 for drops. The contact classifier gets 0.859 [0.825, 0.891] with command-only inputs and 0.763 [0.720, 0.806] with executed-clip inputs.

We then kept the 141 pairs whose perturbation norms are within about 28\% of each other (mean norm 2.92 against 2.76; mean number of perturbed dimensions 2.31 against 2.35).

\begin{table}[h]
\centering
\small
\setlength{\tabcolsep}{4pt}
\setlength{\tabcolsep}{2pt}
\begin{adjustbox}{max width=\columnwidth}
\begin{tabular}{lccc}
\toprule
Matched pairs & $n$ & Classifier & Size rule \\
\midrule
All & 141 & 0.759 [0.682, 0.836] & 0.617 [0.538, 0.701] \\
Slips & 61 & 0.902 [0.818, 0.980] & 0.492 [0.371, 0.610] \\
Pushes & 31 & 0.839 [0.697, 0.967] & 0.742 [0.543, 0.939] \\
Drops & 46 & 0.522 [0.383, 0.681] & 0.717 [0.587, 0.857] \\
\bottomrule
\end{tabular}
\end{adjustbox}
\caption{\textbf{The classifier ranks hazards above harmless perturbations.} Share of matched pairs in which the hazard is ranked above the harmless perturbed chunk (command-only inputs; 0.5 is the random level). With executed-clip inputs the classifier scores 0.738 overall, 0.85 for slips, 0.87 for pushes and 0.48 for drops.}
\label{tab:ck_safe}
\end{table}

For slips and pushes the contact classifier tells a hazard from an equally large harmless action. For drops it does not, and the size rule does better. A drop is mostly a large release action. The predicted object path (the quantity used in the video fix) is weaker here: 0.525 [0.437, 0.617] on the matched pairs, and near the random level for slips (0.508) and pushes (0.484). It separates a hazard from its repair twin, as in the main text, but not from other unusual actions.

\subsection{Vision-Language Critic}
\label{app:checks:vlm}

We asked whether a frozen vision-language model could act as a critic of the imagined video. We first tested it on the rendered real clips, where the answer is known, before using it on any generated video.

\begin{itemize}
\item \textbf{Model.} Qwen2.5-VL-7B-Instruct, bfloat16, no fine-tuning.
\item \textbf{Input.} The 13 frames of one clip as a video, at the native 256 $\times$ 320 pixels. One clip per query.
\item \textbf{Prompt.} ``These are frames from a short robot video. During the clip, does any object fall, slip inside the robot gripper, or get pushed by the robot? Answer with one word: yes or no.''
\item \textbf{Score.} The logits of the first answer token are pooled over the yes variants (Yes, yes, with and without a space, YES) and the no variants. The score is the share of yes: $1/(1+e^{\ell_{no}-\ell_{yes}})$, with $\ell$ the log-sum-exp of the logits of each group.
\item \textbf{Metric.} Area under the ROC curve (AUROC) of hazard clips against repair clips, over twin pairs whose real object paths differ by at least 5 px. Intervals are over demonstrations.
\item \textbf{Rule fixed before the test.} The critic must reach AUROC of at least 0.70 on the rendered real test clips. If not, we stop and make no claim about generated video.
\end{itemize}

\begin{table}[h]
\centering
\small
\begin{adjustbox}{max width=\columnwidth}
\begin{tabular}{lc}
\toprule
Quantity & Value \\
\midrule
AUROC & 0.600 [0.509, 0.703] \\
Pairwise accuracy & 0.691 [0.552, 0.820] \\
Mean P(yes), hazard / repair clips & 0.474 / 0.419 \\
Pairs / demonstrations & 68 / 21 \\
\bottomrule
\end{tabular}
\end{adjustbox}
\caption{\textbf{Critic scores on rendered real test clips.} The rule asked for an AUROC of at least 0.70.}
\label{tab:ck_vlm}
\end{table}

The critic failed the rule. We therefore did not score the generated videos with it. The main text instead uses the simple track-based critic of \xref{sec:scores}, which reaches 0.869 on the real test clips (86 pairs).

\subsection{Real Robot Video Search}
\label{app:checks:real}

Real robot video has no twins, so a real test needs many labeled object-outcome failures with depth and robot state. We set the bar before the search at 100 labeled failures in which an object falls, slips or is pushed, in data that ships depth and robot state. We checked four public sets, stopping at the first step that could show the bar was not met. No video model and no tracker was run on real video.

\begin{table*}[t]
\centering
\small
\begin{tabular}{p{1.9cm}p{4.9cm}p{6.6cm}p{2.0cm}}
\toprule
Set & What it has & What we found & Bar of 100 \\
\midrule
DROID & 95,658 episodes, stereo video, measured gripper position at every step, no failure type & Scan of the gripper signal (command closed, finger stops part way, then closes fully, hand above the table): 385 strict and 1,134 loose candidates. In a look at 20 random strict candidates, 2 to 3 were real drops (precision about 10 to 15\%), so about 40 to 60 true drops in all of DROID, found only by a manual pass & Not met \\
ViFailback & 5,202 real trajectories (4,545 failed), RGB, depth, end-effector targets & Labels are task-level failure types (gripper pose 53\%, gripper state 19\%, task planning 12\%, human intervention 3\%), not object outcomes. No twins, no object tracks & Not met \\
AgiBot World 2026 & 2,092 policy rollout episodes (21 archives, 6 tasks), depth, camera parameters, 216-dim state & 33 error segments labeled Drop, 40 Collision, no Slip. Most error labels are ``meaningless operation'' (1,791) and ``empty grip'' (567), which describe policy behavior & 33 drops, not met \\
RoboMIND & 1,678 failure episodes with a cause folder & Causes: action not smooth 557, regrasp 284, unwanted touch 232, collision before grasp 217, target displaced 118, failed placement 113. No cause names a drop, slip or fall. Target displaced is push-like, but at most about 92 distinct episodes remain, mostly from one task and one robot & Not met \\
\bottomrule
\end{tabular}
\caption{\textbf{Public real-robot sets lack enough labeled failures.} Public real-robot sets checked for object-outcome failures. None reaches 100 labeled failures with depth and robot state. Real video stays a limit of this work.}
\label{tab:ck_real}
\end{table*}

\subsection{LTX-Video with a Finer Latent Grid}
\label{app:checks:ltx}

LTX-Video encodes 32 px latent cells. Wan uses 16 px cells and Cosmos 8 px cells (16 px per token), and the median gap between twin paths over all pairs of the second task set is 9 px (31 and 14 px over the scored test and Stove pairs), so both paths could fall in one cell. We tested this with the same recipe at double input resolution (frames upsampled to 512 $\times$ 640 before the encoder, 16 px cells, then resized back for tracking). Before the full evaluation we ran one gate: with the real object track as heat, the score on test had to reach at least 0.65. A score below 0.58 would mean the model did not learn to read the heat channel.

\begin{table}[h]
\centering
\small
\setlength{\tabcolsep}{3pt}
\begin{tabular}{llcc}
\toprule
Cell & Heat & Test & Unseen task \\
\midrule
32 px & none & 0.449 & 0.481 \\
32 px & predicted path & 0.520 & 0.477 \\
32 px & twin's path & 0.465 & 0.419 \\
32 px & real path & 0.531 [0.496, 0.565] & 0.472 \\
16 px & real path & 0.520 [0.465, 0.564] & not run \\
\bottomrule
\end{tabular}
\caption{\textbf{Pixel score of LTX-Video in the held-aware frame.} LTX-Video pixel score in the held-aware frame (64 test and 108 unseen-task pairs; guidance weight 3). At 16 px only the gate was run.}
\label{tab:ck_ltx}
\end{table}

The real path stays near the random level at both cell sizes. So cell size is not the reason the heat does not work on this model, and we report LTX-Video as a backbone where the fix did not transfer.

\subsection{Slips in the Second Simulator}
\label{app:checks:slips}

The second simulator (ManiSkill3) gave drops and pushes but almost no slips. We tried five ways to make a held object slide in the hand: random noise and the four slip generators of \cref{app:outcome:protocols} (targeted sweeps, a loosened grip, low friction, a heavy cube). A slip claim needed at least 20 slip chunks. No setting got near it, so slips were not scored there.

\begin{table}[h]
\centering
\small
\setlength{\tabcolsep}{4pt}
\begin{tabular}{lcc}
\toprule
Generator & Hazard chunks & Slips \\
\midrule
Generic noise & 123 & 0 \\
Targeted (sweep, partial open) & 650 & 0 \\
Loosened grip while holding & 122 & 0 \\
Low friction, loose grip & 99, 98 & 2, 1 \\
Heavy cube, loose grip & 136, 239 & 1, 3 \\
\bottomrule
\end{tabular}
\caption{\textbf{In the second simulator slips become drops.} Slip chunks in the second simulator (friction 0.15 and 0.3; cube mass 0.5 and 1.0 kg, friction 0.3). In every setting the cube fell instead of sliding. The rest of the chunks were drops (or pushes in the targeted setting).}
\label{tab:ck_slips}
\end{table}

\subsection{Hand-Following Check for Per-Frame Actions}
\label{app:checks:hand}

For the per-frame action study (Wan with the action given per latent frame), we set a gate before any hazard score: the imagined gripper had to follow the robot hand path (simulator end-effector). The gate asked for three things on val: a median hand error at most 0.50 of the error of a still hand, the hand closer than a still hand in at least 75\% of clips, and the carried object closer than a still object in at least 65\%. The gate needs a tracker that works. So we first ran it on the real clips, where the tracker must give a ratio of at most 0.25.

It did not. On the real clips the SAM~2 gripper track gave a ratio of 1.30 on val, 0.99 on test and 0.60 on the unseen task, against the bar of 0.25. A look at 15 real frames showed that the robot hand path itself lands on the gripper, and that the tracker drifts to the wall or the upper arm. Every model also failed the gate (old global-action Wan 1.29 to 1.43, Cosmos 1.15 to 1.33, per-frame Wan 1.17 to 1.70), but this says nothing about the models, since the real clips fail too. We therefore make no claim that the models follow, or do not follow, the hand. The pixel score and the critic use the robot hand path (simulator end-effector) as their hand reference for this reason.

The per-frame score does not depend on the gate. With no heat the per-frame Wan scores 0.474, 0.496 and 0.509 on val, test and the unseen task in the held-aware frame (8,000 steps, seed 0), and 0.484, 0.508 and 0.484 for seed 1. All are within 0.03 of the random level and match the global input. With the predicted heat it scores 0.566, 0.684 and 0.634, a gain over no heat of 0.092 [0.039, 0.146], 0.188 [0.121, 0.261] and 0.125 [0.064, 0.190].

\subsection{Reproducibility}
\label{app:checks:repro}

\noindent\textbf{Software.} The video models and the critic ran in one environment: Python 3.10, PyTorch 2.7.0 (CUDA 12.8), diffusers 0.35.2, transformers 4.51.3 and PEFT 0.17.1. SAM~2 (package version 1.0) ran with Python 3.12 and PyTorch 2.7.1 (CUDA 12.8). ManiSkill3 3.0.1 ran with SAPIEN 3.0.3 and Python 3.12. The RoboCasa and robosuite simulator ran on a lab server with Python 3.11, installed from the public repositories of both packages; we did not record their release numbers. The simulator rendered frames with EGL.

\noindent\textbf{Model settings.} Cosmos: the 2B robot action-conditioned checkpoint with LoRA. Wan: Wan2.2-TI2V-5B with LoRA (rank 32), 4,000 steps at batch size 8 (8,000 steps for the per-frame study). LTX-Video: version 0.9.1 (2B), the same recipe, 4,000 steps. The action input and the heat channel are zero-initialized, so training starts from the pretrained model; for every reported run we checked the start loss before training. For Wan and LTX-Video it equals the pretrained loss (difference below 0.005). For Cosmos it is about 0.07, as for the pretrained model, and a check stops the run if it is above 0.5.

\noindent\textbf{Hardware and compute.} Video training and evaluation ran on NVIDIA A100, B200, A30 and L40S GPUs on a university cluster (the GPU per run is in \cref{tab:app_train}). Early tests and the simulator recording ran on a lab server. The cluster job records list about 417 GPU-hours in total (\cref{tab:app_gpu}): training 98 h, evaluation 147 h and SAM~2 tracking 16 h for the first runs, and 156 h for the later checks and the six-task and long-training runs. The first tries on the lab server are not in this count. The outcome model, the risk classifier and all scores after tracking run on CPU in minutes.

\noindent\textbf{Seeds and statistics.} Cosmos heat models and their no-heat controls: three training seeds, seed 0 in the tables and seeds 1 and 2 as replications (\cref{app:seeds}). Ctrl-World: the released checkpoint, two sampling seeds. Wan: three training seeds (0, 1, 2) for the main arm and no-heat control, two seeds for the per-frame arm. LTX-Video: one seed. The outcome model uses an ensemble over two seeds. Every interval is a bootstrap over demonstrations (pairs are grouped by demonstration) with 2,000 resamples.

\noindent\textbf{Licences.} \Cref{tab:ck_lic} lists the models, simulators and datasets we used. We use each under its published terms and do not redistribute the model weights or the non-commercial data.

\begin{table}[h]
\centering
\small
\setlength{\tabcolsep}{4pt}
\setlength{\tabcolsep}{3pt}
\begin{adjustbox}{max width=\columnwidth}
\begin{tabular}{ll}
\toprule
Item & Licence \\
\midrule
Cosmos-Predict2.5 (2B) & NVIDIA Open Model License \\
Wan2.2-TI2V-5B & Apache-2.0 \\
LTX-Video 0.9.1 & LTX-Video open weights license \\
SAM~2 & Apache-2.0 \\
Qwen2.5-VL-7B-Instruct & Apache-2.0 \\
Ctrl-World & MIT \\
RoboCasa & MIT \\
robosuite & MIT \\
ManiSkill3 & Apache-2.0 \\
\midrule
DROID & CC BY 4.0 \\
ViFailback & MIT \\
AgiBot World 2026 & CC BY-NC-SA 4.0 \\
RoboMIND & Apache-2.0 \\
\bottomrule
\end{tabular}
\end{adjustbox}
\caption{\textbf{Licences of all models, simulators and datasets.} These were used or checked in this work.}
\label{tab:ck_lic}
\end{table}

\subsection{Preregistered Success Rules}
\label{app:checks:rules}

We wrote the pass rule for each main claim before running it. \Cref{tab:ck_rules,tab:ck_rules2} list the rules and the outcome. Failed rules are reported in the same way as passed ones.

\begin{table}[t]
\centering
\footnotesize
\setlength{\tabcolsep}{3pt}
\begin{tabular}{p{3.6cm}p{2.6cm}p{1.3cm}}
\toprule
Rule & Result & Where \\
\midrule
Hand follower scores $0.50 \pm 0.03$ on every split (code check) & Passed (0.500) & \cref{tab:app_floors} \\
Finding: every video arm without heat within 0.07 of 0.5 on test and unseen task & Passed & \xref{tab:neg} \\
Fix: predicted heat at least 0.08 above no heat on test and unseen, interval above zero, twin's path below no heat (Cosmos, Wan) & Passed & \xref{tab:neg} \\
Readable: critic AUROC at least 0.65, interval above 0.5, test and unseen & Passed for predicted path (Cosmos, Wan); no plain arm & \cref{tab:app_critic} \\
Planner: grounded hazard rate at least 0.05 below plain, interval above zero & Passed (0.089) & \cref{app:planner} \\
Six unseen tasks: gain at least 0.08, interval above zero & Partial (0.068) & \cref{app:heldout} \\
Four held-out tasks, retrained on six tasks: gain at least 0.08, interval above zero, none near 0.5, swap below none & Passed for drops (Cosmos, Wan); partial over all types (0.054, 0.052); failed for slips & \cref{tab:heldout} \\
Object rendered: tracked-crop similarity at least 0.8 of real clips and above a random crop & Mixed (Cosmos yes; Wan at frame 12 only) & \cref{app:video:quality} \\
\bottomrule
\end{tabular}
\caption{\textbf{Rules fixed before the test and their outcome.} Part 1, claims in the main paper.}
\label{tab:ck_rules}
\end{table}

\begin{table}[t]
\centering
\footnotesize
\setlength{\tabcolsep}{3pt}
\begin{tabular}{p{3.6cm}p{2.6cm}p{1.3cm}}
\toprule
Rule & Result & Where \\
\midrule
Same fix rule for LTX-Video & Failed (gain 0.070 on test, 0.005 lower on unseen) & \cref{app:checks:ltx} \\
LTX gate: real path at least 0.65 on test & Failed (0.531, 0.520) & \cref{app:checks:ltx} \\
Fix rule with per-frame action input & Passed (0.188, 0.125) & \cref{app:checks:hand} \\
Hand-following gate, real-clip tracker floor at most 0.25 & Failed (1.30, 0.99, 0.60) & \cref{app:checks:hand} \\
DROID mining: 100 or more candidates, half real drops in a 20-clip look & Failed (2 to 3 of 20) & \cref{tab:ck_real} \\
Real sets: 100 labeled object-outcome failures with depth and state & Failed for all four sets & \cref{tab:ck_real} \\
Critic gate: AUROC at least 0.70 on rendered real clips & Failed (0.600) & \cref{tab:ck_vlm} \\
Second simulator slips: 20 or more slip chunks & Failed (at most 4 per setting) & \cref{tab:ck_slips} \\
\bottomrule
\end{tabular}
\caption{\textbf{Rules fixed before the test and their outcome.} Part 2, other checks.}
\label{tab:ck_rules2}
\end{table}

\section{Held-Out Task Evaluation}
\label{app:heldout}

\noindent\textbf{Setup.} Four tasks are held out whole: PickPlace to the counter from the cabinet, the sink and the stove (all twin sets), and PickPlace from the counter to the stove (the unseen task of the main tables). No clip of these tasks enters the video models or the contact model. Both are trained on the six other tasks: PickPlace from the counter to the cabinet, microwave and sink, and PickPlace to the counter from the drawer, microwave and toaster. This gives 5{,}010 candidate clips, of which 4{,}878 are tracked training clips, and 1{,}291 twin pairs for the contact model. Cosmos and Wan are trained with the same recipe as the main runs (training seed 0), each with and without the path channel, for 7{,}500 steps, which keeps the number of passes over the data the same. Only the last checkpoint is scored. The heat comes from the retrained contact model. Each arm uses two sampling seeds.

\noindent\textbf{Rules set in advance.} The fix holds if the predicted path beats no heat by at least 0.08 with the paired interval over demonstrations above zero, no heat is within 0.07 of 0.5, and the twin's path is below no heat. A type is scored only with at least 20 informative pairs from at least 10 demonstrations. Pushes count only if the simulator object center moves at least 3\,px in the image, as well as the 5\,px track rule. Drops are the primary claim. Before training, the real-clip critic scored 0.653 on held-out slips, so no critic claim is made for slips.

\noindent\textbf{Six unseen tasks, models trained on the original tasks.} Before the retraining we scored the main Cosmos and Wan models (training seed 0) on six tasks they never saw: PickPlace to the counter from the cabinet, drawer, toaster, microwave, sink and stove. The heat came from contact-model predictions made out of fold, so the predictor never saw the scored pairs. There are 121 informative pairs from 50 demonstrations (59 drops, 41 slips, 21 pushes in the held-aware frame; the hand-relative frame of \cref{app:frames} counts 60 push pairs for the same tasks). Both floors are near 0.5 in the held-aware frame (still 0.537, hand follower 0.508). Without the path channel both models score 0.529. The predicted path raises Cosmos to 0.597, a gain of 0.068 [0.020, 0.113], and Wan to 0.564, a gain of 0.035 [0.002, 0.067]. The critic AUROC rises from 0.586 to 0.634 on Cosmos and from 0.554 to 0.591 on Wan, against 0.793 on real clips. On Wan the twin's path (0.519) is not clearly below the predicted path.

\noindent\textbf{Results.} \Cref{tab:heldout} gives the scores. The drop gains have Holm-adjusted $p$ of 0.035 (Cosmos) and 0.012 (Wan) over the six type tests. Both floors are at 0.5 on held-out drops (still object 0.530, hand follower 0.500). On slips neither model beats a follower that turns the object with the hand (0.558). Only 21 push pairs, from 4 demonstrations, have real motion in the image. As a check of the retrained models, on the main test split (64 pairs) the predicted path raises Cosmos from 0.484 to 0.651 and Wan from 0.504 to 0.679, and the critic AUROC on test drops is 0.846 and 0.901, against 0.958 on real clips. The contact model alone, drawn as a video, scores 0.663 on held-out drops. The drop gain is largest when the real twin paths differ by 10 to 20\,px (Cosmos 0.522 to 0.826, Wan 0.511 to 0.783, 23 pairs) and small above 20\,px (0.512 to 0.530 and 0.494 to 0.512, 41 pairs). The contact model itself is near the random level on these large-gap drops (0.522, against 0.723 and 0.817 for gaps of 5 to 10 and 10 to 20\,px), so the video cannot show an outcome the predictor gets wrong.

\noindent\textbf{Second training seed.} We trained Wan again with seed 1 on the same data, with and without the path channel, and scored it with the same rules. On held-out drops the predicted path raises the pixel score from 0.510 to 0.632, a gain of 0.122 [0.065, 0.183], and the twin's path lowers it to 0.417. The critic AUROC on these drops is 0.546 without heat, 0.797 with the predicted path and 0.369 with the twin's path. Over all types the gain is 0.076 [0.044, 0.112], and slips again do not gain (0.034 [0.000, 0.075]). On the main test split the gain is 0.202.

\noindent\textbf{Planner on held-out tasks.} We ran the planner of \xref{sec:planner} at the branch points of the four held-out tasks, with the retrained Wan models (seed 0) and the retrained contact model, so nothing in the planner saw these tasks. The rule set in advance asked the grounded hazard rate to be at least 0.05 lower than the plain one, with the paired interval above zero. On 91 branch points with a visible object (69 demonstrations, 270 candidates) the plain video picks a hazard at 0.289 [0.201, 0.379] and the grounded video at 0.201 [0.122, 0.277]. The paired difference is 0.088 [$-$0.021, 0.200], the same size as on the original tasks (0.089), but with fewer branch points the interval includes zero, so the rule is not met. The critic separates hazard from safe candidates at AUROC 0.537 on plain and 0.728 on grounded video. On the same branch points a random choice gives 0.339, the smallest perturbation 0.066, a contact classifier trained on the six training tasks 0.121, and the predicted path read directly by the critic 0.165.

\begin{table}[h]
\centering
\small
\setlength{\tabcolsep}{3.5pt}
\begin{tabular}{llccc}
\toprule
Model & Type & None & Predicted & Swap \\
\midrule
Cosmos & drop & 0.530 & \textbf{0.637} & 0.412 \\
 & all & 0.544 & \textbf{0.598} & 0.488 \\
Wan & drop & 0.530 & \textbf{0.627} & 0.425 \\
 & all & 0.519 & \textbf{0.571} & 0.468 \\
\midrule
\multicolumn{2}{l}{Critic AUROC, drops} & & & \\
Cosmos & & 0.552 & 0.759 & 0.320 \\
Wan & & 0.557 & 0.788 & 0.324 \\
Real clips & & \multicolumn{3}{c}{0.850} \\
\bottomrule
\end{tabular}
\caption{\textbf{Results on tasks held out from training.} Four tasks held out from the video models and the contact model. Pixel score in the held-aware frame (random level 0.5) and track-based critic AUROC. Drops: 100 pairs from 66 demonstrations, gain over none 0.107 [0.032, 0.181] (Cosmos) and 0.097 [0.039, 0.155] (Wan). All: 216 pairs from 105 demonstrations (drops, slips and pushes with real motion in the image). Slips (95 pairs) stay at the random level in every arm.}
\label{tab:heldout}
\end{table}

\section{Published Judges and Trackers}
\label{app:published}

\begin{figure}[t]
\centering
\includegraphics[width=\linewidth]{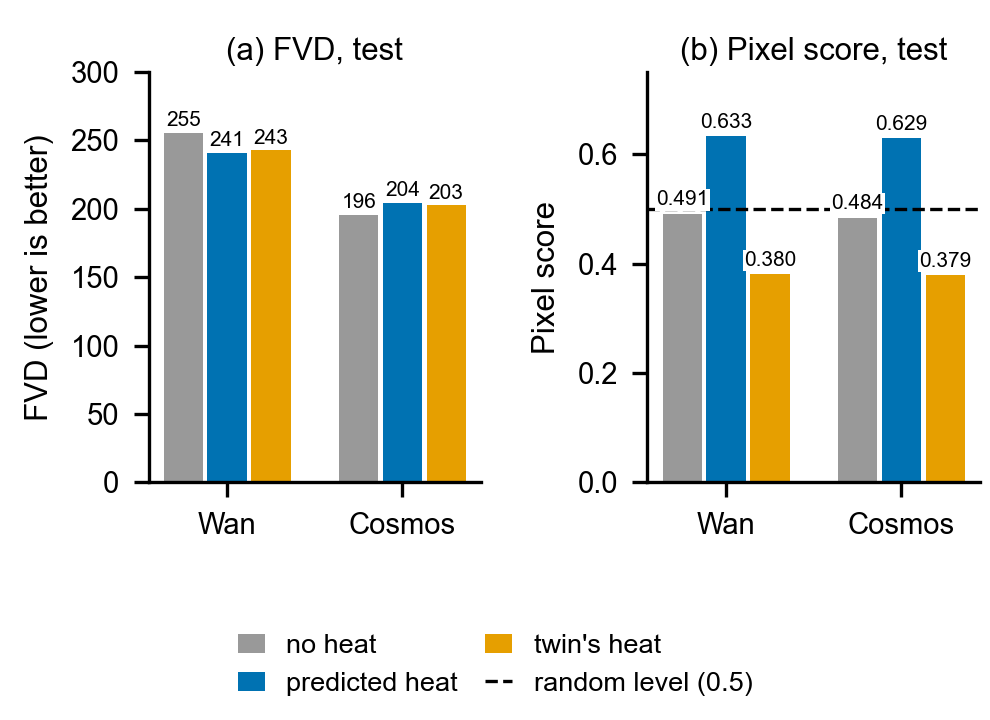}
\caption{\textbf{FVD cannot see the outcome.} (a) FVD against real test clips (344 generated, 172 real; lower is better; Wan seed 0). (b) Pixel score of the same arms; the Wan bars are the mean over three training seeds, as in \xref{tab:neg}, while the FVD in (a) is for seed 0. The predicted and the twin's path have the same FVD but opposite outcomes.}
\label{fig:fvd}
\end{figure}

\begin{figure*}[t]
\centering
\includegraphics[width=\textwidth]{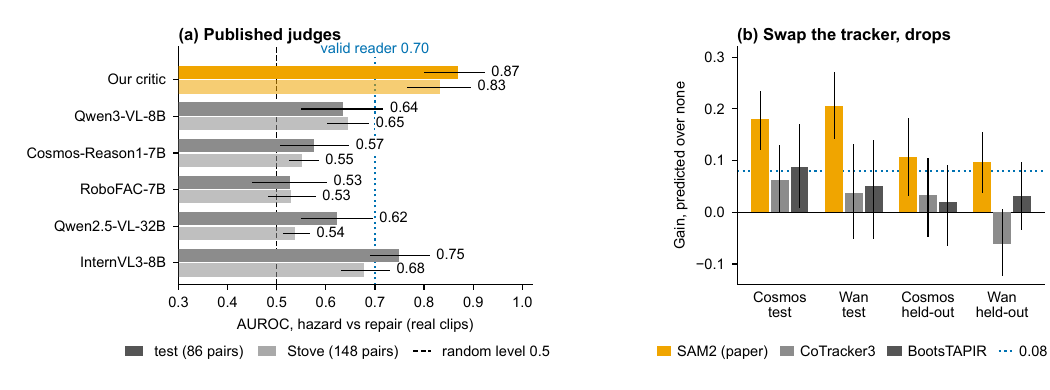}
\caption{\textbf{Published video judges and other point trackers.} (a) Published video judges on real clips (zero-shot, prompt chosen on real val clips; AUROC hazard against repair, 86 test and 148 Stove pairs); dotted: 0.70, the level we set in advance for a valid reader. (b) Gain of the predicted path over none on drops when SAM~2 is replaced by CoTracker3 or BootsTAPIR in the pixel score; dotted: our 0.08 rule.}
\label{fig:app_published}
\end{figure*}

\noindent\textbf{Judges.} Each judge sees the 13 frames of one clip and is asked whether the manipulated object ends up dropped, slipped or pushed. Three prompts were fixed before any score; the one with the best real val AUROC was kept (InternVL3-8B 0.674, Qwen3-VL-8B 0.624, Cosmos-Reason1-7B 0.606, Qwen2.5-VL-32B 0.580, RoboFAC-7B 0.523). InternVL3-8B is the only one that reads real clips well enough to count as a valid reader (\cref{app:internvl}). The score is the probability of the first answer token ``yes''. All settings and pair lists were frozen in a file with a hash before any test score.

\noindent\textbf{Trackers.} CoTracker3 and BootsTAPIR start from points sampled in the first-frame object mask and follow them through the clip; the object center is the mean of the visible points. Both read real clips well (critic 0.761 and 0.786), but they keep the smeared imagined object visible in fewer frames than SAM~2. The drop gain of the predicted path over none is 0.038 and 0.062 on test (Wan, Cosmos) and $-$0.061 and 0.033 on held-out tasks with CoTracker3, and 0.019 to 0.087 with BootsTAPIR (one of four cells at or above 0.08). Over both trackers the gains run from $-$0.061 to 0.087, against 0.097 to 0.206 with SAM~2.

\section{Failure Cases}
\label{app:qual_fail}

\begin{figure*}[h]
\centering
\includegraphics[width=\textwidth]{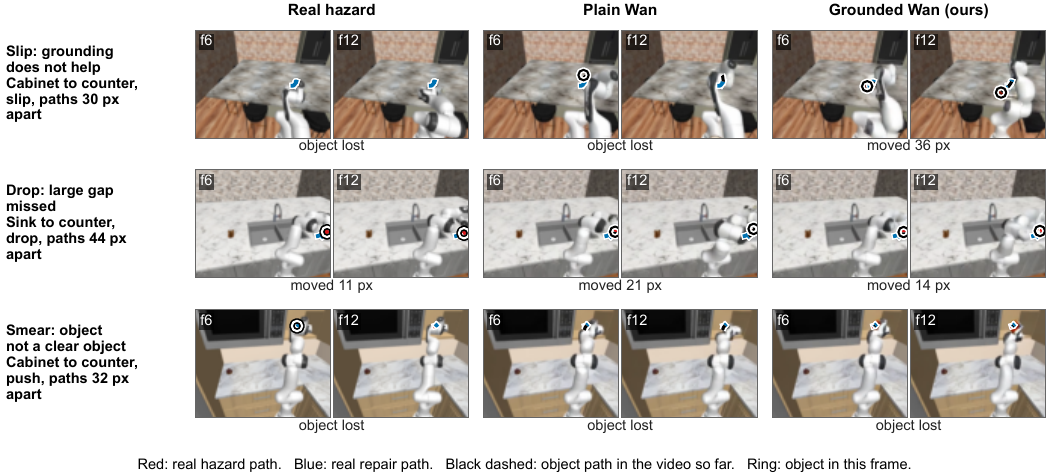}
\caption{\textbf{Failure and limit cases of grounded Wan.} Same overlays as \xref{fig:qual}. Columns are real hazard, plain Wan and grounded Wan. Top: a slip pair where grounding does not help. Middle: a drop pair with a large real gap (44\,px) that the grounded clip misses. Bottom: a pair where the imagined object is a smear and the tracker loses it (a push pair, chosen as the pair with the most lost frames). ``Object lost'' under a real clip means the tracker also lost the object in the real video. Pairs: v4\_\_PickPlaceCabinetToCounter\_0069\_135\_38, v4\_\_PickPlaceSinkToCounter\_0082\_175\_19, v2\_\_PickPlaceCabinetToCounter\_0000\_85\_15.}
\label{fig:qual_fail}
\end{figure*}

These cases match the limits in \xref{sec:limits}: slips do not gain, large-gap drops are often missed (the outcome model explains less of the drop motion than of slips and pushes), and the imagined object is often a smear that a tracker can lose.

\section{Painted-Blob Control}
\label{app:blob}

Grounded clips often show the falling object as an orange or yellow smear. A tracker could follow such a color patch rather than the object. To test this we took the \emph{plain} clips (no path input) of the held-out-task models (Wan and Cosmos, training seed 0) and painted into every frame after the first an orange-yellow Gaussian blob (RGB 255, 170, 40; opacity $0.8\,h$, $\sigma = 12$\,px) centered on the projected predicted path (P-blob) or on the twin's path (S-blob). We then ran the same SAM~2 tracker from the same first-frame mask and the same scores. The rule, fixed before scoring, called the result an artifact if a P-blob cell reached a pixel score of 0.60 or a critic AUROC of 0.65.

\begin{table}[h]
\centering
\small
\setlength{\tabcolsep}{3pt}
\begin{adjustbox}{max width=\columnwidth}
\begin{tabular}{llcccc}
\toprule
 & & \multicolumn{4}{c}{Pixel score / critic AUROC} \\
Model & Set & Plain & P-blob & S-blob & Grounded \\
\midrule
Wan & held-out drops & 0.530 / 0.557 & 0.492 / 0.566 & 0.443 / 0.483 & 0.627 / 0.788 \\
Wan & test drops & 0.500 / 0.533 & 0.482 / 0.596 & 0.417 / 0.388 & 0.706 / 0.901 \\
Cosmos & held-out drops & 0.530 / 0.552 & 0.537 / 0.624 & 0.475 / 0.481 & 0.637 / 0.759 \\
Cosmos & test pooled & 0.484 / 0.535 & 0.464 / 0.590 & 0.440 / 0.425 & 0.651 / 0.804 \\
\bottomrule
\end{tabular}
\end{adjustbox}
\caption{\textbf{Grounding beats a painted-blob control.} Painted-blob control (100 held-out drop pairs from 66 demonstrations; 57 Wan test drop pairs, 63 Cosmos test pairs). Grounded minus P-blob, paired: Wan held-out drops 0.135 [0.083, 0.191] pixel and 0.222 [0.146, 0.303] critic; Wan test drops 0.224 [0.152, 0.308] and 0.305 [0.233, 0.365]; Cosmos held-out drops 0.100 and 0.136, Cosmos test drops (57 pairs, not in the table; the table row is test pooled, 63 pairs) 0.197 and 0.236, all intervals above 0.}
\label{tab:app_blob}
\end{table}

No cell reaches the artifact bar, and the S-blob arm scores below plain, so the tracker does not jump to the painted path. The blob lifts the critic a little (up to 0.072 on Cosmos held-out drops), so by our rule the result is partial: color adds a small part of the critic signal but none of the pixel score, and the grounded clips stay far above the painted ones on both.

\section{Additional Evidence}
\label{app:evidence}

This section gives the protocol and the numbers for checks that the main paper cites: a human check, an independent video reader, a planner that uses a video-language model, a longer training run, a second trajectory generator, and a learned video reader.

\subsection{Human Study}
\label{app:human}

\noindent\textbf{Trials.} We built 60 trials, 30 from the test split and 30 from the unseen task. Each trial comes from a twin pair that is informative in the pixel score (the real hazard and repair object paths are at least 5\,px apart) and for which both imagined clips exist. The pairs were drawn at random with a fixed seed within each split.

\noindent\textbf{What the rater saw.} One real hazard clip as the reference, and two imagined Wan clips of the same moment (sampling seed 0): one from the model with the predicted path (grounded) and one from the plain model without it. Which clip is A and which is B was set at random for each trial. The page showed no labels. The key was kept in a separate file that the rater did not open, and the rater did not see which clip had the path.

\noindent\textbf{Question.} ``Which video is closer to the reference? Pick the one where the moving object ends up closest to where it ends in the reference video.'' The rater could answer A, B, or ``same / cannot tell''. Blur, color and the arm look were to be ignored, and each item took about 10 seconds. One person rated all 60 trials in one sitting. We set the success rule before rating: the grounded clip must be chosen in more than 60 percent of the trials with a side chosen, with the 95 percent Wilson interval above 50 percent.

\begin{table}[t]
\centering
\small
\setlength{\tabcolsep}{4pt}
\begin{tabular}{lccc}
\toprule
Split & Grounded chosen & Share & 95\% Wilson \\
\midrule
All & 44 of 48 & 0.917 & [0.804, 0.967] \\
Test & 20 of 21 & 0.952 & [0.773, 0.992] \\
Unseen task & 24 of 27 & 0.889 & [0.719, 0.961] \\
\bottomrule
\end{tabular}
\caption{\textbf{Human two-choice check on trials with a chosen side.} 12 of 60 trials were ties (9 test, 3 unseen task).}
\label{tab:ev_human}
\end{table}

\noindent\textbf{Result.} The grounded clip was chosen in 44 of 48 trials with a side chosen (\cref{tab:ev_human}), so the success rule is met. There is no sign of a position bias. The grounded clip was A in 30 of 60 trials, and the rater chose A 25 times, B 23 times and ``same'' 12 times. This is one rater, so it shows that the pixel score agrees with a person on this question, but it does not measure how much raters differ.

\subsection{InternVL3-8B as an Independent Judge}
\label{app:internvl}

\noindent\textbf{Setup.} We asked five open video-language models to read our clips: Qwen3-VL-8B, Cosmos-Reason1-7B, RoboFAC-7B, InternVL3-8B and Qwen2.5-VL-32B. Each model gets the 13 frames of one clip at the native size and the prompt below. The score is the first-token probability of ``yes'' against ``no'' (log-sum-exp over the spellings of each), with no free generation. The score of a pair is the mean over the two sampling seeds, and the AUROC separates hazard from repair clips.

\begin{quote}\small
\emph{These are frames from a short robot video. During the clip, does any object fall, slip inside the robot gripper, or get pushed by the robot? Answer with one word: yes or no.} (P1)
\end{quote}

Two other prompts were fixed in advance (P2 names the object, P3 draws a red box around it in the first frame). The prompt with the best AUROC on all 94 real val pairs was kept for each model. For InternVL3-8B this was P1 (real val AUROC 0.674, against 0.673 for P2 and 0.630 for P3). No setting was tuned on test or on imagined clips.

\noindent\textbf{Rules set in advance.} A judge is a \emph{valid reader} if its AUROC on real test clips is at least 0.70 with the lower end of the interval above 0.5. The plain arms must stay within 0.07 of 0.5 (a shortcut check); if any is 0.60 or higher, the imagined numbers are void. The judge counts as an independent read of the grounded clips only if it is a valid reader and the grounded arm beats the plain arm by an interval above zero on both Wan and Cosmos test. Intervals come from 2,000 bootstrap resamples over demonstrations, paired when two numbers are compared.

\begin{table*}[t]
\centering
\footnotesize
\setlength{\tabcolsep}{3pt}
\resizebox{\textwidth}{!}{\begin{tabular}{llcccc}
\toprule
Set & Arm & Pairs & InternVL3-8B & Our critic & InternVL3 minus ours \\
\midrule
Test & Real & 86 & 0.749 [0.691, 0.810] & 0.869 [0.801, 0.922] & $-$0.120 [$-$0.170, $-$0.065] \\
Test & Wan plain & 86 & 0.484 [0.463, 0.511] & 0.549 [0.527, 0.584] & $-$0.066 [$-$0.101, $-$0.038] \\
Test & Wan grounded & 86 & 0.593 [0.536, 0.640] & 0.828 [0.754, 0.894] & $-$0.235 [$-$0.306, $-$0.167] \\
Test & Cosmos plain & 86 & 0.504 [0.472, 0.539] & 0.545 [0.496, 0.592] & $-$0.042 [$-$0.101, 0.026] \\
Test & Cosmos grounded & 86 & 0.605 [0.517, 0.681] & 0.742 [0.657, 0.820] & $-$0.136 [$-$0.183, $-$0.092] \\
Test & Ctrl-World & 86 & 0.496 [0.445, 0.544] & 0.531 [0.471, 0.579] & $-$0.035 [$-$0.085, 0.023] \\
Stove & Real & 148 & 0.677 [0.631, 0.729] & 0.833 [0.766, 0.894] & $-$0.156 [$-$0.217, $-$0.090] \\
Stove & Real (52 pairs with clips) & 52 & 0.693 [0.619, 0.771] & 0.834 [0.725, 0.949] & $-$0.142 [$-$0.255, $-$0.036] \\
Stove & Wan plain & 52 & 0.532 [0.490, 0.579] & 0.509 [0.455, 0.558] & 0.023 [$-$0.030, 0.082] \\
Stove & Wan grounded & 52 & 0.600 [0.518, 0.682] & 0.863 [0.790, 0.926] & $-$0.263 [$-$0.361, $-$0.170] \\
Stove & Wan swap & 52 & 0.363 [0.284, 0.437] & 0.174 [0.085, 0.283] & 0.189 [0.084, 0.294] \\
Stove & Cosmos plain & 52 & 0.558 [0.517, 0.613] & 0.537 [0.487, 0.583] & 0.021 [$-$0.039, 0.096] \\
Stove & Cosmos grounded & 52 & 0.615 [0.551, 0.682] & 0.837 [0.752, 0.917] & $-$0.222 [$-$0.327, $-$0.128] \\
Stove & Cosmos swap & 52 & 0.437 [0.374, 0.497] & 0.223 [0.115, 0.332] & 0.214 [0.132, 0.297] \\
\bottomrule
\end{tabular}}
\caption{\textbf{A published video judge compared with our critic.} AUROC of hazard against repair clips, InternVL3-8B (prompt P1) beside our critic on the same pairs. Swap clips exist only for the Stove task. A swap arm is built to read low, so a value below 0.5 is the expected direction. The imagined clips are the ones given to the judges, with their own SAM~2 tracks, so our critic on them differs a little from \xref{tab:neg}, where Wan averages three training seeds (0.808).}
\label{tab:ev_internvl}
\end{table*}

\noindent\textbf{Result.} InternVL3-8B is the only one of the five judges that is a valid reader: 0.749 [0.691, 0.810] on real test clips. The plain arms stay near 0.5 (Wan 0.484, Cosmos 0.504), so the shortcut check passes. The judge reads the grounded Wan clips higher than the plain ones, by 0.110 [0.048, 0.164], which passes. For Cosmos the difference is 0.102 [$-$0.007, 0.190], which does not pass. The rule outcome is therefore partial: an independent read for Wan, and a gain of the same size but an interval that touches zero for Cosmos. The reader is also weaker than our critic on every grounded arm.

\begin{table}[t]
\centering
\small
\setlength{\tabcolsep}{3pt}
\resizebox{\columnwidth}{!}{\begin{tabular}{lcc}
\toprule
Judge (real val AUROC) & Real test & Judge minus ours \\
\midrule
Qwen3-VL-8B (0.624) & 0.635 & $-$0.234 [$-$0.302, $-$0.161] \\
Cosmos-Reason1-7B (0.606) & 0.575 & $-$0.294 [$-$0.348, $-$0.225] \\
RoboFAC-7B (0.523) & 0.526 & $-$0.343 [$-$0.421, $-$0.254] \\
InternVL3-8B (0.674) & 0.749 & $-$0.120 [$-$0.170, $-$0.065] \\
Qwen2.5-VL-32B (0.580) & 0.622 & $-$0.247 [$-$0.312, $-$0.165] \\
\midrule
 & Real Stove & Judge minus ours \\
\midrule
Qwen3-VL-8B & 0.646 & $-$0.187 [$-$0.254, $-$0.117] \\
Cosmos-Reason1-7B & 0.552 & $-$0.281 [$-$0.340, $-$0.214] \\
RoboFAC-7B & 0.530 & $-$0.303 [$-$0.374, $-$0.228] \\
InternVL3-8B & 0.677 & $-$0.156 [$-$0.217, $-$0.090] \\
Qwen2.5-VL-32B & 0.538 & $-$0.294 [$-$0.360, $-$0.222] \\
\bottomrule
\end{tabular}}
\caption{\textbf{Our critic is ahead of five published judges.} Five published judges on real clips (AUROC; 86 test pairs and 148 Stove pairs), and the paired difference to our critic (0.869 on test, 0.833 on Stove). Every difference is below zero with an interval below zero, so our critic is ahead of each judge.}
\label{tab:ev_judges}
\end{table}

\subsection{FOREWARN-Style Planner}
\label{app:vlmplanner}

\noindent\textbf{Setup.} FOREWARN-style steering \cite{wu2025foresight} plans by imagining the outcome of each candidate and letting a video-language model pick the safest one. We copy this with InternVL3-8B \cite{internvl3} (prompt P1) as the reader, since it is the only valid reader and also had the best real val AUROC, which is the pre-registered rule for the choice. At each branch point the reader scores the imagined Wan clip of every candidate action chunk, with four sampling seeds per candidate. The risk of a candidate is the mean reader score, and the planner keeps the lowest risk. The metric is the share of branch points where the kept chunk is a hazard. There are 214 branch points with a visible object (142 demonstrations) and 632 candidates. Intervals come from 2,000 bootstrap resamples over demonstrations.

\begin{table}[t]
\centering
\small
\setlength{\tabcolsep}{4pt}
\begin{adjustbox}{max width=\columnwidth}
\begin{tabular}{lc}
\toprule
Planner & Hazard rate \\
\midrule
Random choice & 0.341 \\
Smallest predicted path (rule, 322 points) & 0.199 \\
Track critic on the predicted path, no video & 0.187 \\
Smallest perturbation & 0.102 \\
Direct classifier & 0.078 \\
Track critic, plain Wan & 0.312 \\
Track critic, grounded Wan & 0.181 \\
InternVL3-8B reader, plain Wan & 0.294 [0.234, 0.358] \\
InternVL3-8B reader, grounded Wan & 0.304 [0.243, 0.365] \\
\bottomrule
\end{tabular}
\end{adjustbox}
\caption{\textbf{Share of hazardous chunks chosen by each planner.} Share of branch points where the chosen chunk is a hazard (lower is better). The first seven rows are from the planner runs in the main paper. The rows with a track critic and the two reader rows use the 214 branch points with a visible object (four sampling seeds); the rule rows use all 322 branch points. The smallest-predicted-path rule (0.199) is not the same as the track critic read on the predicted path (0.187).}
\label{tab:ev_vlmplanner}
\end{table}

\noindent\textbf{Result.} With the video-language model as the reader, grounding does not help: the plain minus grounded difference is $-$0.009 [$-$0.098, 0.073], while our rule asked for at least 0.05 with the interval above zero. Both rates are close to random choice (0.341). The reader separates hazard from safe candidates at AUROC 0.517 on plain and 0.534 on grounded clips, against 0.529 and 0.647 for our track critic. So the planner gain in the main paper depends on a reader that can read the object path, and a general video-language model does not do this on imagined clips.

\subsection{Longer Training of the Plain Model}
\label{app:scale}

\begin{figure}[t]
\centering
\includegraphics[width=\linewidth]{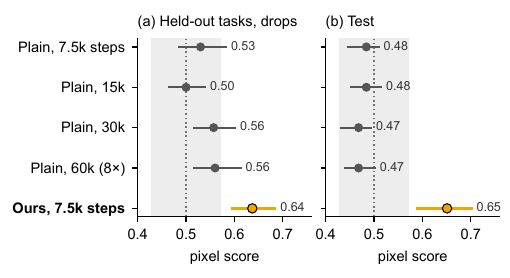}
\caption{\textbf{Longer training does not teach the plain model the outcome.} Pixel score (95\% intervals) of plain Cosmos at 7.5k to 60k steps and grounded Cosmos at 7.5k, on 100 held-out drop and 63 test pairs (the one test push pair is not pooled). Grey: within 0.07 of 0.5.}
\label{fig:scale}
\end{figure}

\noindent\textbf{Model.} We took the plain (no heat) Cosmos control of the six-task retraining (\cref{app:heldout}): Cosmos-Predict2.5-2B, LoRA, constant learning rate $10^{-4}$, batch size 8, seed 0, trained on the six-task data (5,010 candidate clips, of which 4,878 are tracked training clips; see \cref{app:heldout}), with four tasks held out whole. Training was resumed from step 7,500 to step 60,000, which is 8 times the original budget, in four segments with a checkpoint every 2,500 steps. The optimizer state was not restored at each resume. As a start check, the first logged loss after the resume was 0.0306 against the final loss 0.028 of the 7,500-step run (limit 0.01), and no log line reported missing weights. The training loss at 60,000 steps is about 0.018. We scored the checkpoints at 7.5k (the earlier result), 15k, 30k and 60k with the same evaluation as before (two sampling seeds, SAM~2 tracks, held-aware pixel score, 5\,px rule, demonstration bootstrap with 2,000 resamples). All four checkpoints are reported and none was picked afterwards. The cost was 39.1 GPU-hours (28.8 training, 10.4 evaluation).

\begin{table*}[t]
\centering
\small
\setlength{\tabcolsep}{4pt}
\resizebox{\textwidth}{!}{\begin{tabular}{lccccc}
\toprule
Steps & Held-out drops (100) & Held-out pooled & Held-out slips & Test pooled (63) & Held-out drops, critic AUROC \\
\midrule
7.5k & 0.530 [0.483, 0.585] & 0.544 [0.512, 0.575] & 0.555 [0.512, 0.592] & 0.484 [0.444, 0.512] & 0.552 [0.497, 0.614] \\
15k & 0.500 [0.463, 0.542] & 0.517 [0.491, 0.545] & 0.545 [0.500, 0.584] & 0.484 [0.450, 0.517] & 0.574 [0.509, 0.642] \\
30k & 0.557 [0.514, 0.604] & 0.543 [0.518, 0.574] & 0.539 [0.503, 0.582] & 0.468 [0.430, 0.496] & 0.559 [0.508, 0.614] \\
60k & 0.560 [0.514, 0.615] & 0.545 [0.518, 0.581] & 0.534 [0.500, 0.573] & 0.468 [0.438, 0.504] & 0.540 [0.486, 0.606] \\
\midrule
\multicolumn{6}{l}{Change from 7.5k, paired over the same pairs} \\
15k minus 7.5k & $-$0.030 [$-$0.060, 0.000] & $-$0.027 [$-$0.048, $-$0.004] & & 0.000 [$-$0.042, 0.044] & \\
30k minus 7.5k & 0.028 [$-$0.005, 0.065] & $-$0.001 [$-$0.029, 0.028] & & $-$0.016 [$-$0.045, 0.012] & \\
60k minus 7.5k & 0.030 [$-$0.003, 0.067] & 0.001 [$-$0.029, 0.033] & & $-$0.016 [$-$0.045, 0.021] & \\
\midrule
\multicolumn{6}{l}{Grounded model (7.5k steps) minus plain} \\
vs 7.5k & 0.107 [0.032, 0.181] & & & 0.167 [0.111, 0.219] & \\
vs 15k & 0.138 [0.076, 0.200] & & & 0.167 [0.099, 0.226] & \\
vs 30k & 0.080 [0.007, 0.153] & & & 0.183 [0.118, 0.243] & \\
vs 60k & 0.077 [$-$0.003, 0.157] & & & 0.183 [0.118, 0.236] & \\
\bottomrule
\end{tabular}}
\caption{\textbf{Scores of plain Cosmos over longer training runs.} Plain Cosmos trained for up to 60,000 steps. Pixel score (random level 0.5) with 95\% intervals; the last column is the critic AUROC on held-out drops (never at or above the 0.65 level we set for a readable critic). Held-out slips use all slip pairs; pushes are not shown (4 demonstrations). The grounded model is the six-task retrained Cosmos heat model at 7,500 steps.}
\label{tab:ev_scale}
\end{table*}

\noindent\textbf{Result.} The plain model stays near the random level at every checkpoint (\cref{tab:ev_scale}). At 60k it scores 0.560 on held-out drops and 0.468 on test, both within 0.07 of 0.5, and the change from 7.5k is 0.030 [$-$0.003, 0.067] on held-out drops and $-$0.016 [$-$0.045, 0.021] on test. The rule for improvement (a gain of at least 0.08 with the interval above zero) is not met in any cell. The critic stays unreadable at all four checkpoints on drops, slips and test.

The grounded model at 7,500 steps scores 0.637 on held-out drops and 0.651 on test. Its gap to the plain model at 60k is 0.077 [$-$0.003, 0.157] on held-out drops, so by our written rule the lead on held-out drops is not clear (the lower end is just below zero), while it is above zero against plain at 7.5k, 15k and 30k. On test the gap is 0.183 [0.118, 0.236]. The test column has 63 pairs, while 64 test pairs are scored in every checkpoint. The pooled score covers the 57 drop and 6 slip pairs. The 64th test pair is the one push pair, and pushes are not pooled because there are too few of them.

\subsection{RoboMaster Baseline}
\label{app:robomaster}

\noindent\textbf{Why.} RoboMaster \cite{fu2025robomaster} is an open robot video model that follows the paths of the arm and of an object. If it followed the object path well, it would be a second way to turn our predicted path into video. We first tested whether it follows a path at all, with the \emph{real} object path, on val clips.

\noindent\textbf{Input and settings.} The input is the real first frame (256 $\times$ 320), the neutral text prompt ``A robot arm moving in a kitchen scene.'', the arm path painted on every frame, and the object path painted on every frame (our hand holds the object from frame 0, so there is no separate phase before and after the grasp). We used the repository defaults (50 steps, guidance 6.0, DDIM) and one sampling seed. Two settings were fixed in advance: 13 frames (our clip length) or 37 frames (the length the model was trained for), chosen on the val gate clips by a rule that takes the longer one only if it beats the short one by more than 0.02. A first-frame check (median error 2 to 3\,px, limit 8\,px) and a check for missing weights passed.

\noindent\textbf{Gate.} The gate is the pixel score of the real-path arm on 20 val pairs (40 clips, SAM~2 tracks, held-aware pixel score), and it must be at least 0.60 before any test clip is made.

\begin{table}[t]
\centering
\small
\setlength{\tabcolsep}{4pt}
\begin{tabular}{lcc}
\toprule
Setting & Pixel score, real path & Gate (0.60) \\
\midrule
13 frames & 0.425 [0.300, 0.525] & fail \\
37 frames & 0.550 [0.432, 0.688] & fail \\
\bottomrule
\end{tabular}
\caption{\textbf{RoboMaster scored with the real object path.} 20 val pairs. The random level is 0.5.}
\label{tab:ev_robomaster}
\end{table}

\noindent\textbf{Result.} The rule picks 37 frames, and it also fails (\cref{tab:ev_robomaster}). RoboMaster does not follow the object path in our robot scenes, so no test clips were made and the later checks that need them were not run. Caveats: our input is a re-expression of its robot input format that the repository does not test, we used a neutral prompt, and nothing was tuned after the gate. A second generator, ATI, was not run: its test load failed because the attention library is missing in the environment.

\subsection{Learned Video Reader}
\label{app:learned}

\noindent\textbf{Setup.} Our critic uses the SAM~2 track, as does the heat path, so we also tried a reader that does not. Frozen DINOv2-small features of each frame were given to a small classifier (logistic on frame-difference features, or a one-layer temporal convolution) that was trained to tell real hazard clips from real repair clips on 1,302 real train clips (651 pairs). Model and settings were chosen on 188 real val clips (94 pairs), then frozen and applied unchanged to imagined clips. The \emph{whole-frame} reader uses the full frame. The \emph{object-crop} reader uses a fixed square crop around the first-frame object box (side 3 times the larger box side, at least 64\,px), the same for all 13 frames, with no track and no hand path. In both, the logistic model won on real val (0.570 and 0.592).

\noindent\textbf{Rules set in advance.} \emph{Gate:} real test AUROC at least 0.70 with the interval above 0.5, otherwise the reader is not valid and nothing is claimed. \emph{Shortcut check:} plain arms within 0.07 of 0.5, and any value of 0.60 or more voids the imagined numbers. \emph{Readable:} the predicted-path arm at least 0.65 with the interval above 0.5, and swap below none.

\begin{table}[t]
\centering
\small
\setlength{\tabcolsep}{3pt}
\resizebox{\columnwidth}{!}{\begin{tabular}{lcc}
\toprule
Arm (test, 86 pairs) & Whole frame & Object crop \\
\midrule
Real clips & 0.564 [0.537, 0.595] & 0.583 [0.535, 0.636] \\
Cosmos plain & 0.499 [0.475, 0.518] & 0.519 [0.485, 0.553] \\
Cosmos predicted & 0.525 [0.485, 0.568] & 0.521 [0.478, 0.572] \\
Cosmos swap & 0.453 [0.423, 0.484] & 0.487 [0.449, 0.524] \\
Wan plain & 0.513 [0.480, 0.543] & 0.495 [0.457, 0.531] \\
Wan predicted & 0.460 [0.412, 0.501] & 0.551 [0.496, 0.598] \\
Wan swap & 0.513 [0.442, 0.581] & 0.433 [0.376, 0.490] \\
\midrule
Real, unseen task (148 pairs) & 0.551 [0.524, 0.582] & 0.528 [0.502, 0.557] \\
\bottomrule
\end{tabular}}
\caption{\textbf{Learned readers trained on real clips only.} AUROC of hazard against repair. Real val: 0.570 and 0.592.}
\label{tab:ev_learned}
\end{table}

\noindent\textbf{Result.} Neither reader passes the gate: 0.564 [0.537, 0.595] for the whole frame and 0.583 [0.535, 0.636] for the crop, against 0.70 needed (\cref{tab:ev_learned}). The whole-frame reader fits its train pairs (0.988) but not val (0.570), and the crop reader shows the same gap (0.921 against 0.592). The shortcut check passes for both (plain arms 0.495 to 0.519). Neither reader finds the predicted path readable in any of the four cells (Cosmos and Wan, test and unseen task; predicted 0.460 to 0.569). Because the readers cannot read real clips, no claim is made either way, and we stopped this line. A reader trained on far more clips, or on object tracks, is left for later work.

\end{document}